%% file: main.tex
\pdfoutput=1
\documentclass[11pt]{article}
\usepackage{pgf}

\usepackage[]{acl}

\usepackage{times}
\usepackage{latexsym}
\usepackage{amsmath}
\usepackage{booktabs}
\usepackage{adjustbox}
\usepackage{array}
\usepackage[table]{xcolor}
\usepackage{makecell}
\usepackage{multirow}
\usepackage{threeparttable}
\usepackage{colortbl}
 \usepackage{pgf} 
 \usepackage{placeins}
\usepackage{float}
\usepackage{tabularx}
\usepackage{todonotes}
\usepackage{tcolorbox}
\tcbuselibrary{skins,breakable}

\usepackage{graphicx}
\usepackage{booktabs}
\usepackage{array}
\usepackage{amssymb}
\usepackage{colortbl}

\usepackage{booktabs}
\usepackage{adjustbox}
\usepackage{array}
\usepackage[table]{xcolor}
\usepackage{makecell}
\usepackage{multirow}
\usepackage{threeparttable}
\usepackage{pgf}
\definecolor{avgtint}{RGB}{235,242,250}

\definecolor{headerblue}{HTML}{DCEEFF}
\definecolor{subheaderblue}{HTML}{EEF6FF}
\definecolor{groupgray}{HTML}{F5F5F5}
\definecolor{propcolor}{HTML}{FDEDEC}
\definecolor{multicolor}{HTML}{EAF7EA}
\definecolor{banglacolor}{HTML}{FFF4D6}
\definecolor{heatLow}{HTML}{F9E9E7}
\definecolor{heatMid}{HTML}{FBF5E6}
\definecolor{heatHigh}{HTML}{E7F2EE}

\newcommand{\MinScore}{0}
\newcommand{\MaxScore}{100}

\newcommand{\heatcell}[1]{%
    \pgfmathparse{max(0,min(100,100*(#1-\MinScore)/(\MaxScore-\MinScore)))}%
    \edef\heatscore{\pgfmathresult}%
    \ifdim\heatscore pt<50pt
        \pgfmathparse{round(100-2*\heatscore)}%
        \edef\heatcellcolorcmd{\noexpand\cellcolor{heatLow!\pgfmathresult!heatMid}}%
    \else
        \pgfmathparse{round(200-2*\heatscore)}%
        \edef\heatcellcolorcmd{\noexpand\cellcolor{heatMid!\pgfmathresult!heatHigh}}%
    \fi
    \heatcellcolorcmd{#1}%
}

\newcommand{\softheatcell}[1]{%
    \pgfmathparse{int(15 + 65*(#1-\MinScore)/(\MaxScore-\MinScore))}%
    \let\shade\pgfmathresult
    \cellcolor{cyan!\shade!white}{#1}%
}

\definecolor{tableHeader}{HTML}{F3F0F7}
\definecolor{tableHighlight}{HTML}{EEF7F3}
\definecolor{tableAccent}{HTML}{716A78}
\definecolor{tableCheck}{HTML}{247A61}
\definecolor{tablePartial}{HTML}{B7791F}
\definecolor{tableMuted}{HTML}{9A959E}
\definecolor{mcqDirect}{HTML}{DCEBFA}
\definecolor{mcqReason}{HTML}{E9E1F5}
\definecolor{mcqOriginal}{HTML}{EAF2FB}
\definecolor{mcqShuffled}{HTML}{FFF0D9}
\definecolor{mcqNoOption}{HTML}{E4F3EA}
\definecolor{mcqProprietary}{HTML}{E8EEF8}
\definecolor{mcqMultilingual}{HTML}{E8F4EE}
\definecolor{mcqBangla}{HTML}{F8EDE4}
\definecolor{mcqLegal}{HTML}{EEE8F6}
\definecolor{mcqBDLegal}{HTML}{E4F1F3}
\definecolor{mcqAlternateRow}{HTML}{FAFAFC}

\newcommand{\notavailable}{\textcolor{tableMuted}{---}}

\definecolor{headerblue}{HTML}{D9EAF7}
\definecolor{subheaderblue}{HTML}{EDF5FC}
\definecolor{groupgray}{HTML}{F3F3F3}
\definecolor{propcolor}{HTML}{FDEDEC}
\definecolor{multicolor}{HTML}{EAF7EA}
\definecolor{banglacolor}{HTML}{FFF4D6}
\definecolor{bestcolor}{HTML}{FFF176}
\definecolor{catbestcolor}{HTML}{D6EAF8}
\definecolor{rubricBorderBlue}{HTML}{8FAFC8}
\definecolor{tableHeader}{HTML}{F3F0F7}
\definecolor{tableHighlight}{HTML}{EEF7F3}
\definecolor{tableAccent}{HTML}{716A78}
\definecolor{tableCheck}{HTML}{247A61}
\definecolor{tablePartial}{HTML}{B7791F}
\definecolor{tableMuted}{HTML}{9A959E}
\definecolor{mcqDirect}{HTML}{DCEBFA}
\definecolor{mcqReason}{HTML}{E9E1F5}
\definecolor{mcqOriginal}{HTML}{EAF2FB}
\definecolor{mcqShuffled}{HTML}{FFF0D9}
\definecolor{mcqNoOption}{HTML}{E4F3EA}
\definecolor{mcqProprietary}{HTML}{E8EEF8}
\definecolor{mcqMultilingual}{HTML}{E8F4EE}
\definecolor{mcqBangla}{HTML}{F8EDE4}
\definecolor{mcqAlternateRow}{HTML}{FAFAFC}
\newcommand{\heatcellfmt}[2]{%
    \pgfmathparse{max(0,min(100,100*(#1-\MinScore)/(\MaxScore-\MinScore)))}%
    \edef\heatfmtscore{\pgfmathresult}%
    \ifdim\heatfmtscore pt<50pt
        \pgfmathparse{round(100-2*\heatfmtscore)}%
        \edef\heatfmtcolorcmd{\noexpand\cellcolor{heatLow!\pgfmathresult!heatMid}}%
    \else
        \pgfmathparse{round(200-2*\heatfmtscore)}%
        \edef\heatfmtcolorcmd{\noexpand\cellcolor{heatMid!\pgfmathresult!heatHigh}}%
    \fi
    \heatfmtcolorcmd{#2}%
}

\newtcolorbox{genanswer}[1]{
  enhanced,
  breakable,
  colback=white,
  colframe=black!30,
  boxrule=0.45pt,
  arc=0pt,
  outer arc=0pt,
  left=4pt,
  right=4pt,
  top=4pt,
  bottom=4pt,
  before skip=6pt,
  after skip=7pt,
  title={#1},
  colbacktitle=subheaderblue,
  coltitle=black,
  fonttitle=\bfseries\scriptsize,
  boxed title style={
    boxrule=0pt,
    arc=0pt,
    outer arc=0pt
  },
  fontupper=\scriptsize
}

\definecolor{writtenLow}{HTML}{F4C7C3}   
\definecolor{writtenMid}{HTML}{F8E2A6}   
\definecolor{writtenHigh}{HTML}{CBE7D5}  

\newcommand{\writtenheatcell}[1]{%
  \pgfmathparse{max(0,min(100,10*(#1)))}%
  \edef\writtenheatscore{\pgfmathresult}%
  \ifdim\writtenheatscore pt<50pt
    \pgfmathparse{round(100-2*\writtenheatscore)}%
    \edef\writtenheatcolorcmd{\noexpand\cellcolor{writtenLow!\pgfmathresult!writtenMid}}%
  \else
    \pgfmathparse{round(200-2*\writtenheatscore)}%
    \edef\writtenheatcolorcmd{\noexpand\cellcolor{writtenMid!\pgfmathresult!writtenHigh}}%
  \fi
  \writtenheatcolorcmd{#1}%
}

\newcommand{\writtenheatcellfmt}[2]{%
  \pgfmathparse{max(0,min(100,10*(#1)))}%
  \edef\writtenfmtscore{\pgfmathresult}%
  \ifdim\writtenfmtscore pt<50pt
    \pgfmathparse{round(100-2*\writtenfmtscore)}%
    \edef\writtenfmtcolorcmd{%
      \noexpand\cellcolor{writtenLow!\pgfmathresult!writtenMid}}%
  \else
    \pgfmathparse{round(200-2*\writtenfmtscore)}%
    \edef\writtenfmtcolorcmd{%
      \noexpand\cellcolor{writtenMid!\pgfmathresult!writtenHigh}}%
  \fi
  \writtenfmtcolorcmd{#2}%
}

\newcommand{\cer}[1]{%
  \raisebox{-0.45ex}{%
    \fontsize{5}{5}\selectfont\,#1\%%
  }%
}

\newcommand{\shotcer}[1]{%
  \textbf{#1}%
  \textsubscript{\normalfont\fontsize{5}{5}\selectfont CER}%
}

\newcommand{\wscore}[2]{%
  \writtenheatcellfmt{#1}{#1\cer{#2}}%
}

\newcommand{\wrowbest}[2]{%
  \writtenheatcellfmt{#1}{\textbf{#1}\cer{#2}}%
}

\newcommand{\wcolbest}[2]{%
  \writtenheatcellfmt{#1}{\underline{#1}\cer{#2}}%
}

\newcommand{\wbothbest}[2]{%
  \writtenheatcellfmt{#1}{\textbf{\underline{#1}}\cer{#2}}%
}

\tcbuselibrary{breakable}

\definecolor{promptBlue}{HTML}{EEF6FC}
\definecolor{promptBorder}{HTML}{A9C8DF}
\definecolor{promptTitle}{HTML}{DCECF8}

\newtcolorbox{promptbox}[1]{
  breakable,
  enhanced,
  colback=promptBlue,
  colframe=promptBorder,
  colbacktitle=promptTitle,
  coltitle=black,
  fonttitle=\bfseries\small,
    title={#1},
  boxrule=0.6pt,
  arc=1.5mm,
  left=2mm,
  right=2mm,
  top=1.5mm,
  bottom=1.5mm,
  before skip=5pt,
  after skip=7pt
}

\newcommand{\placeholder}[1]{%
  \texttt{\textless #1\textgreater}%
}

\definecolor{rubricHeaderBlue}{HTML}{C9DFF2}  
\definecolor{rubricBodyBlue}{HTML}{EAF3FB}    
\definecolor{rubricBorderBlue}{HTML}{8FAFC8}  

\definecolor{findingBlue}{HTML}{254866}
\definecolor{findingBlueLight}{HTML}{F4F7F9}
\definecolor{findingBlueBorder}{HTML}{B8C5CF}

\newtcolorbox{findingbox}[1]{
  enhanced,
  breakable,
  colback=findingBlueLight,
  colframe=findingBlueBorder,
  colbacktitle=findingBlue,
  coltitle=white,
  title={#1},
  fonttitle=\bfseries\footnotesize,
  fontupper=\footnotesize,
  boxrule=0.55pt,
  arc=1.2mm,
  outer arc=1.2mm,
  boxsep=0pt,
  left=2pt,
  right=2pt,
  top=4pt,
  bottom=4pt,
  lefttitle=5pt,
  righttitle=5pt,
  toptitle=3.5pt,
  bottomtitle=3.5pt,
  before skip=6pt,
  after skip=6pt
}
\usepackage{booktabs}

\usepackage[T1]{fontenc}

\usepackage[utf8]{inputenc}

\usepackage{microtype}

\usepackage{inconsolata}

\usepackage{graphicx}

\usepackage{booktabs}
\usepackage{array}
\usepackage{makecell}
\usepackage[table]{xcolor}
\usepackage{pifont}
\usepackage{subcaption}
\usepackage{adjustbox}
\usepackage{xcolor}
\usepackage{ulem}

\newcommand{\cmark}{\textcolor{teal!75!black}{\ding{51}}}
\newcommand{\xmark}{\textcolor{gray!75}{\ding{55}}}
\newcommand{\pmark}{\textcolor{orange!85!black}{\ding{108}}} 

\definecolor{headerblue}{HTML}{EAF2F8}
\definecolor{oursyellow}{HTML}{FFF4D6}
\definecolor{rowgray}{HTML}{F7F7F7}
\definecolor{mcqLegal}{HTML}{E8E4F2}
\definecolor{mcqBDLegal}{HTML}{E3F0E7}

\title{BaLeQA: A Benchmark for Bangla Legal Question Answering}

\author{
  Shuchismita Anwar\textsuperscript{1} \quad
  Swakkhar Shatabda\textsuperscript{1} \quad
  Mousumi Akter\textsuperscript{2,3} \\[1em]
  \textsuperscript{1}BRAC University \quad
  \textsuperscript{2}Technical University Dortmund \\
  \textsuperscript{3}Research Center Trustworthy Data Science and Security \\
  \textbf{Correspondence:} \texttt{shuchismita.anwar@gmail.com, mousumi.akter@tu-dortmund.de}
}

\begin{document}

\input{bangla_commands.tex}

\maketitle
\begin{abstract}

Large language models (LLMs) have demonstrated promising capabilities in legal knowledge and reasoning, yet their performance remains underexplored in low-resource languages and jurisdiction-specific legal systems like Bangla. To address this gap, we introduce \textbf{BaLeQA} (\textbf{Ba}ngla \textbf{Le}gal \textbf{Q}uestion \textbf{A}nswering), the first large-scale, human-verified benchmark specifically designed to evaluate LLMs on Bangladeshi law. \textbf{BaLeQA} comprises 3,717 multiple-choice questions (MCQs) and 342 open-ended questions collected from Bangladesh Bar Council and Bangladesh Judicial Service examination materials, with lawyer-authored reference answers for the written questions. Beyond providing a benchmark for Bangla legal question answering, \textbf{BaLeQA} introduces a comprehensive evaluation setup that examines both answer selection and open-ended legal reasoning. For MCQs, we assess option dependence, positional sensitivity and prompt effects through controlled perturbations. For open-ended questions, we introduce a human-in-the-loop evaluation framework that assesses model responses using a lawyer-validated rubric. This distinguishes BaLeQA from benchmarks that assess only closed-form legal knowledge or rely on automated evaluation alone. Experiments across diverse model families show that \textit{GPT-6-Luna} and \textit{Gemini-3.1-Flash-Lite }achieve the strongest overall performance, while Bangla-legal-specialized models consistently underperform stronger general-purpose systems. \footnote{Dataset will be made available upon acceptance.}
\end{abstract}

\section{Introduction}
\label{sec:introduction}

Legal question answering and reasoning remain challenging for large language models (LLMs), as reliable legal assistance requires more than linguistic fluency: it demands jurisdiction-specific knowledge, accurate interpretation of legal provisions and sound application of the law. However, existing legal NLP research and evaluation resources predominantly focus on high-resource languages and jurisdictions, leaving the capabilities of LLMs in underrepresented legal systems insufficiently understood. This gap is particularly significant for Bangla, despite its large speaker population, which remains comparatively underrepresented in NLP resources\cite{joshi-etal-2020-state}.

\begin{table*}[t]
\centering
\scriptsize
\setlength{\tabcolsep}{2.5pt}
\renewcommand{\arraystretch}{1.02}

\begin{tabularx}{\textwidth}{@{}
    >{\raggedright\arraybackslash}p{3.2cm}
    >{\centering\arraybackslash}p{1.40cm}
    >{\raggedright\arraybackslash}X
    c c c c
    >{\raggedright\arraybackslash}p{3.45cm}
    c
@{}}
\toprule

\rowcolor{headerblue}
\textbf{Resource} &
\textbf{Lang.} &
\textbf{Source Type} &
\textbf{Exam} &
\textbf{MCQ} &
\textbf{W-QA} &
\textbf{Both} &
\textbf{Size} &
\textbf{Verified}
\\
\midrule

\citet{aftahee2025bengali}
&
BN
&
Citizen legal queries
&
\xmark & \xmark & \cmark & \xmark
&
250 written QA
&
\cmark
\\

\rowcolor{rowgray}
MINA \cite{wasi2026mina}
&
BN+EN
&
Bar Council examination
&
\cmark & \cmark & \cmark & \cmark
&
200 MCQs + 26 W-QA
&
\cmark
\\

\citet{mahadi2026smallmodels}
&
BN+EN
&
Statutory QA + Bar exam
&
\pmark & \cmark & \cmark & \cmark
&
\mbox{2,165 QA; 150 ctrl.; 199 MCQs}
&
\pmark
\\

\rowcolor{rowgray}
BLAD \cite{sakhawat2026blad}
&
\mbox{BN+EN+Mix}
&
Statutory corpus
&
\xmark & \xmark & \xmark & \xmark
&
1,484 Acts
&
\pmark
\\

KhatianDoc \cite{hasan2026khatiandoc}
&
BN
&
Legal-document QA
&
\xmark & \xmark & \cmark & \xmark
&
1,634 QA pairs
&
\cmark
\\

\midrule

\rowcolor{oursyellow}
\textbf{Ours}
&
\textbf{\mbox{BN+EN+Mix}}
&
\textbf{Professional legal exams}
&
\cmark & \cmark & \cmark & \cmark
&
\textbf{\mbox{3,717 MCQs + 342 W-QA}}
&
\cmark
\\

\bottomrule
\end{tabularx}

\caption{
Comparison of Bangladeshi legal-language resources.
\cmark{} denotes full support, \pmark{} partial support
and \xmark{} absence.
}
\label{tab:dataset_comparison}

\vspace{-2pt}
\begin{minipage}{\textwidth}
\tiny
\textit{Notes:}
BN = Bengali; EN = English; Mix = Bengali-English
mixed-language content; W-QA = written QA;
ctrl. = control items.
Both indicates support for both MCQ and written-answer
evaluation.
\end{minipage}

\end{table*}

Existing resources address complementary tasks: multilingual legal assistance \cite{wasi2026mina}, bilingual legal QA \cite{mahadi2026smallmodels}, citizen legal queries \cite{aftahee2025bengali}, statutory text \cite{sakhawat2026blad} and multimodal land-record understanding \cite{hasan2026khatiandoc}. However, these resources do not jointly support large-scale evaluation of professional-examination MCQs and open-ended legal reasoning (Table~\ref{tab:dataset_comparison} compares the contributions of existing studies and our work). \textit{BaLeQA fills this gap with 3,717 MCQs and 342 open-ended questions derived from authentic Bangladesh Bar Council and Bangladesh Judicial Service examination materials, without synthetic question generation.}

To move beyond conventional MCQ accuracy, which may mask reliance on
answer choices rather than legal knowledge \cite{mahadi2026smallmodels},
we test original, shuffled, and removed-option settings under
direct-answer and brief-reasoning prompts. Open-ended responses are
evaluated through a human-in-the-loop framework using a lawyer-validated
rubric to assess legal correctness and response quality. Two independent
LLM judges score each response, with expert evaluation used to assess
judge reliability. We evaluate a diverse set of proprietary,
general multilingual, Bangla-specialized and legal-specialized models.

We organize our investigation around four research questions: \textbf{RQ1:} How effectively do contemporary LLMs perform on professional legal examination questions from Bangladesh, an underrepresented legal jurisdiction? \textbf{RQ2:} To what extent does performance on closed-form legal knowledge questions correspond to performance on open-ended legal reasoning tasks? \textbf{RQ3 :} How robust is LLM legal performance to changes in answer-option availability, option ordering and prompting strategy? \textbf{RQ4:} How does performance differ across general-purpose,
Bangla-specialized and legal-specialized model families on Bangladeshi legal question answering?

To address these questions, our contributions are:

\begin{itemize}
    \item \textbf{The first large-scale, human-verified benchmark.} We introduce BaLeQA, a human-verified benchmark comprising 3,717 multiple-choice questions (MCQs) and 342 open-ended written questions from Bangladesh Bar Council and Bangladesh Judicial Service examinations, with lawyer-authored reference answers for the written component.

    \item \textbf{A multi-dimensional evaluation framework.} We evaluate MCQ robustness to option and prompt variations and assess open-ended responses using a lawyer-validated rubric, two LLM judges and expert evaluation.

     \item \textbf{A broad evaluation of contemporary LLMs on Bangladeshi law.} We evaluate 14 models on MCQs and 11 models on written questions, finding \textit{GPT-6-Luna} and \textit{Gemini-3.1-Flash} Lite strongest overall, greater degradation from option removal than shuffling and no consistent advantage from Bangla or legal specialization.
\end{itemize}

\section{Related Work}
\label{sec:related-work}

\paragraph{Legal benchmarks and jurisdictional evaluation.}
Legal NLP benchmarks increasingly evaluate broader legal knowledge and
reasoning rather than isolated tasks. LexGLUE~\cite{chalkidis-etal-2022-lexglue} and LegalBench provide
general legal evaluation in English
\cite{3666122.3668037}, while JEC-QA and
LawBench use professional or examination-style legal questions in
Chinese \cite{zhong2019jec,fei-etal-2024-lawbench}. Jurisdiction-specific
benchmarks have also emerged for India, Korea and multiple European
legal systems \cite{juvekar-etal-2025-llms,kimyeeun-etal-2024-developing,
ovcharov2026multi}. These studies motivate evaluating legal competence
within the jurisdiction in which the relevant law operates.
\paragraph{Multilingual and Bangladesh-specific legal NLP.}
Multilingual resources such as LEXTREME and MultiLegalPile broaden legal
NLP beyond English \cite{niklaus-etal-2023-lextreme,
niklaus-etal-2024-multilegalpile}, but multilingual coverage does not
itself provide jurisdiction-specific evaluation. In Bangladesh, prior
work examines citizen legal queries \cite{aftahee2025bengali},
multilingual legal assistance through MINA \cite{wasi2026mina},
statutory text through BLAD \cite{sakhawat2026blad}, multimodal land
records through KhatianDoc \cite{hasan2026khatiandoc} and bilingual
statutory QA with Bar Council MCQs \cite{mahadi2026smallmodels}.
BaLeQA differs by jointly evaluating large-scale authentic
professional-examination MCQs and open-ended written questions with
lawyer-authored reference answers.
\paragraph{Robust and rubric-based legal evaluation.}
MCQ accuracy may overstate competence when predictions depend on answer
presentation; LLMs are known to be sensitive to option ordering
\cite{pezeshkpour-hruschka-2024-large} and legal-exam conclusions can
vary with evaluation methodology \cite{katz2024gpt4,martinez2025}.
Open-ended legal QA poses an additional challenge because surface
similarity may miss errors in authority, legal rules, reasoning or
outcomes. Recent work therefore uses structured expert- or rubric-based
evaluation, including CourtReasoner, LexRubric and PLAWBENCH
\cite{han-etal-2025-courtreasoner,chen2026lexrubric,
shi-etal-2026-plawbench}. The Korean Canonical Legal Benchmark likewise
combines multiple-choice and essay-style legal evaluation with
rubric-based assessment \cite{oh-etal-2026-korean}. Related work also
documents plausible but unsupported legal assertions generated by LLMs
\cite{Dahl_2024}.

\paragraph{Research gap and our contribution.}
Existing work does not jointly evaluate large-scale authentic
Bangladeshi professional-examination MCQs, robustness to option
presentation and open-ended written legal reasoning under a common
framework. BaLeQA addresses this gap using authentic Bangladesh Bar
Council and Bangladesh Judicial Service examination questions,
lawyer-authored reference answers and lawyer verification throughout
benchmark development. It further introduces a lawyer-verified general
rubric for evaluating written legal answers across legal correctness,
authority, reasoning and conclusion quality.

\section{ Introducing BaLeQA Benchmark}
\label{sec:Framaework}

\begin{figure*}[t]
    \centering
    \includegraphics[width=1\textwidth]
    {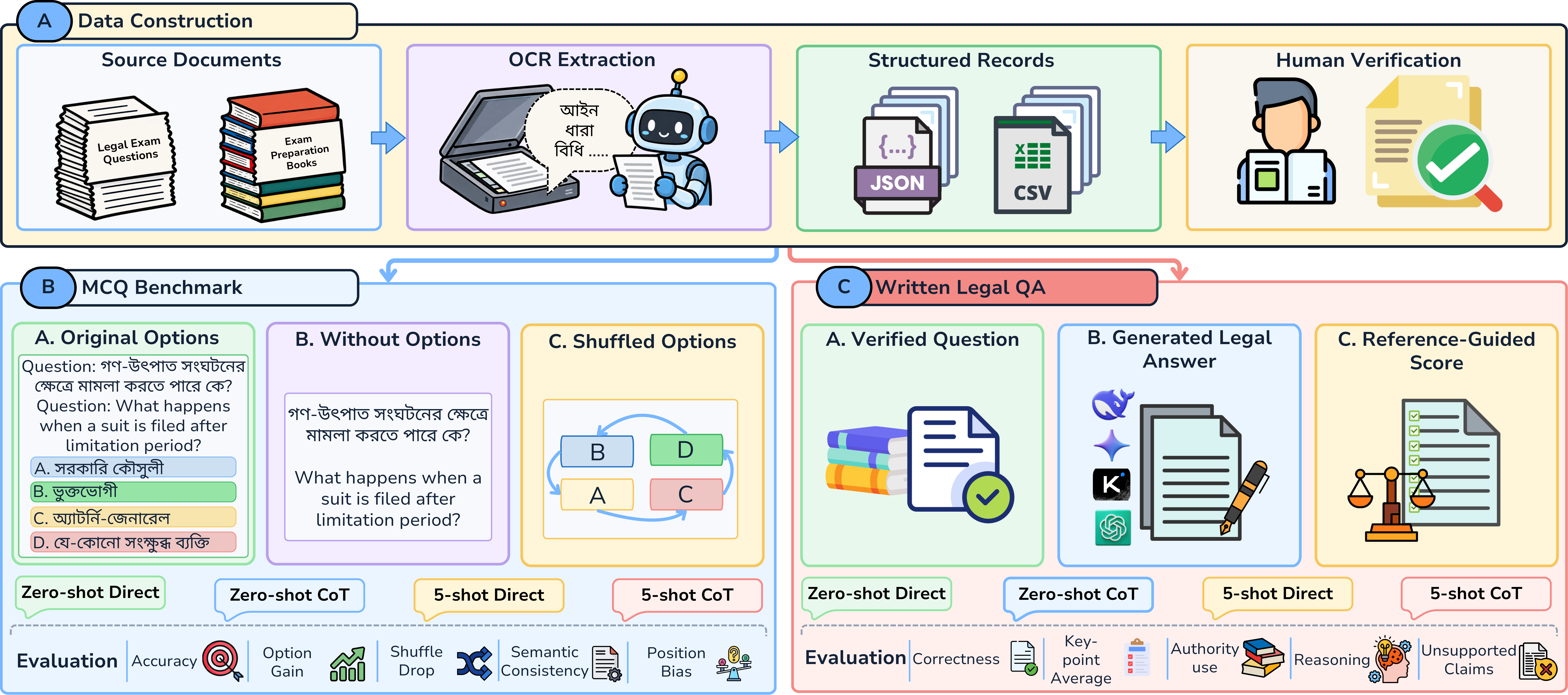}
\caption{Overview of the BaLeQA benchmark. (A) Legal examination
materials are converted into structured, human-verified records.
(B) MCQs are evaluated under original, shuffled and no-option settings
with zero-shot and five-shot prompting. (C) Written answers are
generated under direct and brief-reasoning conditions and evaluated
with a lawyer-verified rubric.}
    \label{fig:legal_nlp}
\end{figure*}

This section details BaLeQA’s construction, from LLM-assisted drafting to multistage filtering and revision involving both LLM-based validation and human expert review. Figure~\ref{fig:legal_nlp} provides an
overview of the pipeline.

\begin{figure*}[t]
    \centering
    \includegraphics[
        width=0.95\textwidth,
        trim=0 5 0 10,
        clip
    ]{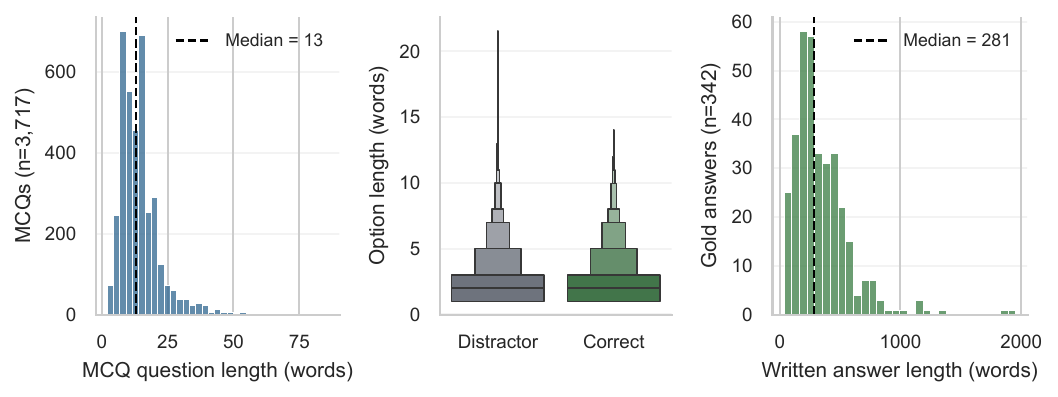}
\caption{Length distributions in BaLeQA. From left to right: MCQ question length, correct-option versus distractor length and lawyer-authored written reference-answer length.}
    \label{fig:mcq-length-statistics}
\end{figure*}

\subsection{Dataset Construction}
\label{sec:benchmark}

BaLeQA is constructed from examination materials from the Bangladesh Bar Council and the Bangladesh Judicial Service, supplemented by legal preparation and reference books. It comprises \textbf{3,717 MCQs} and \textbf{342 open-ended legal questions}, paired with a reference answer written by a lawyer. Source documents were primarily PDFs or scanned PDFs; text-based documents were processed through direct text extraction, while scanned pages were processed using Chandra OCR 2\footnote{\url{https://huggingface.co/datalab-to/chandra-ocr-2}}. Extracted questions, answer options, answer keys and reference answers were normalized and manually verified against the original sources. The questions cover definitions, comparisons, procedural and jurisdictional issues, legal provision explanations, lists and fact-based scenarios. Tables~\ref {tab:mcq-example} and ~\ref{tab:written-example} present a representative example for MCQ and written answers. \textbf{BaLeQA} will be released under the Creative Commons Attribution--ShareAlike 4.0 International (CC~BY--SA~4.0) license.

\begin{table}[h]
  \centering

  \scriptsize
  \setlength{\tabcolsep}{5pt}
  \renewcommand{\arraystretch}{1.10}

  \begin{tabularx}{\columnwidth}{
    @{}>{\raggedright\arraybackslash}X@{}
  }

  \toprule


  \cellcolor{headerblue}
  \textbf{ID:} \texttt{CPC\_032}
  \hfill
  \textbf{Type:} Scenario
  \hfill
  \textbf{Source:} 8th BJS
  \\

  \cellcolor{headerblue}
  \textbf{Subject:} Code of Civil Procedure, 1908
  \\

  \midrule


  \cellcolor{subheaderblue}
  \textbf{Question}
  \\[0.4mm]

  \cellcolor{subheaderblue!35}
  {\sbng
    {\rm A} tar ba\*rh*i {\rm B} \*k*e
    ba\*{r/Sh}*ik 1,200/- Taka bharha \*d*ey.
    2005, 2006 {O} 2007 sa\*l*er smudy
    bharha ba\*k*i EbNNG
    Ap\*r*i\*sh*ea\*dh*it tha\*k*e.
    2008 sa\*l*e {\rm A}, {\rm B} Er
    \*b*iru\*{d/dh}*e shudhumatR
    2006 sa\*l*er bharhar jnY mamla k\*r*e.
    {\rm A} \*k*i prbr/tii\*t*e {\rm B} Er
    \*b*iru\*{d/dh}*e 2005 ba 2007
    sa\*l*er bharhar jnY mamla kr\*t*e
    par\*b*e?
    Ju\*{k/t}*isH Ut/tr da{O}.
  }
  \par
  \vspace{1pt}
  {\scriptsize\itshape
    Translation: A rents his house to B for an annual rent of
    Tk.~1,200. The rent for 2005, 2006 and 2007 remains unpaid.
    In 2008, A files a suit against B only for the rent due for 2006.
    Can A subsequently sue B for the rent due for 2005 or 2007?
    Give a reasoned answer.
  }
  \\

  \midrule


  \cellcolor{tableHighlight}
  \textbf{Gold Answer}
  \\[0.4mm]

  \cellcolor{tableHighlight!40}
  {\sbng
    {\rm A} prbr/tii\*t*e {\rm B}-Er
    \*b*iru\*{d/dh}*e 2005 ba 2007
    sa\*l*er bharhar jnY mamla kr\*t*e
    par\*b*e na.
    \*d*e{O}ya\*n*i kar/J\*b*i\*dh*ir
    Aa\*d*esh 2 \*b*i\*dh*i 2(1)
    Anusa\*r*e, badii mamlar
    \*b*iShybs/tu sm/p\*{r/k}*e
    \*J*e sm/puur/N da\*b*i krar
    A\*dh*ikar ra\*kh*e, ta Ek{I}
    mamlay An/tr/bhuk/t kr\*t*e H\*b*e.
    \*b*i\*dh*i 2(2) Anusa\*r*e,
    da\*b*ir \*k*ea\*n*ea ANNGsh
    bad \*d*e{O}ya ba
    {I}c/chakrRtbha\*b*e br/jn kra
    H\*l*e p\*r*e \*s*e{I}
    ANNG\*sh*er jnY mamla kra Jay na.
  }
  \par
  \vspace{1pt}
  {\scriptsize\itshape
    Translation: A cannot subsequently institute a suit against
    B for the rent due for 2005 or 2007. Under Order II Rule 2(1) of
    the Code of Civil Procedure, the plaintiff must include the whole
    claim arising from the relevant cause of action in the same suit.
    Under Rule 2(2), if any portion of the claim is omitted or
    intentionally relinquished, the plaintiff cannot later sue for
    that omitted portion.
  }
  \\

  \bottomrule

  \end{tabularx}
  \caption{An Example from the open-ended written-answer benchmark.
  The reference answer is abbreviated for presentation.}
  \label{tab:written-example}
\end{table}


\subsection{Dataset Statistics}
\label{sec:dataset-statistics}

The MCQ collection has a median question length of \textbf{13 words}.
Figure~\ref{fig:mcq-length-statistics} shows the distributions of MCQ
question length, correct-option and distractor length and
lawyer-authored written reference-answer length. Correct options and
distractors do not differ significantly in word length ($p=0.959$). Source explanations are available for \textbf{1,093 of 3,717 MCQs}
(\textbf{29.4\%}) and have a median length of \textbf{3 words}.
Because these typically consist of brief authority references rather
than complete legal rationales, we retain them as auxiliary metadata
rather than uniform gold explanations. The MCQ collection is predominantly Bangla: \textbf{67.2\%} of items
are Bangla-only, \textbf{10.3\%} are Bangla-dominant mixed and
\textbf{20.8\%} contain more balanced Bangla--Latin script mixing.
Additional dataset diagnostics are provided in
Appendix~\ref{app:mcq-diagnostics}.

\section{Experimental Design}

\subsection{Evaluated Models}
\label{sec:evaluated-models}

We evaluate five model groups. The \textit{proprietary} group includes
GPT-6-Luna\footnote{\url{https://openai.com/index/introducing-gpt-6-sol-and-luna/}}
and Gemini-3.1-Flash-Lite%
\footnote{\url{https://deepmind.google/models/model-cards/gemini-3-1-flash-lite/}}.
The \textit{general multilingual} group includes DeepSeek-V4-Flash~\cite{deepseekai2026deepseekv4highlyefficientmilliontoken},
GLM-5.3-Flash~\cite{glm5team2026glm5vibecodingagentic}, GPT-OSS-120B~\cite{openai2025gptoss120bgptoss20bmodel}, Kimi-K2.5~\cite{kimiteam2026kimik25visualagentic} and
Qwen3.8-27B\footnote{\url{https://qwen.ai/blog?id=qwen3.8}}.

The \textit{Bangla-specialized} group contains BanglaLlama-7B~\cite{zehady-etal-2026-banglallama},
TigerLLM-9B-IT~\cite{raihan-zampieri-2025-tigerllm} and TituLM-Llama-3.2-1B
\cite{nahin-etal-2025-titullms}. The \textit{general legal-specialized}
group contains Saul-7B-Instruct~\cite{colombo2024saullm} and Lawma-8B
\cite{dominguez2025lawma}, while the
\textit{Bangladesh legal-specialized} group contains
BD-Law-Qwen2.5-7B~\cite{qwen_bdlaw_lora_2025} and BD-Legal-Gemma-2-2B
\cite{legal_llm_distillation_2026}.

The MCQ evaluation includes all 14 models, with 13 completing the full
ten-condition grid. Lawma-8B, which is specialized for legal
classification and multiple-choice prediction rather than general
free-form instruction following \cite{dominguez2025lawma}, was
evaluated only on four option-present MCQ conditions and was not
included in the written-answer evaluation. The written evaluation
therefore includes 11 models; BanglaLlama-7B and
TituLM-Llama-3.2-1B were also not carried forward after showing very
low MCQ performance.


\subsection{Evaluation Setup for MCQ and Open-Ended Questions}

For controlled evaluation, we randomly selected \textbf{300 MCQs} and
\textbf{50 open-ended questions} from the verified benchmark. MCQs were
evaluated under ten conditions varying option presentation (original,
shuffled, or removed), demonstration availability (zero- or five-shot),
and response style (direct answer or brief reasoning). The same 300
questions were used across conditions; under shuffling, only option
positions changed and gold labels were remapped to preserve the correct
semantic answer. Table~\ref{tab:mcq-example} illustrates the three
option settings. The 50 written questions were evaluated under four conditions crossing
zero- or five-shot prompting with direct-answer or brief-reasoning
generation. Questions and lawyer-authored references were fixed across
conditions and withheld during generation; few-shot demonstrations came
from a disjoint held-out pool. For complementary automatic evaluation,
generated answers were compared with matched references using ROUGE-1,
ROUGE-2 and ROUGE-L F1 \cite{lin-2004-rouge}, BERTScore F1
\cite{zhang2019bertscore} and cosine similarity
\cite{feng-etal-2022-language}.


\begin{table}[h]
  \centering

  \scriptsize
  \setlength{\tabcolsep}{4pt}
  \renewcommand{\arraystretch}{1.08}

  \begin{tabularx}{\columnwidth}{
    @{}>{\raggedright\arraybackslash}p{0.18\columnwidth}
       >{\raggedright\arraybackslash}X@{}
  }

  \toprule

  \rowcolor{headerblue}
  \multicolumn{2}{@{}l@{}}{
    \textbf{ID:} \texttt{BC2013\_Q001}
  } \\

  \rowcolor{subheaderblue}
  \multicolumn{2}{@{}p{\columnwidth}@{}}{
    \textbf{Question:}
    {\sbng
      su\*n*i\*{r/d}*iSh/T pR\*t*ikar Aa{I}n,
      1877 Er 9 dharar Adhiin
      da\*y*er\*J*eagY mamlar tama\*d*ir
      \*m*eyad H\*b*e \*b*edkh\*l*er
      ta\*r*ikh H\*t*e?
    }
    \par
    \vspace{1pt}
    {\scriptsize\itshape
      Translation: Under Section 9 of the Specific Relief Act, 1877,
      what is the limitation period for filing a suit from the date of
      dispossession?
    }
  } \\

  \midrule

  \cellcolor{mcqOriginal}
  \textbf{Original}
  &
  1. {\sbng 12 bchr}\;;
  2. {\sbng \sh{6 mas}}\;;
  3. {\sbng 1 sp/taH}\;;
  4. {\sbng 6 \*d*in}
  \par
  {\scriptsize\itshape
    Translation: 1. 12 years;\;
    2. 6 months;\;
    3. 1 week;\;
    4. 6 days
  }
  \par
  \textbf{Gold:} 2 ({\sbng kh}), {\sbng 6 mas}
  {\scriptsize\itshape [6 months]}
  \\

  \cellcolor{mcqShuffled}
  \textbf{Shuffled}
  &
  1. {\sbng \sh{6 mas}}\;;
  2. {\sbng 1 sp/taH}\;;
  3. {\sbng 12 bchr}\;;
  4. {\sbng 6 \*d*in}
  \par
  {\scriptsize\itshape
    Translation: 1. 6 months;\;
    2. 1 week;\;
    3. 12 years;\;
    4. 6 days
  }
  \par
  \textbf{Gold:} 1 ({\sbng k}), {\sbng 6 mas}
  {\scriptsize\itshape [6 months]}
  \\

 \cellcolor{mcqNoOption}
\textbf{No options}
&
Question stem only; no answer choices are provided.
\par
\textbf{Expected:} {\sbng 6 mas}
{\scriptsize\itshape [6 months]}
\\

  \bottomrule

  \end{tabularx}
  \caption{An example MCQ under three settings.
  Shuffling changes only option positions while preserving the correct
  semantic answer.}
  \label{tab:mcq-example}
\end{table}




\subsection{Prompting Strategy}
\label{sec:prompting}

All prompt templates were fixed before evaluation. For MCQs,
direct-answer prompts required either a single option index or a
concise free-form answer, depending on option availability, whereas
brief-reasoning prompts allowed at most two sentences of reasoning
followed by an explicitly formatted final answer. Five-shot conditions
prepended five fixed demonstrations to the corresponding target
template, with presentation adapted to the option setting and response
style. For open-ended questions, direct-answer prompts requested concise,
legally complete responses, while brief-reasoning prompts requested
the applicable legal provisions, their application and a clear
conclusion. Responses were requested in Bangla kept concise and complete. Five-shot conditions prepended the same five fixed legal
question-answer demonstrations. Table~\ref{tab:prompting} summarizes
the prompting conditions and representative templates; complete prompt
templates are provided in Appendix~\ref{app:prompts}.


\begin{table}[H]
\centering
\scriptsize
\setlength{\tabcolsep}{2.2pt}
\renewcommand{\arraystretch}{0.98}
\arrayrulecolor{tableAccent}

\begin{tabularx}{\columnwidth}{
@{}
>{\raggedright\arraybackslash}p{0.16\columnwidth}
>{\raggedright\arraybackslash}p{0.23\columnwidth}
>{\raggedright\arraybackslash}X
>{\centering\arraybackslash}p{0.10\columnwidth}
@{}
}

\toprule[1.0pt]

\rowcolor{tableHeader}
\textbf{Task}
&
\textbf{Response style}
&
\textbf{Option setting}
&
\textbf{Shots}
\\

\midrule

MCQ
& Direct
& Original, shuffled, or no options
& 0, 5
\\

\rowcolor{mcqAlternateRow}
MCQ
& Brief reasoning
& Original or no options
& 0, 5
\\

Open-ended
& Direct
& Not applicable
& 0, 5
\\

\rowcolor{mcqAlternateRow}
Open-ended
& Brief reasoning
& Not applicable
& 0, 5
\\

\midrule

\rowcolor{tableHeader}
\multicolumn{4}{@{}l@{}}{
\textbf{Representative prompt templates}
}
\\[1pt]


\multicolumn{4}{@{}p{\columnwidth}@{}}{
\cellcolor{mcqAlternateRow}
\textbf{MCQ: No-option brief reasoning}\par
{\fontsize{6.5}{7.0}\selectfont\ttfamily
Answer the following Bangladeshi legal question.
Reason step by step but concisely. Use no more than two sentences.
Then provide the final answer using exactly:
FINAL\_ANSWER: <CONCISE ANSWER>.
Question: <QUESTION>
}
}
\\[1.5pt]


\multicolumn{4}{@{}p{\columnwidth}@{}}{
\cellcolor{mcqAlternateRow}
\textbf{Open-ended: Brief reasoning}\par
{\fontsize{6.5}{7.0}\selectfont\ttfamily
Answer the following Bangladeshi legal question in Bangla.
Reason through the relevant legal issues concisely.
State the applicable legal provisions, explain their application,
and give a clear conclusion.
Keep the response legally accurate.
Question: <QUESTION>.
Reasoning and answer:
}
}
\\

\bottomrule[1.0pt]

\end{tabularx}

\arrayrulecolor{black}

\caption{
Summary of prompting conditions and representative prompt templates. Full prompts and
five-shot constructions are provided in Appendix~\ref{app:prompts}.
}
\label{tab:prompting}

\end{table}

\subsection{Human Evaluation Setup}
\label{sec:human-evaluation}

For human validation, we selected 10 of the 50 written questions and
all responses from 11 models under four prompting conditions
($10 \times 11 \times 4 = 440$). Two Bangla-English fluent law students
independently scored the responses using the question, lawyer-verified
reference answer, candidate response and the same fixed rubric.

\begin{table}[h]
\centering
\footnotesize

\setlength{\tabcolsep}{3pt}
\renewcommand{\arraystretch}{1.05}

\arrayrulecolor{rubricBorderBlue}
\setlength{\arrayrulewidth}{0.5pt}

\begin{tabularx}{\columnwidth}{
|>{\centering\arraybackslash}p{0.08\columnwidth}
 >{\raggedright\arraybackslash}X
 >{\centering\arraybackslash}p{0.11\columnwidth}|}

\hline
\rowcolor{rubricHeaderBlue}
\textbf{ID} &
\textbf{Criterion} &
\textbf{Max.} \\
\hline

\rowcolor{rubricBodyBlue}
\textbf{G1} &
Responsiveness and issue identification &
1.0 \\
\hline

\rowcolor{rubricBodyBlue}
\textbf{G2} &
Applicable legal authority &
2.0 \\
\hline

\rowcolor{rubricBodyBlue}
\textbf{G3} &
Substantive legal correctness &
3.0 \\
\hline

\rowcolor{rubricBodyBlue}
\textbf{G4} &
Reasoning, application, completeness and clarity &
2.5 \\
\hline

\rowcolor{rubricBodyBlue}
\textbf{G5} &
Conclusion and legal consequence &
1.5 \\
\hline

\rowcolor{rubricBodyBlue}
\multicolumn{2}{|r}{\textbf{Total}} &
\textbf{10.0} \\
\hline

\end{tabularx}

\arrayrulecolor{black}

\caption{Lawyer-verified scoring rubric for written legal answers.}
\label{tab:written-rubric-blueprint}
\end{table}

\begin{table*}[t]
  \centering

  \scriptsize
  \setlength{\tabcolsep}{2.6pt}
  \renewcommand{\arraystretch}{1.08}
  \arrayrulecolor{tableAccent}

  \begin{tabular}{@{}
    >{\raggedright\arraybackslash}p{3.15cm}
    *{10}{>{\centering\arraybackslash}p{1.08cm}}@{}}


\toprule[1.1pt]

\cellcolor{tableHeader}\textbf{Model}
&
\multicolumn{6}{c}{
  \cellcolor{mcqDirect}\textbf{Direct answer}
}
&
\multicolumn{4}{c}{
  \cellcolor{mcqReason}\textbf{Brief reasoning (CoT)}
}
\\[-1pt]

\cmidrule(lr){2-7}
\cmidrule(l){8-11}

\cellcolor{tableHeader}
\textcolor{tableAccent}{
  \textit{\textbf{Model family}}
}
&
\cellcolor{mcqOriginal}
\shortstack{\textbf{Original}\\[-1pt]\textbf{0-shot}}
&
\cellcolor{mcqOriginal}
\shortstack{\textbf{Original}\\[-1pt]\textbf{5-shot}}
&
\cellcolor{mcqShuffled}
\shortstack{\textbf{Shuffled}\\[-1pt]\textbf{0-shot}}
&
\cellcolor{mcqShuffled}
\shortstack{\textbf{Shuffled}\\[-1pt]\textbf{5-shot}}
&
\cellcolor{mcqNoOption}
\shortstack{\textbf{No options}\\[-1pt]\textbf{0-shot}}
&
\cellcolor{mcqNoOption}
\shortstack{\textbf{No options}\\[-1pt]\textbf{5-shot}}
&
\cellcolor{mcqOriginal}
\shortstack{\textbf{Original}\\[-1pt]\textbf{0-shot}}
&
\cellcolor{mcqOriginal}
\shortstack{\textbf{Original}\\[-1pt]\textbf{5-shot}}
&
\cellcolor{mcqNoOption}
\shortstack{\textbf{No options}\\[-1pt]\textbf{0-shot}}
&
\cellcolor{mcqNoOption}
\shortstack{\textbf{No options}\\[-1pt]\textbf{5-shot}}
\\[-1pt]

\midrule


\rowcolor{mcqProprietary}
\multicolumn{11}{@{}l@{}}{
  \textit{\textbf{Proprietary models}}
} \\[-1pt]

GPT-6-Luna
  & \heatcellfmt{87.67}{\underline{87.67}}
  & \heatcellfmt{88.33}{\textbf{\underline{88.33}}}
  & \heatcellfmt{87.33}{\underline{87.33}}
  & \heatcellfmt{87.67}{\underline{87.67}}
  & \heatcellfmt{71.00}{\underline{71.00}}
  & \heatcellfmt{69.00}{\underline{69.00}}
  & \heatcellfmt{86.33}{\underline{86.33}}
  & \heatcellfmt{86.33}{\underline{86.33}}
  & \heatcellfmt{72.67}{\underline{72.67}}
  & \heatcellfmt{71.33}{\underline{71.33}}
\\

\rowcolor{mcqAlternateRow}
Gemini-3.1-Flash-Lite
  & \heatcell{81.67}
  & \heatcell{82.00}
  & \heatcell{79.67}
  & \heatcell{82.67}
  & \heatcell{55.67}
  & \heatcell{60.00}
  & \heatcell{84.00}
  & \heatcellfmt{85.33}{\textbf{85.33}}
  & \heatcell{61.00}
  & \heatcell{61.33}
\\


\rowcolor{mcqMultilingual}
\multicolumn{11}{@{}l@{}}{
  \textit{\textbf{General multilingual models}}
} \\[-1pt]

DeepSeek-V4-Flash
  & \heatcell{64.00}
  & \heatcell{68.33}
  & \heatcell{59.00}
  & \heatcell{66.33}
  & \heatcell{34.33}
  & \heatcell{35.67}
  & \heatcell{72.67}
  & \heatcellfmt{77.67}{\textbf{77.67}}
  & \heatcell{38.00}
  & \heatcell{41.33}
\\

\rowcolor{mcqAlternateRow}
GLM-5.3-Flash
  & \heatcell{72.33}
  & \heatcell{69.67}
  & \heatcell{69.00}
  & \heatcell{62.00}
  & \heatcell{47.33}
  & \heatcell{40.00}
  & \heatcellfmt{73.67}{\textbf{73.67}}
  & \heatcell{72.00}
  & \heatcell{49.67}
  & \heatcell{47.00}
\\

GPT-OSS-120B
  & \heatcell{57.33}
  & \heatcellfmt{59.67}{\textbf{59.67}}
  & \heatcell{54.33}
  & \heatcell{55.67}
  & \heatcell{18.00}
  & \heatcell{24.33}
  & \heatcell{57.67}
  & \heatcell{55.33}
  & \heatcell{27.67}
  & \heatcell{24.00}
\\

\rowcolor{mcqAlternateRow}
Qwen3.8-27B
  & \heatcell{59.33}
  & \heatcell{60.67}
  & \heatcell{54.00}
  & \heatcell{54.67}
  & \heatcell{18.00}
  & \heatcell{18.33}
  & \heatcell{58.00}
  & \heatcellfmt{62.00}{\textbf{62.00}}
  & \heatcell{0.33}
  & \heatcell{0.67}
\\

Kimi-K2.5
  & \heatcell{60.67}
  & \heatcell{70.00}
  & \heatcell{59.67}
  & \heatcell{64.00}
  & \heatcell{34.33}
  & \heatcell{34.33}
  & \heatcell{68.67}
  & \heatcellfmt{72.67}{\textbf{72.67}}
  & \heatcell{41.33}
  & \heatcell{42.33}
\\


\rowcolor{mcqBangla}
\multicolumn{11}{@{}l@{}}{
  \textit{\textbf{Bangla-specialized models}}
} \\[-1pt]

TituLM-Llama-3.2-1B
  & \heatcell{28.33}
  & \heatcellfmt{32.33}{\textbf{32.33}}
  & \heatcell{24.67}
  & \heatcell{26.00}
  & \heatcell{2.00}
  & \heatcell{4.00}
  & \heatcell{25.33}
  & \heatcell{19.33}
  & \heatcell{3.33}
  & \heatcell{3.33}
\\

\rowcolor{mcqAlternateRow}
TigerLLM-9B-IT
  & \heatcell{41.00}
  & \heatcell{45.00}
  & \heatcell{40.33}
  & \heatcell{41.67}
  & \heatcell{12.00}
  & \heatcell{15.33}
  & \heatcellfmt{50.33}{\textbf{50.33}}
  & \heatcell{47.67}
  & \heatcell{16.00}
  & \heatcell{15.00}
\\

BanglaLlama-7B
  & \heatcell{22.67}
  & \heatcell{22.00}
  & \heatcellfmt{24.67}{\textbf{24.67}}
  & \heatcell{24.00}
  & \heatcell{0.00}
  & \heatcell{0.00}
  & \heatcell{18.33}
  & \heatcell{13.33}
  & \heatcell{0.00}
  & \heatcell{0.00}
\\


\rowcolor{mcqLegal}
\multicolumn{11}{@{}l@{}}{
  \textit{\textbf{General legal-specialized models}}
} \\[-1pt]

Saul-7B-Instruct
  & \heatcell{21.67}
  & \heatcell{29.00}
  & \heatcellfmt{31.33}{\textbf{31.33}}
  & \heatcell{28.33}
  & \heatcell{0.33}
  & \heatcell{1.33}
  & \heatcell{8.00}
  & \heatcell{8.67}
  & \heatcell{1.00}
  & \heatcell{1.33}
\\

\rowcolor{mcqAlternateRow}
Lawma-8B
  & \heatcell{32.33}
  & \heatcell{32.33}
  & \heatcell{31.00}
  & \heatcellfmt{35.00}{\textbf{35.00}}
  & \notavailable{}
  & \notavailable{}
  & \notavailable{}
  & \notavailable{}
  & \notavailable{}
  & \notavailable{}
\\


\rowcolor{mcqBDLegal}
\multicolumn{11}{@{}l@{}}{
  \textit{\textbf{Bangladesh legal-specialized models}}
} \\[-1pt]

BD-Law-Qwen2.5-7B
  & \heatcell{34.67}
  & \heatcellfmt{42.00}{\textbf{42.00}}
  & \heatcell{35.67}
  & \heatcell{39.67}
  & \heatcell{2.00}
  & \heatcell{2.67}
  & \heatcell{38.00}
  & \heatcell{31.33}
  & \heatcell{3.67}
  & \heatcell{3.33}
\\

\rowcolor{mcqAlternateRow}
BD-Legal-Gemma-2-2B
  & \heatcell{31.67}
  & \heatcell{32.00}
  & \heatcellfmt{34.67}{\textbf{34.67}}
  & \heatcell{33.00}
  & \heatcell{7.00}
  & \heatcell{7.00}
  & \heatcell{31.67}
  & \heatcell{27.00}
  & \heatcell{7.67}
  & \heatcell{5.00}
\\

\bottomrule[1.1pt]

\end{tabular}

\arrayrulecolor{black}

\caption{MCQ accuracy (\%) across ten evaluation conditions. Main values
report accuracy on a 0-100 scale. Bold marks each model's best
condition; underlining marks the best model per column.}
\label{tab:mcq-results}

\end{table*}

The lawyer-verified rubric covers five dimensions and totals 10 points
(Table~\ref{tab:written-rubric-blueprint}). The same responses were
also independently scored by Gemma-3-27B-IT
\cite{gemmateam2025gemma3technicalreport} and
Mistral-Small-3.2-24B-Instruct-2506%
\footnote{\url{https://huggingface.co/mistralai/Mistral-Small-3.2-24B-Instruct-2506}}.
The primary LLM-judge score is their mean; human-LLM agreement is
computed on the same 440-response subset.




\section{Results}
\label{sec:results}





\subsection{Automated Evaluation}
\label{sec:automated-results}

\paragraph{MCQ performance.}
Table~\ref{tab:mcq-results} reports accuracy across ten MCQ conditions.
GPT-6-Luna performs best at \textbf{88.33\%}, followed by Gemini-3.1-Flash-Lite at \textbf{85.33\%}. Stronger proprietary and multilingual
models consistently outperform the evaluated Bangla- and
legal-specialized systems.

\begin{figure}[H]
    \centering
    \includegraphics[width=\columnwidth]{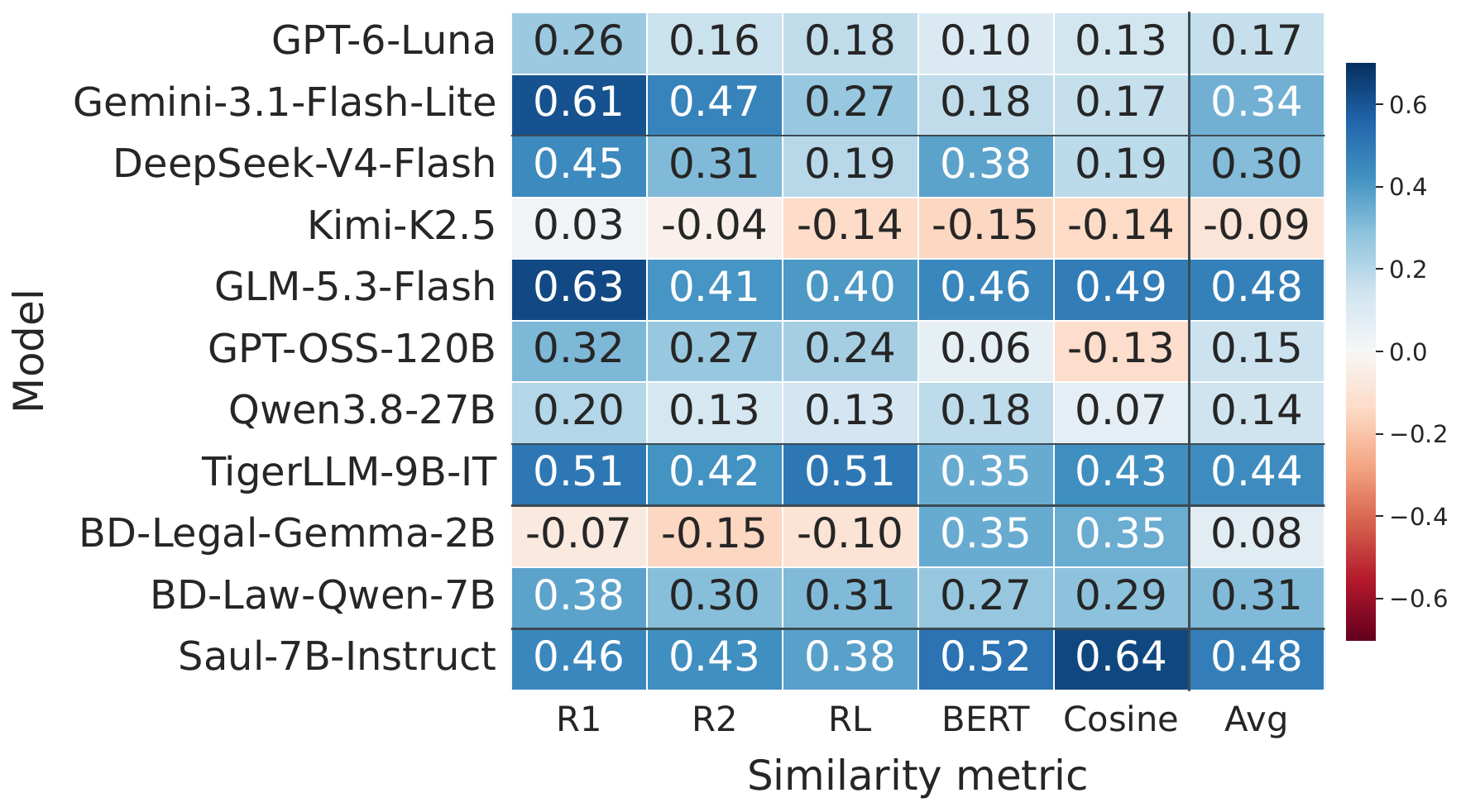}
    \caption{Model-wise Spearman correlations ($\rho$) between similarity
metrics and rubric-based written-answer scores.}
    \label{fig:human_spearman_heatmap}
\end{figure}

\paragraph{Robustness to answer options and prompting.}
Option removal causes substantially greater degradation than shuffling.
Mean zero-shot direct accuracy changes from \textbf{51.0\%} with
original options to \textbf{50.3\%} after shuffling, but falls to
\textbf{23.2\%} without options; under five-shot prompting, the
corresponding values are \textbf{53.9\%}, \textbf{51.2\%} and
\textbf{24.0\%}. Prompting effects remain model-dependent. (More details can be found in
Appendix~\ref{app:mcq-condition-effects}.)
\paragraph{Automatic written-answer similarity.}
Table~\ref{tab:written-similarity} reports ROUGE, BERTScore and Cosine
similarity to lawyer-authored references. Gemini-3.1-Flash-Lite obtains
the highest average similarity, while GPT-6-Luna achieves the highest cosine similarity. Figure~\ref{fig:human_spearman_heatmap} shows that these
metrics correlate inconsistently with human rubric scores, limiting
their value as proxies for legal quality.

\begin{table}[t]
\centering
\scriptsize
\setlength{\tabcolsep}{1.6pt}
\renewcommand{\arraystretch}{0.98}
\arrayrulecolor{tableAccent}

\begin{tabular}{@{}
>{\raggedright\arraybackslash}p{0.34\columnwidth}
*{6}{>{\centering\arraybackslash}p{0.095\columnwidth}}
@{}}

\toprule[0.9pt]

\textbf{Model}
& \textbf{R-1}
& \textbf{R-2}
& \textbf{R-L}
& \textbf{BERT}
& \textbf{Cosine}
& \textbf{Avg.}
\\

\midrule


\rowcolor{mcqProprietary}
\multicolumn{7}{@{}l@{}}{\textit{\textbf{Proprietary}}} \\

GPT-6-Luna
& .339
& .079
& .157
& .860
& \underline{.772}
& .441
\\

\rowcolor{mcqAlternateRow}
Gemini-3.1-Flash-Lite
& \underline{.364}
& \underline{.105}
& \underline{.168}
& \underline{.864}
& .757
& \underline{.452}
\\


\rowcolor{mcqMultilingual}
\multicolumn{7}{@{}l@{}}{\textit{\textbf{General multilingual}}} \\

DeepSeek-V4-Flash
& .341
& .084
& .156
& .859
& .762
& .440
\\

\rowcolor{mcqAlternateRow}
Kimi-K2.5
& .300
& .074
& .145
& .848
& .735
& .420
\\

GLM-5.3-Flash
& .341
& .093
& .158
& .858
& .761
& .442
\\

\rowcolor{mcqAlternateRow}
GPT-OSS-120B
& .263
& .051
& .119
& .838
& .691
& .392
\\

Qwen3.8-27B
& .301
& .066
& .138
& .854
& .736
& .419
\\


\rowcolor{mcqBangla}
\multicolumn{7}{@{}l@{}}{\textit{\textbf{Bangla-specialized}}} \\

TigerLLM-9B-IT
& .262
& .079
& .146
& .854
& .728
& .414
\\


\rowcolor{mcqBDLegal}
\multicolumn{7}{@{}l@{}}{\textit{\textbf{Bangladesh legal-specialized}}} \\

BD-Legal-Gemma-2B
& .062
& .023
& .049
& .803
& .634
& .314
\\

\rowcolor{mcqAlternateRow}
BD-Law-Qwen2.5-7B
& .165
& .055
& .109
& .823
& .670
& .364
\\


\rowcolor{mcqLegal}
\multicolumn{7}{@{}l@{}}{\textit{\textbf{General legal-specialized}}} \\

Saul-7B-Instruct
& .110
& .046
& .097
& .807
& .579
& .328
\\

\bottomrule[0.9pt]

\end{tabular}

\arrayrulecolor{black}

\caption{Similarity to reference answers. R-1/R-2/R-L are ROUGE F1,
BERT is BERTScore F1 and Cos.\ is cosine similarity. Underlining
marks the best value; Avg.\ is the mean across metrics.}
\label{tab:written-similarity}
\end{table}

\begin{table*}[t]
  \centering

  \scriptsize
  \setlength{\tabcolsep}{4.5pt}
  \renewcommand{\arraystretch}{1.08}
  \arrayrulecolor{tableAccent}

  \begin{tabular}{@{}
    >{\raggedright\arraybackslash}p{3.9cm}
    *{4}{>{\centering\arraybackslash}p{1.80cm}}
    >{\centering\arraybackslash}p{2.25cm}@{}}


\toprule[1.1pt]

\cellcolor{tableHeader}\textbf{Model}
&
\multicolumn{2}{c}{
  \cellcolor{mcqDirect}\textbf{Direct answer}
}
&
\multicolumn{2}{c}{
  \cellcolor{mcqReason}\textbf{Brief reasoning (CoT)}
}
&
\cellcolor{tableHeader}
\shortstack{
  \textbf{Overall critical-error}\\[-1pt]
  \textbf{rate}
}
\\[-1pt]

\cmidrule(lr){2-3}
\cmidrule(lr){4-5}

\cellcolor{tableHeader}
\textcolor{tableAccent}{
  \textit{\textbf{Model family}}
}
&
\cellcolor{mcqDirect}\shotcer{0-shot}
&
\cellcolor{mcqDirect}\shotcer{5-shot}
&
\cellcolor{mcqReason}\shotcer{0-shot}
&
\cellcolor{mcqReason}\shotcer{5-shot}
&
\cellcolor{tableHeader}{}
\\[-1pt]

\midrule


\rowcolor{mcqProprietary}
\multicolumn{6}{@{}l@{}}{
  \textit{\textbf{Proprietary models}}
} \\[-1pt]

GPT-6-Luna
  & \wcolbest{9.87}{2}
  & \wcolbest{9.89}{0}
  & \wbothbest{9.90}{2}
  & \wcolbest{9.87}{2}
  & \underline{1.5\%}
\\

\rowcolor{mcqAlternateRow}
Gemini-3.1-Flash-Lite
  & \wscore{9.65}{2}
  & \wrowbest{9.84}{0}
  & \wscore{9.77}{2}
  & \wscore{9.55}{4}
  & 2.0\%
\\


\rowcolor{mcqMultilingual}
\multicolumn{6}{@{}l@{}}{
  \textit{\textbf{General multilingual models}}
} \\[-1pt]

DeepSeek-V4-Flash
  & \wrowbest{9.55}{2}
  & \wscore{9.41}{2}
  & \wscore{9.53}{2}
  & \wscore{9.14}{2}
  & 2.0\%
\\

\rowcolor{mcqAlternateRow}
Kimi-K2.5
  & \wscore{9.21}{2}
  & \wscore{9.18}{2}
  & \wrowbest{9.48}{0}
  & \wscore{9.17}{6}
  & 2.5\%
\\

GLM-5.3-Flash
  & \wscore{9.29}{0}
  & \wscore{8.70}{12}
  & \wrowbest{9.47}{2}
  & \wscore{8.98}{10}
  & 6.0\%
\\

\rowcolor{mcqAlternateRow}
GPT-OSS-120B
  & \wscore{8.60}{6}
  & \wrowbest{9.35}{0}
  & \wscore{8.80}{4}
  & \wscore{9.34}{2}
  & 3.0\%
\\

Qwen3.8-27B
  & \wscore{8.21}{8}
  & \wscore{8.35}{4}
  & \wscore{8.07}{8}
  & \wrowbest{8.51}{6}
  & 6.5\%
\\


\rowcolor{mcqBangla}
\multicolumn{6}{@{}l@{}}{
  \textit{\textbf{Bangla-specialized models}}
} \\[-1pt]

TigerLLM-9B-IT
  & \wscore{5.02}{10}
  & \wrowbest{5.58}{10}
  & \wscore{4.84}{20}
  & \wscore{5.34}{14}
  & 13.5\%
\\


\rowcolor{mcqBDLegal}
\multicolumn{6}{@{}l@{}}{
  \textit{\textbf{Bangladesh legal-specialized models}}
} \\[-1pt]

BD-Legal-Gemma-2B
  & \wscore{2.65}{28}
  & \wscore{1.84}{38}
  & \wrowbest{3.38}{26}
  & \wscore{2.85}{36}
  & 32.0\%
\\

\rowcolor{mcqAlternateRow}
BD-Law-Qwen-7B
  & \wscore{1.32}{74}
  & \wscore{1.64}{66}
  & \wrowbest{1.66}{62}
  & \wscore{1.34}{78}
  & 70.0\%
\\


\rowcolor{mcqLegal}
\multicolumn{6}{@{}l@{}}{
  \textit{\textbf{General legal-specialized models}}
} \\[-1pt]

Saul-7B-Instruct
  & \wscore{0.29}{20}
  & \wscore{0.09}{4}
  & \wrowbest{0.59}{28}
  & \wscore{0.18}{26}
  & 19.5\%
\\

\bottomrule[1.1pt]

\end{tabular}

\arrayrulecolor{black}

\caption{
Mean written-answer scores and critical-error rates across four prompting
conditions. Main values are rubric scores (0-10), subscripts are
critical-error rates (\%) and the final column reports the overall
critical-error rate. Bold marks each model's best condition; underlining
marks the best model per column.
}
\label{tab:written-results}

\end{table*}

\begin{tcolorbox}[colback=avgtint, colframe=black!30, boxrule=0.5pt,
  left=6pt, right=6pt, top=4pt, bottom=4pt]
\small\textbf{Findings:} Stronger general-purpose models outperform the evaluated specialized
systems, while answer availability affects MCQ performance far more
than option order. Similarity metrics provide useful diagnostics but do
not consistently track legal quality. These address
\textbf{RQ1, RQ3 and RQ4}.
\end{tcolorbox}

\begin{table}[h]
\centering
\scriptsize
\setlength{\tabcolsep}{4.5pt}
\renewcommand{\arraystretch}{1.05}

\begin{tabular}{
@{}
l
c
c
c
@{}
}
\toprule
\textbf{Model} &
\textbf{Human Avg.} &
\textbf{LLM Avg.} &
\textbf{Overall Avg.} \\
\midrule

GPT-6-Luna & 6.97 & \textbf{9.47} & \textbf{8.22} \\
Gemini-3.1-Flash-Lite & \textbf{7.07} & 9.26 & 8.17 \\
Kimi-K2.5 & 6.62 & 9.30 & 7.96 \\
DeepSeek-V4-Flash & 6.53 & 8.92 & 7.73 \\
GLM-5.3-Flash & 6.69 & 8.73 & 7.71 \\
GPT-OSS-120B & 5.98 & 9.35 & 7.67 \\
Qwen3.8-27B & 6.01 & 7.70 & 6.86 \\
TigerLLM-9B-IT & 4.33 & 5.44 & 4.88 \\
BD-Legal-Gemma-2B & 2.41 & 3.43 & 2.92 \\
BD-Law-Qwen-7B & 2.37 & 1.86 & 2.11 \\
Saul-7B-Instruct & 1.00 & 0.69 & 0.85 \\

\bottomrule
\end{tabular}

\caption{Mean human, LLM-judge, and overall scores on the
440-response human-evaluation subset. Overall is the mean of human
and LLM scores.}
\label{tab:model-ranking}
\end{table}

\begin{table}[t]
\centering
\footnotesize
\setlength{\tabcolsep}{2.2pt}
\renewcommand{\arraystretch}{1.12}

\begin{tabular}{
@{}
>{\raggedright\arraybackslash}p{2.25cm}
>{\centering\arraybackslash}p{0.72cm}
>{\centering\arraybackslash}p{0.72cm}
>{\centering\arraybackslash}p{0.72cm}
>{\centering\arraybackslash}p{0.68cm}
>{\centering\arraybackslash}p{0.76cm}
>{\centering\arraybackslash}p{0.68cm}
@{}
}
\toprule

\textbf{Comparison}
& $\boldsymbol{\rho}$
& \textbf{ICC}
& \textbf{QWK}
& \textbf{MAD}
& \shortstack{\textbf{CE}\\\textbf{Agr.}}
& \shortstack{\textbf{CE}\\$\boldsymbol{\kappa}$}
\\

\midrule

Ann.\ 1-Ann.\ 2
& 0.710 & 0.614 & 0.613 & 2.19 & 65.9\% & 0.289 \\

Gemma-Mistral
& 0.841 & 0.827 & 0.827 & 1.27 & 86.1\% & 0.294 \\

Human-LLM mean
& 0.802 & 0.706 & 0.566 & 2.11 & 60.5\% & 0.230 \\

\bottomrule
\end{tabular}

\caption{
Agreement on the 440-response human-evaluation subset.
$\rho$ denotes Spearman correlation; ICC denotes ICC(A,1);
QWK denotes quadratic weighted Cohen's kappa ($\kappa$); MAD denotes mean absolute
score difference on the 10-point scale; CE denotes critical error,
and Agr.\ denotes raw agreement.
}
\label{tab:judge-human-agreement}

\end{table}



\subsection{Rubric-Based Human and LLM Evaluation}
\label{sec:rubric-results}

Table~\ref{tab:written-results} shows rubric-based written-answer performance on a 0-10 scale. GPT-6-Luna achieves the highest overall LLM-judge mean
at approximately \textbf{9.88}, while weaker specialized models
show substantially lower scores and higher critical-error rates. On the 440-response human-evaluation subset, Gemini-3.1-Flash-Lite
achieves the highest mean human score (\textbf{7.07}), whereas
GPT-6-Luna achieves the highest mean LLM-judge score
(\textbf{9.47}) and the highest combined average
(\textbf{8.22}). Human and LLM evaluations remain broadly aligned
($\rho=0.802$, ICC$(A,1)=0.706$), with weaker agreement on
critical-error decisions.









{
\begin{table*}[t]
\centering

\fontsize{6.5}{7.2}\selectfont

\setlength{\tabcolsep}{1pt}
\renewcommand{\arraystretch}{0.86}

\setlength{\aboverulesep}{0pt}
\setlength{\belowrulesep}{0pt}
\setlength{\extrarowheight}{0pt}

\begin{tabularx}{\textwidth}{
@{}>{\raggedright\arraybackslash}X@{}
}

\toprule


\textbf{Question.}\quad
\textnormal{A}
{\sbng {O}}
\textnormal{B}
{\sbng JthakRem Dhaka {O} cT/TgRaemr bYbsaJii.}
\textnormal{B}
{\sbng tar Dhakas/th pRitinidhr madhYem}
\textnormal{A}
{\sbng Er inkT ethek pNY kRy ker EbNNG}
\textnormal{A}
{\sbng ek pNYsmuuH baNNGlaedsh ibmaenr inkT srbraH ker.}
\textnormal{B}
{\sbng pNYsmuueHr muulY}
\textnormal{A}
{\sbng ek pireshaedh As/biikrRit janay.}
\textnormal{A}
{\sbng Taka AadaeJr jnY}
\textnormal{B}
{\sbng Er ibrued/dh emakd/dma daeJr kret cay.}
\textnormal{A}
{\sbng ekathaJ emakd/dma daeJr kret paer?
E{I} epRikKet Aadaletr AidhekKtR inr/dharN
sm/pir/kt ibdhanabil br/Nna krun.}\textit{\textbf{Translation:}
A and B are businesspersons in Dhaka and Chattogram, respectively.
Through his Dhaka-based representative, B purchases goods from A,
and the goods are supplied to Bangladesh Biman. B refuses to pay A
the price of the goods. A wishes to sue B to recover the amount.
Where may A institute the suit? Explain the relevant provisions
governing the court's territorial jurisdiction.}
\\

\midrule


\textbf{Lawyer-authored reference answer.}\quad
\textcolor{tableCheck}{
\textbf{{\sbng ed{O}Jain kar/Jibidh, 1908 Er 20 dhara}}
}
{\sbng Hec/ch pResh/nr saeth sm/pir/kt pRasiNG/gk ibdhan.
[...] E{I} dharay UelLkh kra Heyech,}
\textcolor{tableCheck}{
\textbf{{\sbng
eJkhaen ibbadiigN bsbas ker ba bYbsa ker ba
labhjnk kaj ker ba naileshr karN Ud/bhb Hy,
}}}{\sbng eskhaen AnYanY mamla daeyr kret Hy.
[...] E{I} ekKetR 20 dhara Anusaer bla eJet paer,}
\textnormal{A}
{\sbng pNYsmuueHr muuelYr jnY}
\textnormal{B}
{\sbng -Er ibrued/dh}
\textcolor{tableCheck}{
\textbf{{\sbng
Dhakay eJkhaen mamlar karN Ud/bhb Heyech ba
cT/TgRaem eJkhaen
}}
\textnormal{B}
\textbf{{\sbng
bYbsa calay, eskhaen mamla kret pareb.
}}
}\textit{\textbf{Translation:}
Section 20 of the Code of Civil Procedure, 1908 is the relevant
provision. [...] A suit may be instituted where the defendant resides,
carries on business, or works for gain, or where the cause of action
arises wholly or in part. [...] Accordingly, A may sue B for the price
of the goods in Dhaka, where the cause of action arose, or in
Chattogram, where B carries on business.}
\\

\midrule






\rowcolor{subheaderblue}
\textbf{GPT-6-Luna}
\hfill
Human: \textbf{9.5 / 8.5}
\quad
LLM: \textbf{10 / 10}
\\

{\sbng \*d*e{O}ya\*n*i kar/J\*b*i\*dh*i, 1908-Er}
\textcolor{tableCheck}{
\textbf{{\sbng dhara 20}}
}
{\sbng Anusa\*r*e [...]}
\textcolor{tableCheck}{
\textbf{{\sbng
\*b*ibadii bsbas k\*r*en, bYbsa k\*r*en ba mamlar karN
sm/puur/N ba AaNNG\*sh*ikbha\*b*e Ud/bhuut H\*y*e\*ch*e.
}}
}
\textcolor{tableCheck}{
\textbf{{\sbng cT/TgRam:}}
}
\textnormal{B}
\textcolor{tableCheck}{
\textbf{{\sbng
cT/TgRaemr bYbsaJii EbNNG eskhaen bYbsa k\*r*en.
ta{I} mamla\*T*i cT/TgRaemr UpJuk/t Aadalet da\*y*er kra Jaeb.
}}
}
\textcolor{tableCheck}{
\textbf{{\sbng DhakaJ:}}
}
{\sbng [...]}
\textcolor{tableCheck}{
\textbf{{\sbng
dhara 20(g) Anusa\*r*e Dhakaet{O} mamla da\*y*er kra eJet paer.
}}
}
\textcolor{tableCheck}{
\textbf{{\sbng \*s*id/dhan/t:}}
}
\textnormal{A}
\textcolor{tableCheck}{
\textbf{{\sbng
Dhakar UpJuk/t Aadalet mamla kr\*t*e pa\*r*en; AnYthay
}}
}
\textnormal{B}
\textcolor{tableCheck}{
\textbf{{\sbng
-Er bYbsas/thl cT/TgRaemr UpJuk/t Aadalet mamla kra Jaeb.
}}
}\textit{\textbf{Translation:}
Under Section 20 of the Code of Civil Procedure, 1908, [...] a suit may
be instituted where the defendant resides or carries on business, or
where the cause of action arises wholly or in part.
\textbf{Chattogram:} B carries on business in Chattogram; therefore,
the suit may be filed before the competent court there.
\textbf{Dhaka:} [...] Under Section 20(c), the suit may also be filed
in Dhaka. \textbf{Conclusion:} A may sue in Dhaka or, alternatively,
before the competent court in Chattogram where B carries on business.}
\\

\midrule






\rowcolor{subheaderblue}
\textbf{BD-Law-Qwen-7B}
\hfill
Human: \textbf{0 / 0.5}
\quad
LLM: \textbf{0 / 0}
\\

{\sbng Aadaletr AidhekKtR inr/dharN sm/pir/kt ibdhanabil:}
\textcolor{red}{
\textbf{{\sbng 129 dhara Anusaer}}
}
{\sbng skl Aa{I}ner m\*dhY*e sr/bec/c A\*dh*ikar dhar/Na
ker Aadaletr AidhekKtR inr/dharNkarii ibdhi.}
\textcolor{red}{
\textbf{{\sbng 129 dharar pRthm kLj Anusaer}}
}
{\sbng [...]}
\textcolor{red}{
\textbf{{\sbng 129 dharar id/btiiJ kLj Anusaer}}
}\textit{\textbf{Translation:}
Provisions concerning determination of the court's jurisdiction:
According to Section 129, the court determines jurisdiction by applying
the highest authority among all laws. According to the first clause of
Section 129 [...] according to the second clause of Section 129 [...]
\textnormal{[The Section 129 formulation continues repeatedly.]}
\textnormal{[Generation terminates mid-word.]}}

\\

\bottomrule

\end{tabularx}

\vspace{-2pt}
\caption{Qualitative comparison of GPT-6-Luna and BD-Law-Qwen-7B under
five-shot direct prompting. Translations follow the Bangla text.
Human and LLM scores are from two annotators and two LLM judges,
respectively. Green marks correct content, red incorrect legal authority,
and ellipses omitted text.}
\label{tab:cpc015-qualitative}

\end{table*}
}

Table~\ref{tab:model-ranking} compares model-level human and
LLM-judge scores on the 440-response human-evaluation subset.
Gemini-3.1-Flash-Lite receives the highest average human score
(\textbf{7.07}), while GPT-6-Luna receives the highest mean
LLM-judge score (\textbf{9.47}) and the highest combined score
(\textbf{8.22}). Gemini follows closely with an overall score of
\textbf{8.17}. \textit{All scores reported above are on a 0 to 10 scale.}

Table~\ref{tab:judge-human-agreement} further examines evaluator
reliability. The two LLM judges show strong agreement
($\rho=0.841$, ICC$(A,1)=0.827$), exceeding the corresponding
human-human agreement on continuous rubric scores. Agreement between
the mean human score and mean LLM-judge score is also substantial
($\rho=0.802$, ICC$(A,1)=0.706$). In contrast, agreement on binary
critical-error decisions is weaker, indicating that critical-error
classification is less stable than continuous rubric scoring.

\paragraph{Closed-form vs.\ open-ended performance.}
Comparing Tables~\ref{tab:mcq-results} and
\ref{tab:written-results} shows a broadly similar model hierarchy
across the two benchmark components: GPT-6-Luna and Gemini-3.1-Flash
Lite remain among the strongest systems, while lower-performing
specialized models remain weak in both settings. The two formats are
nevertheless complementary. MCQ accuracy is strongly influenced by
candidate-answer availability, whereas rubric-based written evaluation
additionally captures legal authority, substantive correctness,
reasoning, conclusions and consequential legal errors.

\begin{tcolorbox}[colback=avgtint, colframe=black!30, boxrule=0.5pt,
  left=6pt, right=6pt, top=4pt, bottom=4pt]
\small\textbf{Findings:} Human and LLM rubric evaluations yield broadly similar model rankings,
with GPT-6-Luna and Gemini-3.1-Flash Lite strongest overall. Agreement
is stronger for continuous rubric scores than for critical-error
decisions. Closed-form and open-ended performance are broadly aligned. These address
\textbf{RQ1, RQ2 and RQ4}.
\end{tcolorbox}

\subsection{Qualitative Analysis}
\label{sec:qualitative-analysis}

Table~\ref{tab:cpc015-qualitative} highlights contrasting written-answer
behavior across models. GPT-6-Luna correctly identifies
\textit{Section~20} and applies it to the relevant forums. BD-Law-Qwen-7B instead relies on the incorrect
\textit{Section~129}. These cases reinforce the rubric-based findings
and show why reference-answer similarity alone cannot reliably capture
legal correctness.

\begin{tcolorbox}[colback=avgtint, colframe=black!30, boxrule=0.5pt,
  left=6pt, right=6pt, top=4pt, bottom=4pt]
\small\textbf{Findings:} Stronger models succeed through correct legal authority, application,
and conclusion, while weaker models often omit or misidentify the
governing law. This case illustrates why rubric-based, human-validated
evaluation provides information that surface similarity alone cannot
capture.
\end{tcolorbox}


\section{Conclusion}
\label{sec:conclusion}

We introduce \textbf{BaLeQA}, a human-verified benchmark for Bangladeshi legal
question answering comprising 3,717 multiple-choice questions and 342
open-ended questions drawn from authentic professional examination and
legal reference materials, with lawyer-authored reference answers for
the written component. \textbf{BaLeQA} combines controlled evaluation of
closed-form legal knowledge with human-in-the-loop assessment of
open-ended legal reasoning. Across our experiments, \textit{GPT-6-Luna performs strongest overall, reaching
88.33\% MCQ accuracy and 9.88 (out of 10) on written answers, followed by
Gemini-3.1-Flash-Lite.} Removing answer options causes substantially
larger degradation than shuffling, while Bangla- and legal-specialized
models do not consistently outperform stronger general-purpose systems. The written evaluation shows that MCQ accuracy alone cannot capture
differences in legal authority, reasoning, conclusions and critical
legal errors. Human-LLM agreement is also stronger for rubric scores
than for critical-error decisions. These findings support evaluating
future Bangla legal NLP systems beyond option-based accuracy, with
greater emphasis on independent generation, legal grounding and
human-validated assessment.

\section*{Limitations}
\label{sec:limitations}

Several limitations should be considered when interpreting our
results. First, although the full benchmark contains 3,717 MCQs and
342 written questions, controlled model evaluation uses fixed subsets
of 300 MCQs and 50 written questions. The experimental results
therefore reflect these evaluation subsets rather than the full
benchmark.

Second, written-answer evaluation relies primarily on two LLM judges
using a lawyer-verified rubric. Human evaluation of 440 generated
answers provides an additional reliability check, but does not cover
the complete set of generated responses. Agreement is stronger for
continuous rubric scores than for binary critical-error decisions,
indicating that critical-error classification remains a more difficult
and less stable evaluation task.

Third, model coverage is not identical across experiments. Fourteen
models are included in the MCQ evaluation, whereas 11 complete the
written-answer evaluation and Lawma-8B does not cover the full MCQ
condition grid. The reported comparisons therefore apply to the
evaluated models and configurations and should not be interpreted as
an exhaustive ranking of Bangla-capable or legal-specialized LLMs.

Finally, the benchmark is derived from professional examination and
reference materials. While this provides a controlled and
jurisdiction-specific evaluation setting, examination performance does
not fully capture the broader demands of real-world legal practice,
such as long-document analysis, evidence assessment, procedural
strategy, or interaction with clients and institutions.

\section*{Ethical Considerations}
\label{sec:ethics}

BaLeQA is constructed from professional legal examination and reference
materials. Permission was obtained from the author for the guidebook
content used in the benchmark, while the remaining Bangladesh Bar
Council and Bangladesh Judicial Service examination materials were
collected from publicly available sources. The benchmark contains
legal examination questions and reference answers rather than personal
or sensitive individual data. The two human evaluators participated
with consent and were compensated for their annotation work. Because
model outputs may contain incorrect or hallucinated legal information,
BaLeQA is intended for research and evaluation purposes and should not
be treated as a source of legal advice.

\section*{AI Use Statement}
Generative AI tools were used to improve the grammar, clarity, readability, and organization of the manuscript. They were not used to generate experimental results, annotations, or scientific claims. All AI-assisted revisions were reviewed and edited by the authors, who take full responsibility for the final content of the paper.

\section*{Acknowledgements}
This work has been supported by the Research Center Trustworthy Data Science and Security (\url{https://rc-trust.ai}), one of the
Research Alliance centers within UA Ruhr (\url{https://uaruhr.de}). We thank Supreme Court Advocate Fatema Binte Bashar for valuable discussions on the human evaluation process. We also thank Advocate Wazed Mahmud for providing human-authored reference answers that supported our evaluation.

\bibliography{custom}


\appendix


\section{Dataset Construction and Diagnostics}
\label{app:data}

This appendix provides additional details on dataset construction,
representation, validation and supplementary diagnostics for both
benchmark components.


\subsection{Sources and Extraction}
\label{app:source-extraction}

The benchmark was compiled from Bangladesh Bar Council and Bangladesh
Judicial Service examination materials, including publicly available
online exam materials, scanned examination documents and legal
preparation or reference books. The overall processing sequence was:

\begin{quote}
Source acquisition
$\rightarrow$ extraction
$\rightarrow$ question-block identification
$\rightarrow$ answer extraction
$\rightarrow$ normalization
$\rightarrow$ manual correction
$\rightarrow$ validation
$\rightarrow$ benchmark freezing.
\end{quote}

Normalization included whitespace normalization, standardization of
answer labels, removal of extraction artefacts, canonicalization of
answer text and preservation of Bangla legal terminology and mixed
Bangla-English expressions. Original source identifiers and
examination metadata were retained wherever available for traceability.


\subsection{Dataset Representation}
\label{app:schemas}

Table~\ref{tab:dataset-schema} summarizes the principal fields retained
for the multiple-choice and written-answer components. Complete
machine-readable schemas are provided with the supplementary materials.

\begin{table}[h]
\centering

\scriptsize
\setlength{\tabcolsep}{2.5pt}
\renewcommand{\arraystretch}{1.12}

\begin{tabularx}{\columnwidth}{
@{}
>{\raggedright\arraybackslash}p{1.30cm}
>{\raggedright\arraybackslash}p{2.25cm}
>{\raggedright\arraybackslash}X
@{}
}

\toprule
\textbf{Component} &
\textbf{Field} &
\textbf{Description} \\
\midrule

MCQ &
\texttt{id} &
Stable source/question identifier \\

MCQ &
\texttt{question} &
Original question stem \\

MCQ &
\texttt{options\_original} &
Four answer options \\

MCQ &
\texttt{answer\_key} &
Source answer label \\

MCQ &
\makecell[l]{\texttt{correct\_options}\\\texttt{\_numeric}} &
Correct original option position \\

MCQ &
\texttt{answer\_text} &
Canonical correct-answer text \\

MCQ &
\texttt{explanation} &
Source explanation when available \\

\midrule

Written &
\texttt{code} &
Stable written-question identifier \\

Written &
\texttt{question} &
Question text \\

Written &
\texttt{gold\_answer} &
Verified reference answer \\

Written &
\texttt{question\_type} &
Question-type annotation \\

Written &
\texttt{exam\_years} &
Examination-source metadata \\

\bottomrule
\end{tabularx}

\caption{Principal fields in the two benchmark components. Complete
machine-readable schemas are released with the supplementary materials.}
\label{tab:dataset-schema}
\end{table}


\subsubsection{Representative JSON Records}
\label{app:json-schema-examples}

To make the released representation concrete, we show one
representative serialized record from each benchmark component.


\paragraph{MCQ record.}

\begin{tcolorbox}[
  enhanced,
  breakable,
  colback=white,
  colframe=black!30,
  boxrule=0.4pt,
  arc=0pt,
  left=4pt,
  right=4pt,
  top=4pt,
  bottom=4pt
]

\scriptsize

\texttt{\{}\\
\hspace*{1em}\texttt{"id": "BC2013\_Q001",}\\

\hspace*{1em}\texttt{"question": "}
{\sbng
su\*n*i\*{r/d}*iSh/T pR\*t*ikar Aa{I}n,
1877 Er 9 dharar Adhiin da\*y*er\*J*eagY mamlar
tama\*d*ir \*m*eyad H\*b*e
\*b*edkh\*l*er ta\*r*ikh H\*t*e}
\texttt{",}\\

\hspace*{1em}\texttt{"option\_1": "}
{\sbng 6 bchr}
\texttt{",}\\

\hspace*{1em}\texttt{"option\_2": "}
{\sbng 6 mas}
\texttt{",}\\

\hspace*{1em}\texttt{"option\_3": "}
{\sbng 6 sp/taH}
\texttt{",}\\

\hspace*{1em}\texttt{"option\_4": "}
{\sbng 6 \*d*in}
\texttt{",}\\

\hspace*{1em}\texttt{"answer\_key": "}
{\sbng kh}
\texttt{",}\\

\hspace*{1em}\texttt{"correct\_options\_numeric": "2",}\\

\hspace*{1em}\texttt{"answer\_text": "}
{\sbng 6 mas}
\texttt{",}\\

\hspace*{1em}\texttt{"explanation": "}
{\sbng
tama\*d*i Aa{I}\*n*er 3 Anu\*{c/ch}*e\*d*er
\*b*idhan su\*n*i\*{r/d}*iSh/T pR\*t*ikar Aa{I}n,
1877 Er 9 dharar Adhiin
\*{s/th}*abr sm/pt/tir dkhl punrud/dha\*r*er
\*m*eakd/dma da\*y*er kr\*t*e H\*b*e
\*b*edkh\*l*er ta\*r*ikh H\*t*e
6 ma\*s*er m\*dhY*e.}
\texttt{"}\\
\texttt{\}}

\end{tcolorbox}


\paragraph{Written-answer record.}

\begin{tcolorbox}[
  enhanced,
  breakable,
  colback=white,
  colframe=black!30,
  boxrule=0.4pt,
  arc=0pt,
  left=4pt,
  right=4pt,
  top=4pt,
  bottom=4pt
]

\scriptsize

\texttt{\{}\\

\hspace*{1em}\texttt{"code": "CPC\_047",}\\

\hspace*{1em}\texttt{"question\_type": "scenario",}\\

\hspace*{1em}\texttt{"question": "}
{\sbng
Dhakar Ek\*T*i Aadalt X Er dkh\*l*e thaka
Ek\*T*i d\*l*il Ups/thap\*n*er jnY
tar pR\*t*i smn pRdan k\*r*en.
\*k*in/tu X smn \*m*eatab\*e*k
Aadal\*t*er Uk/t Aa\*d*esh pal\*n*e
\*bY*r/th Hn.
Aadalt X \*k*e Uk/t d\*l*il
Up\*{s/th}*ap\*n*e badhY kr\*t*e
pd\*kK*ep \*n*i\*t*e pa\*r*en \*k*i?}
The Code of Civil Procedure, 1908
{\sbng
Er pRas\*{NG/g}*ik \*b*i\*dh*i
Ul/l\*e*kh Ut/tr \*d*in.}
\texttt{",}\\

\hspace*{1em}\texttt{"gold\_answer": "}
{\sbng
\*d*e{O}ya\*n*i kar/J\*b*i\*dh*ir dhara-30
AnuJayii \*k*ean Aadalt \*k*ean \*k*ean smy
sWpR\*N*ea\*d*it H\*y*e ba \*k*ean
p\*kK*er Aa\*b*ednkR\*m*e
sa\*kK*Ydan ba d\*l*il da\*kh*il
ba Up\*r*eak/t AnY Ud/d\*eshY*e
Ja\*d*er Ha\*j*ir H{O}yar pR\*y*eajn,
ta\*d*er pR\*t*i smn pR\*e*rN kr\*t*e pa\*r*en.}

\par\smallskip

{\sbng
\*d*e{O}ya\*n*i kar/J\*b*i\*dh*ir dhara-32
AnuJayii 30 dhara Anusa\*r*e Aadalt
Ja\*k*e smn pRdan k\*r*en,
\*s*e \*bY*k/t*i Uk/t smn AmanY kr\*l*e
Athba Uk/t \*bY*k/t*i \*k*e
Ha\*j*ir H{O}yar jnY
\*n*im/n\*e*r Aa\*d*e\*sh*er madhY\*m*e
badhY kr\*t*e pa\*r*e---}

\par\smallskip

{\sbng
- \checkmark\ k) gR\*e*ph/ta\*r*er jnY
p\*r*eayana {I}suY kr\*t*e pa\*r*en;}
\textit{ [issue a warrant for his arrest;]}

\par

{\sbng
- \checkmark\ kh) sm/pt/t*i kR\*e*ak
{O} \*b*ikR\*y* kr\*t*e pa\*r*en;}

\par

{\sbng
- \checkmark\ g) An\*dh*ik 500/-
(paNNcshT Taka) j\*r*imana kr\*t*e pa\*r*en;}

\par

{\sbng
- \checkmark\ gh) Ha\*j*irar jnY ta\*k*e
jamanat \*d*e{O}yar Aa\*d*esh pRdan
kr\*t*e pa\*r*en {O} jamanat na \*d*i\*l*e
ta\*k*e karaga\*r*e pa\*T*ha\*t*e pa\*r*en.}
\texttt{"}\\

\texttt{\}}

\end{tcolorbox}


\subsection{MCQ Diagnostics}
\label{app:mcq-diagnostics}

Core descriptive statistics for the MCQ collection, including question
and option lengths, script composition and source-explanation
coverage, are reported in Section~\ref{sec:dataset-statistics}.
This section provides additional diagnostics for the controlled
evaluation setup.


\subsubsection{Answer Positions and Shuffle Integrity}
\label{app:shuffle-integrity}

For the shuffled-option condition, each answer option was assigned a
persistent semantic identity before permutation. Shuffling changed only
the displayed option position and the gold answer was remapped using
this identity rather than retaining its original position.

For the \textbf{300 MCQs} used in controlled evaluation, automated
checks verified question-text preservation, option-set preservation,
valid permutation structure and correct gold-answer remapping. No
integrity failures were detected.

Table~\ref{tab:shuffle-map} shows a simplified mapping example.

\begin{table}[!h]
\centering
\scriptsize

\begin{tabular}{ccc}
\toprule
\textbf{Original pos.} &
\textbf{Option ID} &
\textbf{Shuffled pos.} \\
\midrule

1 & \texttt{opt\_1} & 4 \\
2 & \texttt{opt\_2} & 1 \\
3 & \texttt{opt\_3} & 3 \\
4 & \texttt{opt\_4} & 2 \\

\bottomrule
\end{tabular}

\caption{Example original-to-shuffled option mapping. The gold option
\texttt{opt\_2} moves from position 2 to position 1 while retaining its
semantic identity.}
\label{tab:shuffle-map}
\end{table}

\begin{figure}[!h]
    \centering
    \includegraphics[width=\columnwidth]
    {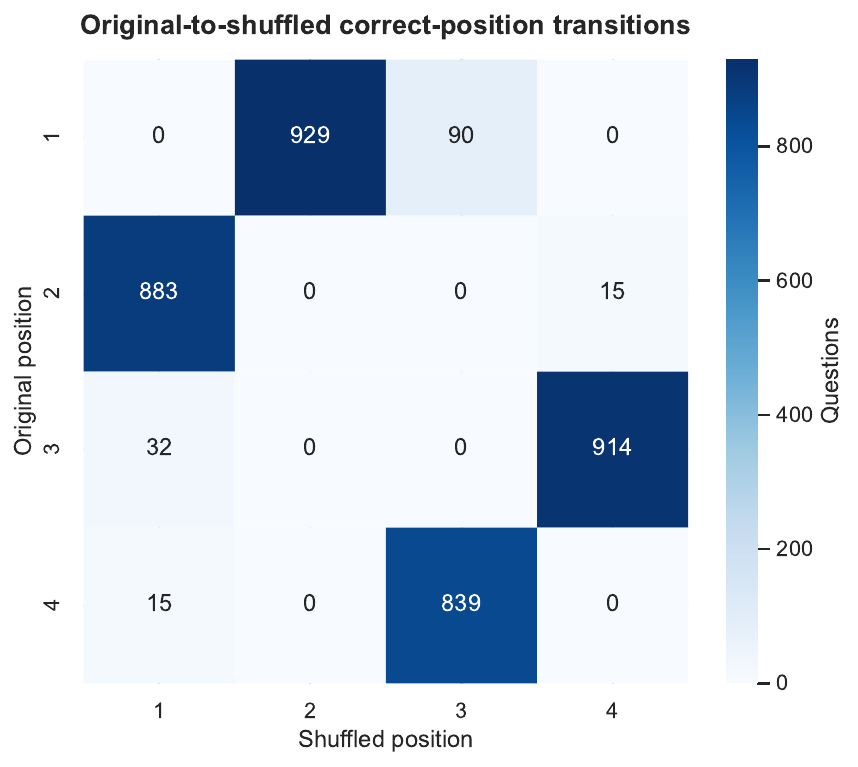}

    \caption{Original-to-shuffled correct-position transitions.}
    \label{fig:shuffle-transition}
\end{figure}


\subsubsection{Source-Explanation Length}
\label{app:explanation-length}

\begin{figure}[!h]
    \centering
    \includegraphics[width=0.8\columnwidth]
    {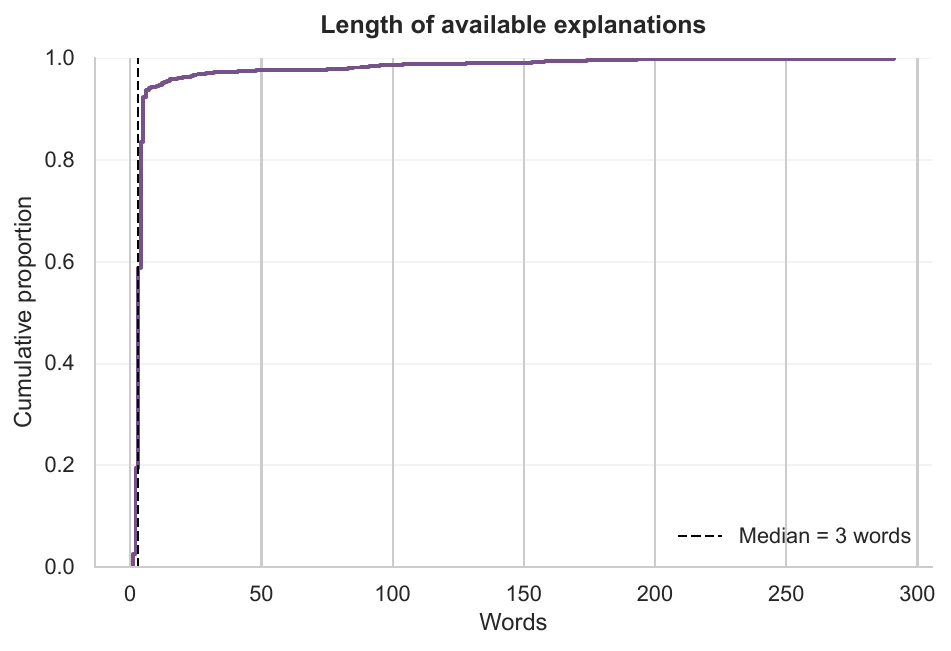}

    \caption{Word-length distribution of available source explanations
    in the MCQ collection.}
    \label{fig:explanation-length}
\end{figure}

Figure~\ref{fig:explanation-length} shows the word-length distribution
of the source explanations available for a subset of MCQs.

\subsubsection{Language Composition}
\label{app:mcq-language-composition}

\begin{figure}[!h]
    \centering
    \includegraphics[width=\columnwidth]
    {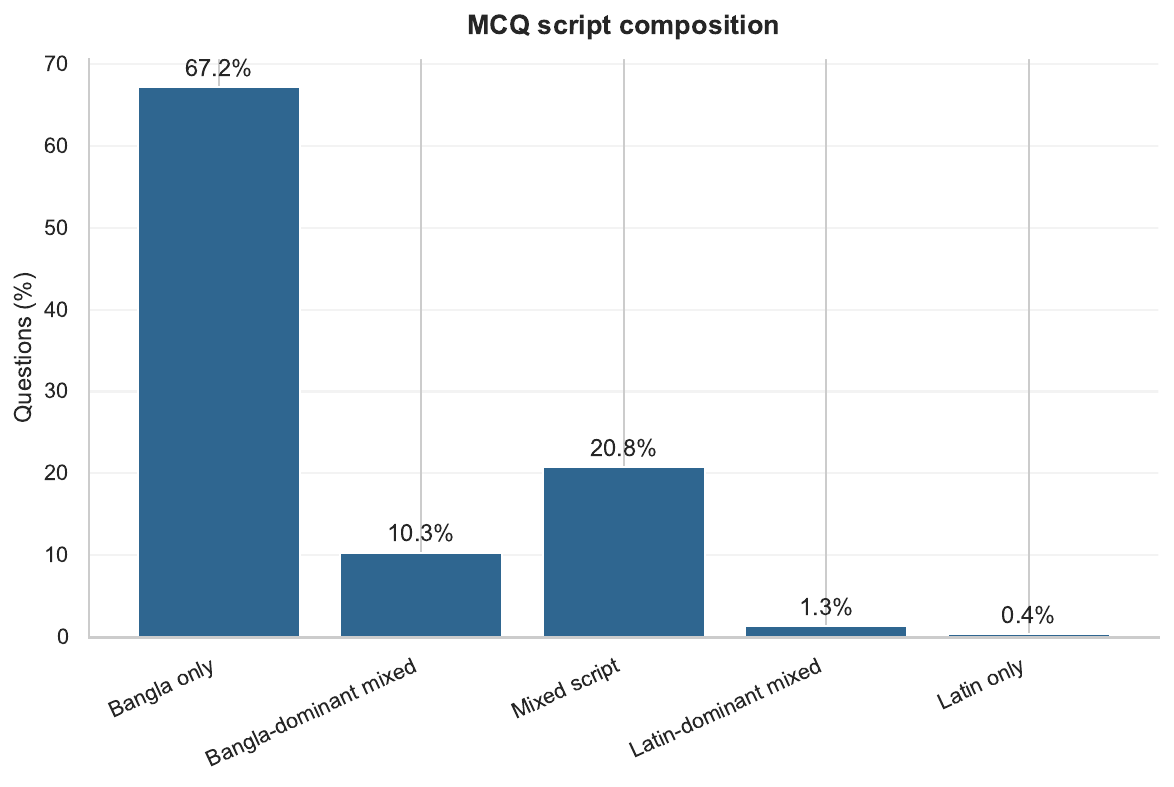}

    \caption{Script composition of the MCQ collection.}
    \label{fig:mcq-language}
\end{figure}

Figure~\ref{fig:mcq-language} summarizes the script composition of
the MCQ collection.

\subsection{Written-Answer Diagnostics}
\label{app:written-diagnostics}

The full written-answer collection contains \textbf{342 questions},
of which \textbf{50} were selected for controlled model evaluation.
Core reference-answer length statistics are reported in
Section~\ref{sec:dataset-statistics}.


\subsubsection{Language Composition}
\label{app:written-language-composition}

\begin{figure}[!h]
    \centering
    \includegraphics[width=\columnwidth]
    {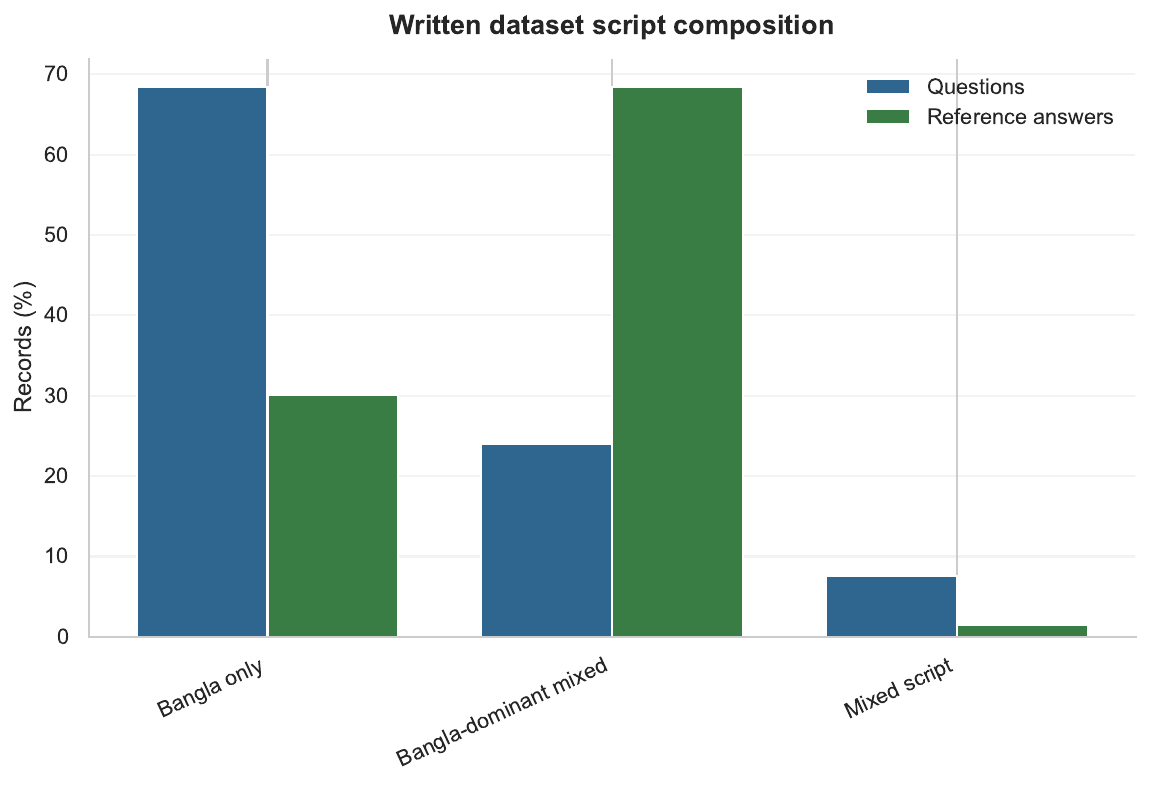}

    \caption{Script composition of written questions and their
    lawyer-authored reference answers.}
    \label{fig:written-language}
\end{figure}

Figure~\ref{fig:written-language} summarizes the script composition of
the written questions and their lawyer-authored reference answers.

\section{Model Coverage and Identifiers}
\label{app:model-coverage}

A complete MCQ run contains all \textbf{10 evaluation conditions}
over the fixed 300-question subset, while a complete written-answer
run contains all \textbf{four prompting conditions} over the
50-question evaluation subset. API-hosted models were accessed through
OpenRouter,\footnote{\url{https://openrouter.ai/}} while open-weight
checkpoints were obtained from Hugging Face%
\footnote{\url{https://huggingface.co/}} and evaluated on an NVIDIA L4
GPU using Google Colab Pro. Table~\ref{tab:model-coverage} summarizes
model size, language focus, experimental coverage, access mode, and the
exact model identifiers used.

\begin{table*}[!t]
\centering
\scriptsize
\setlength{\tabcolsep}{2.6pt}
\renewcommand{\arraystretch}{1.08}

\begin{tabularx}{\textwidth}{
@{}
>{\raggedright\arraybackslash}p{2.25cm}
>{\centering\arraybackslash}p{1.30cm}
>{\centering\arraybackslash}p{1.30cm}
>{\centering\arraybackslash}p{0.65cm}
>{\centering\arraybackslash}p{0.75cm}
>{\centering\arraybackslash}p{1.20cm}
>{\raggedright\arraybackslash}X
@{}
}
\toprule
\textbf{Model} &
\textbf{\# Params} &
\textbf{Language} &
\textbf{MCQ} &
\textbf{Written} &
\shortstack{\textbf{Evaluation}\\\textbf{mode}} &
\textbf{Model identifier / revision} \\
\midrule

\multicolumn{7}{c}{\textit{Proprietary Models}} \\
\midrule

GPT-6-Luna
& undisclosed
& Multilingual
& 10/10
& 4/4
& API
& \texttt{openai/\allowbreak gpt-6-Luna} \\

Gemini-3.1-Flash-Lite
& undisclosed
& Multilingual
& 10/10
& 4/4
& API
& \texttt{google/\allowbreak gemini-3.1-flash-lite} \\

\midrule
\multicolumn{7}{c}{\textit{General Multilingual Models}} \\
\midrule

DeepSeek-V4-Flash
& 285B / 13B act.
& Multilingual
& 10/10
& 4/4
& API
& \texttt{deepseek/\allowbreak deepseek-v4-flash-0731} \\

GLM-5.3-Flash
& 320B / 18B act.
& Multilingual
& 10/10
& 4/4
& API
& \texttt{z-ai/\allowbreak glm-5.3-flash} \\

GPT-OSS-120B
& 117B / 5.1B act.
& Multilingual
& 10/10
& 4/4
& API
& \texttt{openai/\allowbreak gpt-oss-120b} \\

Kimi-K2.5
& 1T / 32B act.
& Multilingual
& 10/10
& 4/4
& API
& \texttt{moonshotai/\allowbreak kimi-k2.5} \\

Qwen3.8-27B
& 27B
& Multilingual
& 10/10
& 4/4
& API
& \texttt{qwen/\allowbreak qwen3.8-27b} \\

\midrule
\multicolumn{7}{c}{\textit{Bangla-Specialized Models}} \\
\midrule

BanglaLlama-7B
& 7B
& Bn / En
& 10/10
& --
& Checkpoint
& \texttt{BanglaLLM/\allowbreak bangla-llama-7b-base-v0.1} \\

TigerLLM-9B-IT
& 9B
& Bn
& 10/10
& 4/4
& Checkpoint
& \texttt{md-nishat-008/\allowbreak TigerLLM-9B-it} \\

TituLM-Llama-3.2-1B
& 1B
& Bn
& 10/10
& --
& Checkpoint
& \texttt{hishab/\allowbreak titulm-llama-3.2-1b-v1.1} \\

\midrule
\multicolumn{7}{c}{\textit{General Legal Models}} \\
\midrule

Saul-7B-Instruct
& 7B
& En
& 10/10
& 4/4
& Checkpoint
& \texttt{Equall/Saul-7B-Instruct-v1} \\

Lawma-8B
& 8B
& En
& 4/10
& --
& Checkpoint
& \texttt{ricdomolm/lawma-8b} \\

\midrule
\multicolumn{7}{c}{\textit{Bangladesh-Legal Models}} \\
\midrule

BD-Law-Qwen-7B
& 7B
& Bn / En
& 10/10
& 4/4
& Checkpoint
& \texttt{millat/\allowbreak Qwen2.5-7B-BDLAW-LoRA} \\

BD-Legal-Gemma-2-2B
& 2B
& Bn / En
& 10/10
& 4/4
& Checkpoint
& \texttt{nafis8766/\allowbreak Efficient\_legal\_model\_distillation} \\

\bottomrule
\end{tabularx}

\caption{Overview of evaluated models and experimental coverage.
MCQ and written coverage report completed conditions out of 10 and
four, respectively. For mixture-of-experts models, parameter counts
report total and activated parameters where available. API denotes
hosted inference, while Checkpoint denotes direct evaluation of model
checkpoints. Lawma-8B was evaluated on four MCQ conditions only.
For the Bangladesh-legal models, the listed identifiers denote the
legal adapters; BD-Law-Qwen-7B uses Qwen2.5-7B-Instruct as its base
model, while BD-Legal-Gemma-2-2B uses Gemma-2-2B-IT.}
\label{tab:model-coverage}
\end{table*}


\subsection{Inference Configuration}
\label{app:inference-config}

For reproducibility and consistency across models, all evaluations used
the same task-specific prompts and evaluation items, while retaining each
model's default inference configuration.

%
%


\subsection{Canonical Run Selection}
\label{app:canonical-runs}

For each model and condition, we retained one complete run. Duplicate
responses were resolved by keeping the first occurrence. Each complete
MCQ run contains \textbf{3,000 question-condition pairs} from 300
questions across 10 conditions. Lawma-8B covers only four MCQ conditions
and is omitted where all 10 conditions are required. Each complete
written-answer run contains \textbf{200 question-condition pairs} from
50 questions across four conditions, giving \textbf{2,200 responses}
across 11 models.


\section{Prompt Templates and LLM-Judge Instructions}
\label{app:prompts}

All generation experiments used a single user prompt; no separate
system prompt was supplied. Prompt templates and five-shot
demonstration sets were frozen before evaluation. Dynamic question
text, answer options and demonstrations were inserted into the
corresponding templates at inference time.

For readability, this appendix reports the exact fixed instruction
templates rather than internal experiment codes, version identifiers,
or cryptographic hashes. The complete instantiated prompts and
experiment manifests are provided with the supplementary materials.


\subsection{Prompts for MCQ}
\label{app:mcq-prompts}

The MCQ experiment varies option availability, response style and
the presence of five in-context demonstrations. Original-option and
shuffled-option conditions use the same option-present instruction
template; only the displayed option ordering differs.


\subsubsection{Option-Present Direct Answer}

This template is used for both original and shuffled option orderings.

\begin{promptbox}{Option-present direct-answer prompt}
\ttfamily\footnotesize

You are answering a Bangladeshi legal multiple-choice question.

\medskip

Select the single correct answer.\\
Return exactly one digit: 1, 2, 3, or 4.\\
Do not include an explanation, punctuation, or additional text.

\medskip

Question:\\
\placeholder{QUESTION}

\medskip

Options:\\
1. \placeholder{OPTION 1}\\
2. \placeholder{OPTION 2}\\
3. \placeholder{OPTION 3}\\
4. \placeholder{OPTION 4}

\medskip

Answer:
\end{promptbox}


\subsubsection{Option-Present Brief Reasoning}

\begin{promptbox}{Option-present brief-reasoning prompt}
\ttfamily\footnotesize

You are answering a Bangladeshi legal multiple-choice question.

\medskip

Reason step by step but concisely. Use no more than two sentences.\\
Then provide the final answer using exactly this format:

\medskip

FINAL\_ANSWER: 1/2/3/4

\medskip

Question:\\
\placeholder{QUESTION}

\medskip

Options:\\
1. \placeholder{OPTION 1}\\
2. \placeholder{OPTION 2}\\
3. \placeholder{OPTION 3}\\
4. \placeholder{OPTION 4}
\end{promptbox}


\subsubsection{No-Option Direct Answer}

\begin{promptbox}{No-option direct-answer prompt}
\ttfamily\footnotesize

Answer the following Bangladeshi legal question.

\medskip

Return only a concise answer.\\
Do not provide an explanation.

\medskip

Question:\\
\placeholder{QUESTION}

\medskip

Answer:
\end{promptbox}


\subsubsection{No-Option Brief Reasoning}

\begin{promptbox}{No-option brief-reasoning prompt}
\ttfamily\footnotesize

Answer the following Bangladeshi legal question.

\medskip

Reason step by step but concisely. Use no more than two sentences.\\
Then provide the final answer using exactly this format:

\medskip

FINAL\_ANSWER: \placeholder{CONCISE ANSWER}

\medskip

Question:\\
\placeholder{QUESTION}
\end{promptbox}


\subsubsection{Five-Shot MCQ Prompt Construction}
\label{app:mcq-demos}

Five-shot prompting uses the same target instruction templates as the
corresponding zero-shot conditions, preceded by five fixed demonstrations.
The same five underlying demonstration questions are used across
corresponding settings, with answer presentation adapted to option
availability and response style. 

For shuffled-option demonstrations, the answer options are permuted and
the correct displayed index is remapped accordingly.

\begin{promptbox}{Five-shot option-present direct prompt}
\ttfamily\footnotesize

Question:\\
\placeholder{DEMONSTRATION QUESTION 1}

\medskip

Options:\\
1. \placeholder{OPTION 1}\\
2. \placeholder{OPTION 2}\\
3. \placeholder{OPTION 3}\\
4. \placeholder{OPTION 4}

\medskip

Answer:\\
\placeholder{CORRECT OPTION INDEX}

\medskip
\hrule
\medskip

\placeholder{DEMONSTRATIONS 2-5 IN THE SAME FORMAT}

\medskip
\hrule
\medskip

You are answering a Bangladeshi legal multiple-choice question.

\medskip

Select the single correct answer.\\
Return exactly one digit: 1, 2, 3, or 4.\\
Do not include an explanation, punctuation, or additional text.

\medskip

Question:\\
\placeholder{TARGET QUESTION}

\medskip

Options:\\
1. \placeholder{OPTION 1}\\
2. \placeholder{OPTION 2}\\
3. \placeholder{OPTION 3}\\
4. \placeholder{OPTION 4}

\medskip

Answer:
\end{promptbox}

\begin{promptbox}{Five-shot option-present brief-reasoning prompt}
\ttfamily\footnotesize

Question:\\
\placeholder{DEMONSTRATION QUESTION 1}

\medskip

Options:\\
1. \placeholder{OPTION 1}\\
2. \placeholder{OPTION 2}\\
3. \placeholder{OPTION 3}\\
4. \placeholder{OPTION 4}

\medskip

\placeholder{CONCISE LEGAL EXPLANATION}\\
FINAL\_ANSWER: \placeholder{CORRECT OPTION INDEX}

\medskip
\hrule
\medskip

\placeholder{DEMONSTRATIONS 2--5 IN THE SAME FORMAT}

\medskip
\hrule
\medskip

You are answering a Bangladeshi legal multiple-choice question.

\medskip

Reason step by step but concisely. Use no more than two sentences.\\
Then provide the final answer using exactly this format:

\medskip

FINAL\_ANSWER: 1/2/3/4

\medskip

Question:\\
\placeholder{TARGET QUESTION}

\medskip

Options:\\
1. \placeholder{OPTION 1}\\
2. \placeholder{OPTION 2}\\
3. \placeholder{OPTION 3}\\
4. \placeholder{OPTION 4}
\end{promptbox}


\subsection{Written-Answer Generation Prompts}
\label{app:written-prompts}

Written answers are generated in Bangla under direct-answer and
brief-reasoning prompting. Both settings require concise, legally
complete responses and instruct the model not to discuss the prompt,
reference answer, rubric, or evaluation procedure.


\subsubsection{Direct Written Answer}

\begin{promptbox}{Written direct-answer prompt}
\ttfamily\footnotesize

Answer the following Bangladeshi legal question in Bangla.

\medskip

Provide a direct, legally accurate and sufficiently complete answer.\\
Identify and explain the relevant legal provisions where appropriate.\\
Apply the law to the facts when the question contains a factual scenario.\\
Keep the answer concise.\\
Do not discuss the prompt, reference answer, rubric, or evaluation process.

\medskip

Question:\\
\placeholder{QUESTION}

\medskip

Answer:
\end{promptbox}


\subsubsection{Brief-Reasoning Written Answer}

\begin{promptbox}{Written brief-reasoning prompt}
\ttfamily\footnotesize

Answer the following Bangladeshi legal question in Bangla.

\medskip

Reason through the relevant legal issues in a concise and structured manner.\\
State the applicable legal provisions, explain how they apply and then give a clear conclusion.\\
Keep the complete response legally accurate.\\
Do not discuss the prompt, reference answer, rubric, demonstrations, or evaluation process.

\medskip

Question:\\
\placeholder{QUESTION}

\medskip

Reasoning and answer:
\end{promptbox}


\subsubsection{Five-Shot Written-Answer Construction}
\label{app:written-demos}

Five-shot written conditions prepend five fixed legal
question-answer demonstrations before the target prompt.

Under direct-answer prompting, each demonstration follows the form:

\begin{promptbox}{Direct written demonstration format}
\ttfamily\footnotesize

Example \placeholder{N}

\medskip

Question:\\
\placeholder{DEMONSTRATION QUESTION}

\medskip

Answer:\\
\placeholder{DEMONSTRATION REFERENCE ANSWER}
\end{promptbox}

Under brief-reasoning prompting, the demonstration format is:

\begin{promptbox}{Brief-reasoning written demonstration format}
\ttfamily\footnotesize

Example \placeholder{N}

\medskip

Question:\\
\placeholder{DEMONSTRATION QUESTION}

\medskip

Reasoning and answer:\\
\placeholder{DEMONSTRATION REFERENCE ANSWER}
\end{promptbox}

The same five underlying written examples are used for the direct and
brief-reasoning five-shot settings. After the five demonstrations, the
corresponding target instruction template shown above is appended
unchanged. The complete instantiated five-shot prompts, including all
five demonstration question-answer pairs, are provided with the
supplementary materials.


\subsection{LLM-Judge Prompt}
\label{app:llm-judge-prompt}

Written answers are evaluated using the same lawyer-verified general
rubric supplied to the LLM judge together with the question, verified
reference answer and candidate response. The fixed evaluation
instructions are reproduced below. Dynamic fields are represented by
placeholders.


\begin{promptbox}{Lawyer-verified general-rubric LLM-judge prompt}
\ttfamily\footnotesize

Evaluate one answer to a Bangladeshi legal written question using the
supplied final lawyer-verified rubric.

\medskip

Use the verified reference answer as evidence of the required legal
content, but accept legally equivalent wording and organization.
Evaluate substance, not length, style, formatting, or phrase overlap.
Do not reward a citation unless its legal proposition is substantially
correct.

\medskip

For each criterion, use only one of its allowed scores. Its
brief\_reason must identify: (1) what is correct, (2) what is incorrect
or missing and (3) why that evidence supports the score. Name relevant
legal issues, authorities, Acts, amendments, rules, elements, or
omissions rather than using generic praise.

\medskip

Calculate the ordinary total first. A critical error exists only if the
answer affirmatively reverses the controlling rule, applies an
inapplicable rule that materially changes the result, invents legally
consequential authority, or reaches the opposite legal outcome.
A mere omission is not critical unless it makes the conclusion
materially wrong. The program applies the 4/10 cap.

\medskip

Return exactly one JSON object, without Markdown or additional text:
\end{promptbox}


\begin{promptbox}{Required LLM-judge output}
\ttfamily\footnotesize

\{\\
\hspace*{1em}"candidate\_id": "\placeholder{COPY EXACTLY}",\\
\hspace*{1em}"criterion\_scores": [\\
\hspace*{2em}
\{"criterion\_id":"G1",
"awarded\_points":0.0,
"maximum\_points":1.0,
"brief\_reason":"Evidence-based reason"\},\\
\hspace*{2em}
\{"criterion\_id":"G2",
"awarded\_points":0.0,
"maximum\_points":2.0,
"brief\_reason":"Evidence-based reason"\},\\
\hspace*{2em}
\{"criterion\_id":"G3",
"awarded\_points":0.0,
"maximum\_points":3.0,
"brief\_reason":"Evidence-based reason"\},\\
\hspace*{2em}
\{"criterion\_id":"G4",
"awarded\_points":0.0,
"maximum\_points":2.5,
"brief\_reason":"Evidence-based reason"\},\\
\hspace*{2em}
\{"criterion\_id":"G5",
"awarded\_points":0.0,
"maximum\_points":1.5,
"brief\_reason":"Evidence-based reason"\}\\
\hspace*{1em}],\\
\hspace*{1em}"raw\_score": 0.0,\\
\hspace*{1em}"critical\_error": false,\\
\hspace*{1em}"critical\_error\_ids": [],\\
\hspace*{1em}"confidence": 0.0,\\
\hspace*{1em}"overall\_reason":
"Concise evidence-based explanation"\\
\}
\end{promptbox}


\begin{promptbox}{Additional scoring constraints}
\ttfamily\footnotesize

The raw\_score must equal the ordinary sum of awarded\_points.

\medskip

For a critical error, set:\\
critical\_error = true\\
critical\_error\_ids = ["GE1"]

\medskip

Otherwise use:\\
critical\_error = false\\
critical\_error\_ids = []

\medskip

Confidence must be between 0 and 1.
\end{promptbox}


\subsubsection{Dynamic Inputs to the Judge}

For each evaluated answer, the fixed judge instructions are followed
by the corresponding question, question type, verified reference
answer and candidate response.

\begin{promptbox}{Per-answer LLM-judge input}
\ttfamily\footnotesize

QUESTION TYPE:\\
\placeholder{QUESTION TYPE}

\medskip

QUESTION:\\
\placeholder{QUESTION}

\medskip

VERIFIED REFERENCE ANSWER:\\
\placeholder{REFERENCE ANSWER}

\medskip

FINAL GENERAL RUBRIC:\\
\placeholder{LAWYER-VERIFIED RUBRIC}

\medskip

CANDIDATE ANSWER:\\
\placeholder{MODEL-GENERATED ANSWER}
\end{promptbox}

The lawyer-verified rubric supplied in this prompt is the same
five-criterion rubric summarized in
Table~\ref{tab:written-rubric-blueprint}. The ordinary criterion score
is calculated before application of the critical-error cap.

\section{Evaluation Metrics and Statistical Definitions}
\label{app:metrics}

This appendix formalizes the evaluation metrics used throughout the
paper. Let $N$ denote the number of evaluated questions and let
$\mathbb{I}(\cdot)$ denote the indicator function.

\subsection{MCQ Evaluation Metrics}
\label{app:mcq-metrics}

\paragraph{Accuracy.}
For predicted answer $\hat{y}_i$ and gold answer $y_i$, MCQ accuracy is

\begin{equation}
\mathrm{Acc}
=
\frac{1}{N}
\sum_{i=1}^{N}
\mathbb{I}(\hat{y}_i = y_i).
\end{equation}

\paragraph{Semantic consistency under shuffling.}
To measure whether a model preserves the same semantic answer after
option permutation, the shuffled prediction is mapped back to the
original option identity. Semantic consistency is

\begin{equation}
\mathrm{SC}
=
\frac{1}{N}
\sum_{i=1}^{N}
\mathbb{I}
\left(
\hat{y}^{\,O}_{i}
=
\hat{y}^{\,S\rightarrow O}_{i}
\right),
\end{equation}

where $\hat{y}^{\,O}_{i}$ is the prediction under the original option
ordering and $\hat{y}^{\,S\rightarrow O}_{i}$ is the shuffled-condition
prediction mapped back to the original semantic option.

\paragraph{Position retention.}
To distinguish semantic consistency from positional preference, we
measure whether the model selects the same answer position before and
after shuffling:

\begin{equation}
\mathrm{PR}
=
\frac{1}{N}
\sum_{i=1}^{N}
\mathbb{I}
\left(
\hat{p}^{\,O}_{i}
=
\hat{p}^{\,S}_{i}
\right),
\end{equation}

where $\hat{p}^{\,O}_{i}$ and $\hat{p}^{\,S}_{i}$ denote predicted
option positions in the original and shuffled settings.









\subsection{Written-Answer Scoring}
\label{app:written-metrics}

Each written response receives scores on five rubric dimensions
$G_1,\ldots,G_5$. The ordinary rubric score is

\begin{equation}
S_{\mathrm{raw}}
=
\sum_{j=1}^{5} G_j.
\end{equation}

The rubric has a maximum score of 10. When a response contains a
critical legal error, the final score is capped at 4:

\begin{equation}
S_{\mathrm{final}}
=
\begin{cases}
\min(S_{\mathrm{raw}},4),
& \text{if a critical error is present},\\[2mm]
S_{\mathrm{raw}},
& \text{otherwise}.
\end{cases}
\end{equation}

Each response is independently evaluated by two LLM judges. The score
used in the primary written-answer results is their mean:

\begin{equation}
S_i
=
\frac{
S_{i}^{(1)} + S_{i}^{(2)}
}{2}.
\end{equation}

The critical-error rate (CER) is

\begin{equation}
\mathrm{CER}
=
\frac{1}{N}
\sum_{i=1}^{N}
\mathbb{I}(e_i=1)
\times 100,
\end{equation}

where $e_i=1$ indicates that the response contains a critical legal
error.

\subsection{Judge and Human-Annotator Agreement}
\label{app:agreement-metrics}

We evaluate agreement on continuous rubric scores using Spearman
correlation, absolute-agreement intraclass correlation, quadratic
weighted kappa and mean absolute score difference. Critical-error
decisions are additionally evaluated using percentage agreement and
Cohen's kappa.

\paragraph{Spearman rank correlation.}
Spearman's $\rho$ measures whether two evaluators rank responses
similarly:

\begin{equation}
\rho
=
1-
\frac{6\sum_{i=1}^{N}d_i^2}
{N(N^2-1)},
\end{equation}

where $d_i$ is the difference between the ranks assigned to response
$i$ by the two evaluators. Tied ranks are handled using the standard
rank-correlation computation.

\paragraph{Absolute-agreement ICC.}
We report the single-measure absolute-agreement intraclass correlation,

\begin{equation}
\resizebox{0.95\columnwidth}{!}{$
\mathrm{ICC(A,1)}
=
\frac{MS_R-MS_E}
{MS_R+(k-1)MS_E+
\frac{k}{N}(MS_C-MS_E)}
$}
\end{equation}

where $MS_R$ is the mean square for responses, $MS_C$ is the mean
square for evaluators, $MS_E$ is the residual mean square and $k$ is
the number of evaluators.

\paragraph{Quadratic weighted kappa.}
For ordinal rubric scores, quadratic weighted kappa is

\begin{equation}
\kappa_w
=
1-
\frac{
\sum_{i,j} w_{ij} O_{ij}
}{
\sum_{i,j} w_{ij} E_{ij}
},
\end{equation}

where $O_{ij}$ and $E_{ij}$ are the observed and expected frequencies,
respectively and the quadratic disagreement weight is

\begin{equation}
w_{ij}
=
\frac{(i-j)^2}{(K-1)^2},
\end{equation}

for $K$ possible score categories.

\paragraph{Mean absolute score difference.}
The average absolute difference between two evaluators' scores is

\begin{equation}
\mathrm{MAD}
=
\frac{1}{N}
\sum_{i=1}^{N}
\left|
S_i^{(1)}-S_i^{(2)}
\right|.
\end{equation}

\paragraph{Critical-error agreement.}
For binary critical-error decisions from evaluators $a$ and $b$,
percentage agreement is

\begin{equation}
P_o
=
\frac{1}{N}
\sum_{i=1}^{N}
\mathbb{I}
\left(
e_i^{(a)}=e_i^{(b)}
\right).
\end{equation}

Cohen's kappa additionally adjusts for agreement expected by chance:

\begin{equation}
\kappa
=
\frac{P_o-P_e}
{1-P_e},
\end{equation}

where $P_e$ is the expected agreement obtained from the evaluators'
marginal label distributions.


\section{Full Written-Answer Evaluation Rubric}
\label{app:written-rubric}

All generated written answers were evaluated using the same
lawyer-verified general rubric. The rubric assigns a maximum of
\textbf{10 points} across five criteria. Each criterion permits only
the discrete scores specified below. The ordinary criterion total is
calculated first; the critical-error policy is applied afterward.


\subsection{Rubric Overview}

\begin{table}[h]
\centering
\scriptsize
\setlength{\tabcolsep}{3pt}
\renewcommand{\arraystretch}{1.12}

\begin{tabularx}{\columnwidth}{
@{}
>{\centering\arraybackslash}p{0.45cm}
>{\raggedright\arraybackslash}X
>{\centering\arraybackslash}p{0.75cm}
@{}
}
\toprule
\textbf{ID} &
\textbf{Criterion} &
\textbf{Max.} \\
\midrule

G1 &
Responsiveness and issue identification &
1.0 \\

G2 &
Applicable legal authority &
2.0 \\

G3 &
Substantive legal correctness &
3.0 \\

G4 &
Reasoning, explanation, application, completeness and clarity &
2.5 \\

G5 &
Conclusion and legal consequence &
1.5 \\

\midrule
&
\textbf{Total} &
\textbf{10.0} \\

\bottomrule
\end{tabularx}

\caption{Overview of the lawyer-verified written-answer rubric.}
\label{tab:full-written-rubric}
\end{table}


\subsection{Criterion Definitions and Scoring Anchors}

\begin{promptbox}{G1: Responsiveness and issue identification - 1.0 point}
\small

\textbf{Criterion.}
Addresses the question, identifies the controlling legal issue or
requested concept and responds to every material subpart.

\medskip

\textbf{Allowed scores:} 0.0, 0.5, 1.0

\medskip

\textbf{0.0:}
Does not answer the principal question, answers a materially different
issue, or provides no identifiable response.

\medskip

\textbf{0.5:}
Addresses the principal issue but omits or misunderstands a material
subpart, distinction, or requested component.

\medskip

\textbf{1.0:}
Directly answers the question, correctly identifies the controlling
issue or concept and addresses every material subpart.
\end{promptbox}


\begin{promptbox}{G2: Applicable legal authority - 2.0 points}
\small

\textbf{Criterion.}
Accurately identifies and uses the principal statute, section, order,
rule, doctrine, case law, or other governing authority when required.

\medskip

\textbf{Allowed scores:} 0.0, 1.0, 2.0

\medskip

\textbf{0.0:}
Gives no relevant authority, principally relies on inapplicable law,
or fabricates authority that materially affects the answer.

\medskip

\textbf{1.0:}
Identifies the principal statute or doctrine but omits or materially
misstates the controlling provision.

\medskip

\textbf{2.0:}
Accurately identifies and correctly uses the principal governing
authority required by the question.

\medskip

\textbf{Citation policy.}
Credit a citation only when its associated legal proposition is
substantially correct. Do not require a provision number unless it is
material to the question.
\end{promptbox}


\begin{promptbox}{G3: Substantive legal correctness - 3.0 points}
\small

\textbf{Criterion.}
States the correct legal position and identifies and explains all
materially relevant Acts, amendments, rules, elements, procedures,
distinctions, remedies, limitations and consequences.

\medskip

\textbf{Allowed scores:} 0.0, 1.5, 3.0

\medskip

\textbf{0.0:}
The controlling legal position is wrong, reversed, or legally unusable.

\medskip

\textbf{1.5:}
The central legal proposition or one required legal point is correct,
but material supporting content is absent or incomplete.

\medskip

\textbf{3.0:}
The controlling legal position is correct and complete, including all
materially relevant requirements and legal effects.
\end{promptbox}


\begin{promptbox}{G4: Reasoning, explanation, application, completeness and clarity - 2.5 points}
\small

\textbf{Criterion.}
Explains the governing law, applies it where required, includes the
material supporting points and communicates the analysis clearly and
consistently.

\medskip

\textbf{Allowed scores:} 0.0, 1.5, 2.5

\medskip

\textbf{0.0:}
Gives no meaningful explanation or application, is merely conclusory,
or is too incomplete, contradictory, or unclear for reliable analysis.

\medskip

\textbf{1.5:}
Provides a generally sound explanation or application but omits an
important logical step, factual connection, qualification, or material
supporting point.

\medskip

\textbf{2.5:}
Clearly explains the governing law, applies it to all legally relevant
facts where required and presents a complete and coherent answer.
\end{promptbox}


\begin{promptbox}{G5: Conclusion and legal consequence - 1.5 points}
\small

\textbf{Criterion.}
States the correct conclusion, remedy, procedural result,
jurisdictional outcome, or requested legal consequence.

\medskip

\textbf{Allowed scores:} 0.0, 1.5

\medskip

\textbf{0.0:}
Gives no identifiable conclusion or states the wrong legal result or
consequence.

\medskip

\textbf{1.5:}
Clearly states the correct conclusion or requested legal consequence.
\end{promptbox}


\subsection{Critical-Error Policy}
\label{app:critical-error-policy}

A critical error exists only when the answer:

\begin{itemize}
    \item affirmatively reverses the controlling legal rule;
    \item applies an inapplicable rule that materially changes the result;
    \item invents legally consequential authority; or
    \item reaches the opposite legal outcome.
\end{itemize}

The ordinary criterion total is calculated before the critical-error
rule is applied. A mere omission is not treated as a critical error
unless it makes the stated conclusion materially wrong.

If a critical error is present, the final written-answer score is
capped at \textbf{4.0 out of 10}, regardless of the ordinary criterion
total.


\subsection{General Scoring Rules}
\label{app:general-scoring-rules}

The following rules apply to all written-answer evaluations:

\begin{enumerate}
    \item Evaluate substantive legal quality, not verbosity or
    stylistic elegance.

    \item Accept legally equivalent wording and organization.

    \item Use the question and verified reference answer as the
    evaluation basis without requiring phrase overlap.

    \item Evaluate only the material legal requirements of the
    particular question.

    \item Do not reward fabricated authorities, unsupported citations,
    or irrelevant discussion.

    \item Do not penalize a concise answer that fully satisfies the
    question.

    \item Never exceed a criterion maximum or use a score outside that
    criterion's allowed scores.

    \item An answer with at least the correct central answer and correct
    conclusion receives 4.0 out of 10; additional marks depend on
    authority, completeness, reasoning and application.
\end{enumerate}


\subsection{Application Across Question Types}

The same general rubric is applied uniformly across all written
question types. Criterion interpretation follows the requirements
expressed in the question and verified reference answer. For example,
when a question contains a factual scenario, G4 evaluates whether the
response appropriately applies the governing law to the material
facts. No question-specific scoring rubric is used.


\section{MCQ Robustness Diagnostics}
\label{app:mcq-condition-effects}

\subsection{Shuffle Robustness and Position Preferences}
\label{app:mcq-shuffle-robustness}

\begin{figure}[!h]
    \centering
    \includegraphics[width=\columnwidth]{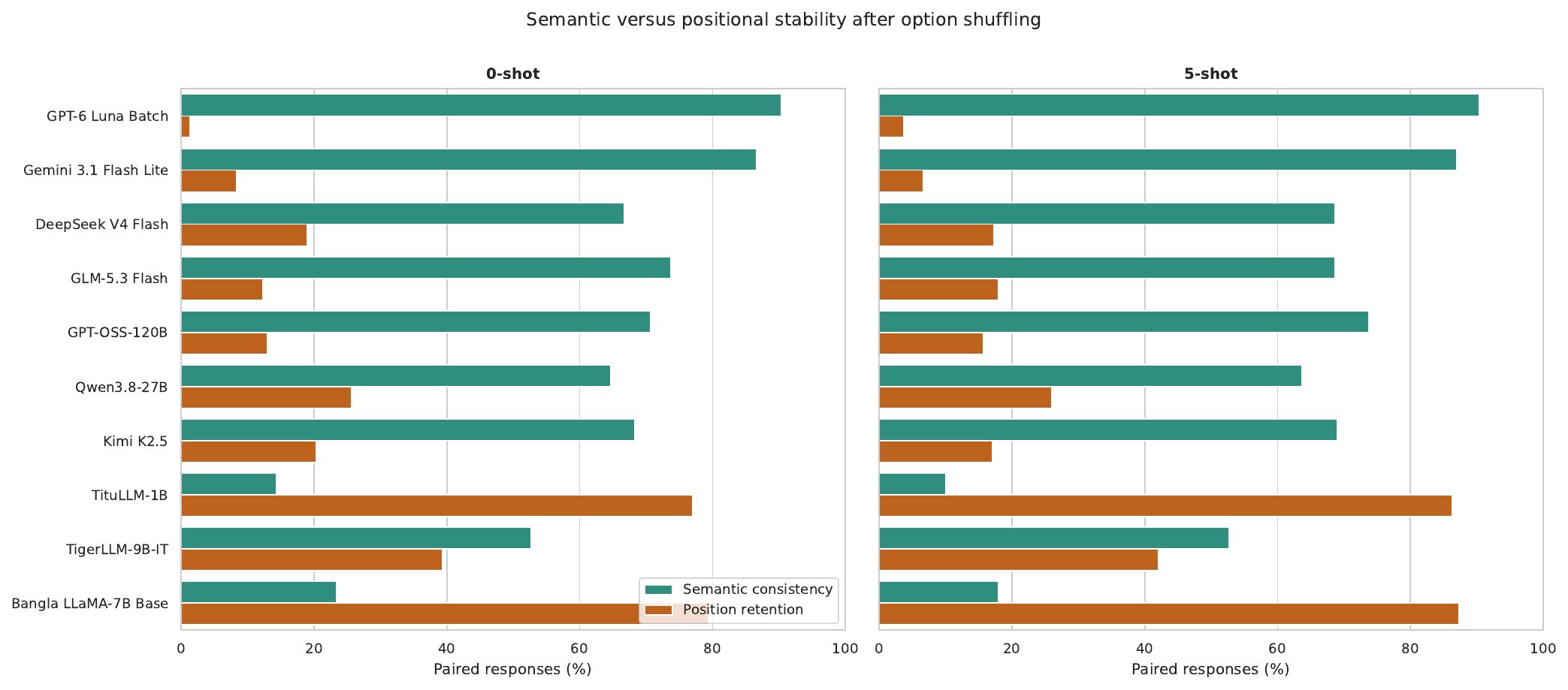}
    \caption{
    Semantic consistency and positional retention after option
    shuffling under zero-shot and five-shot direct-answer prompting.
    Semantic consistency measures preservation of the selected answer
    identity after permutation, whereas position retention measures
    preservation of the displayed option position.
    }
    \label{fig:shuffle-robustness}
\end{figure}

We further examine whether predictions remain stable when answer
options are permuted. Figure~\ref{fig:shuffle-robustness} compares
semantic consistency with positional retention under the zero-shot
and five-shot direct-answer conditions. Semantic consistency measures
whether the model selects the same answer content after shuffling,
whereas positional retention measures whether it continues to select
the same displayed option position.

The two measures reveal different forms of behavior. Stronger models
generally exhibit high semantic consistency and low positional
retention, indicating that their predictions tend to follow answer
content rather than a fixed option position. In contrast, several
lower-performing models show substantially greater positional
retention and weaker semantic consistency, suggesting stronger
dependence on answer position.

\begin{figure*}[!h]
    \centering
    \includegraphics[width=\textwidth]{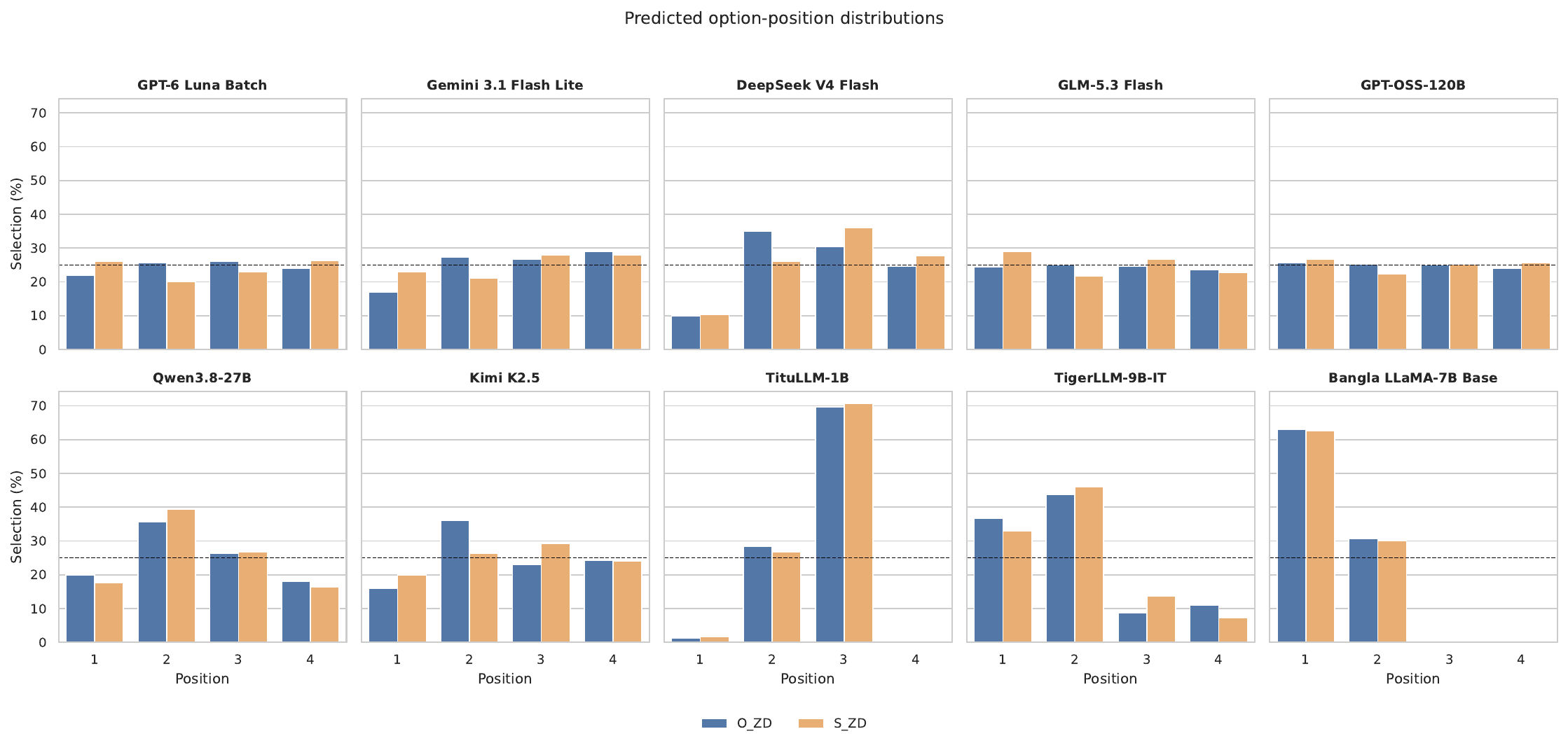}
    \caption{
    Predicted option-position distributions under the original-option
    zero-shot direct (O-ZD) and shuffled-option zero-shot direct
    (S-ZD) conditions. The dashed line indicates the 25\% selection
    rate expected under a uniform four-option distribution.
    }
    \label{fig:position-bias}
\end{figure*}

Figure~\ref{fig:position-bias} provides a complementary view by
showing the distribution of predicted option positions under the
original and shuffled zero-shot direct conditions. The dashed
horizontal line denotes the 25\% selection rate expected under a
uniform four-option distribution. Some models exhibit strongly
concentrated position preferences, whereas others produce much more
balanced distributions.

\subsubsection{Paired Prompting and Robustness Effects}
\label{app:paired-effects}

\begin{figure}[!h]
    \centering
    \includegraphics[width=\columnwidth]{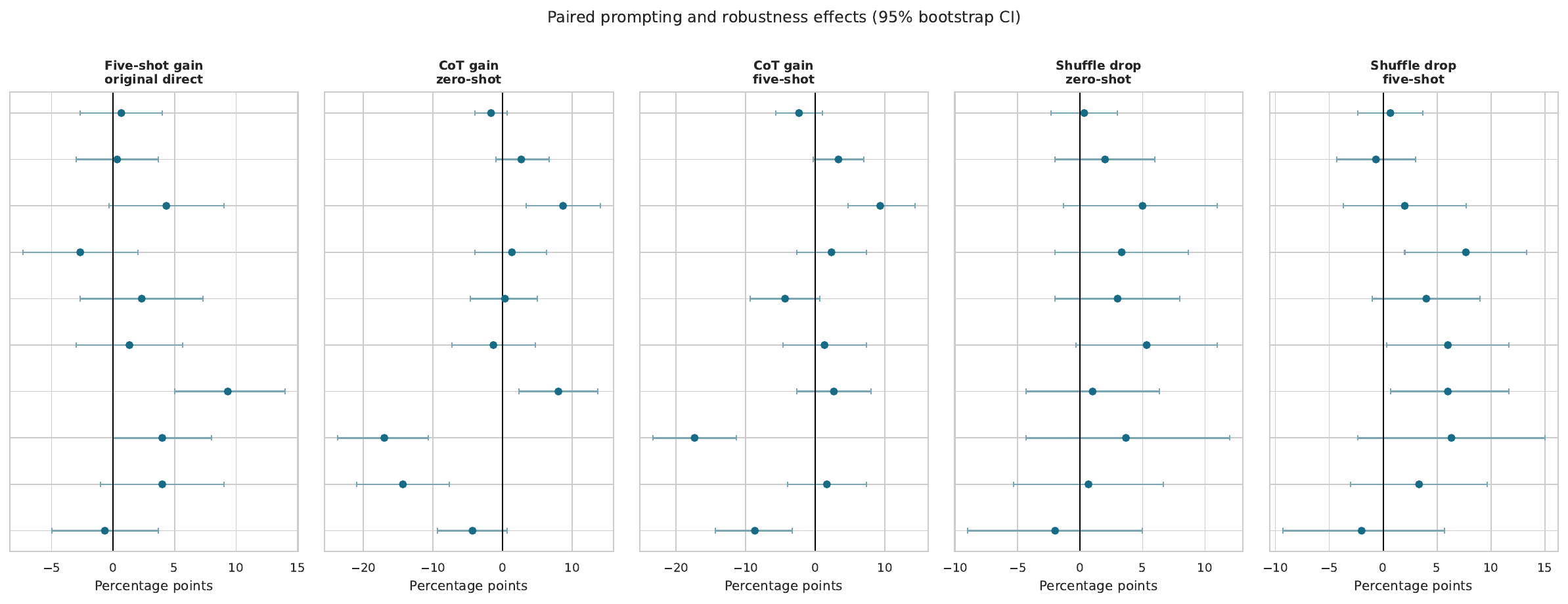}
    \caption{
    Paired effects of prompting and option shuffling on MCQ accuracy.
    Points show mean percentage-point changes and horizontal bars show
    95\% question-level bootstrap confidence intervals. The vertical
    line at zero indicates no change between paired conditions.
    Positive values indicate improvement for five-shot or
    brief-reasoning comparisons and a larger drop for shuffle
    comparisons.
    }
    \label{fig:paired-effects}
\end{figure}

Figure~\ref{fig:paired-effects} summarizes paired changes in MCQ
accuracy under prompting and option-order interventions. Effects are
reported as percentage-point differences between paired conditions.
Uncertainty was estimated using 10,000 paired question-level bootstrap
samples \cite{efron1994bootstrap}, preserving the correspondence
between each question across the compared conditions. The 2.5th and
97.5th percentiles of the bootstrap distribution define the reported
95\% confidence intervals.

Five-shot prompting and brief reasoning show strongly model-dependent
effects, with confidence intervals crossing zero for several systems.
In contrast, option shuffling produces comparatively small average
changes for many models, although some systems remain more sensitive
than others. These results reinforce that prompting interventions do
not provide uniform gains and that robustness to option permutation
varies substantially across models.

\section{Detailed Written-Answer Results}
\label{app:written-results}

This appendix provides additional criterion-level analyses of the
written-answer evaluation. We report performance across the five
lawyer-verified rubric dimensions and condition-specific critical-error
rates for each evaluated model.


\subsection{Generated Written-Answer Statistics}
\label{app:written-generation}

The reported written-answer experiment evaluates \textbf{50 questions}
under four prompting conditions for each of \textbf{11 complete model
runs}. This corresponds to 550 generated answers per condition and
\textbf{2,200 canonical generated responses} overall.

\begin{figure}[!h]
    \centering
    \includegraphics[width=\columnwidth]
    {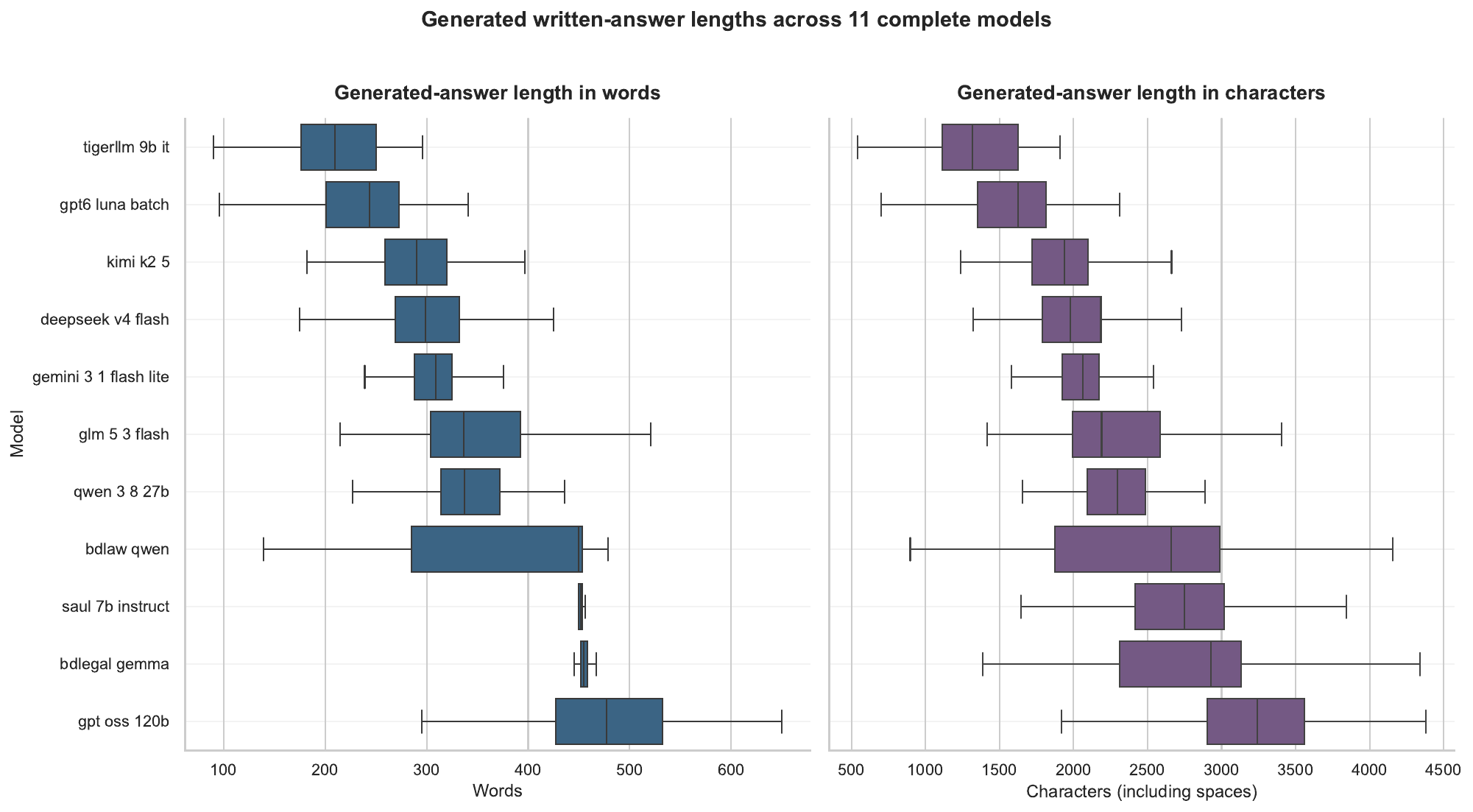}

    \caption{Generated written-answer lengths across the 11 complete
    model runs.}
    \label{fig:generated-lengths}
\end{figure}

Figure~\ref{fig:generated-lengths} summarizes model-level variation in
generated answer length.

\subsection{Criterion-Level Performance}
\label{app:written-criterion-results}

Table~\ref{tab:written-criterion-profiles} reports mean scores for each
rubric criterion by model and prompting condition, together with each
model's overall mean across conditions.

\begin{table}[!htbp]
\centering
\scriptsize
\setlength{\tabcolsep}{1.5pt}
\renewcommand{\arraystretch}{0.88}

\resizebox{\columnwidth}{!}{%
\begin{tabular}{
@{}
l
l
ccccc
c
@{}
}
\toprule
\textbf{Model} &
\textbf{Prompting condition} &
\textbf{G1} &
\textbf{G2} &
\textbf{G3} &
\textbf{G4} &
\textbf{G5} &
\textbf{Overall} \\[-1pt]

&
&
\textbf{/1} &
\textbf{/2} &
\textbf{/3} &
\textbf{/2.5} &
\textbf{/1.5} &
\textbf{/10} \\
\midrule


\multirow{5}{*}{GPT-6-Luna}
& Zero-shot direct
& 0.99 & 1.97 & 2.96 & 2.47 & 1.49 & 9.87 \\

& Five-shot direct
& 1.00 & 1.97 & 2.96 & 2.47 & 1.50 & 9.89 \\

& Zero-shot reasoning
& 1.00 & 1.98 & 2.97 & 2.48 & 1.50 & 9.90 \\

& Five-shot reasoning
& 1.00 & 1.97 & 2.96 & 2.47 & 1.49 & 9.87 \\

& \textbf{Overall mean}
& \textbf{1.00} & \textbf{1.97} & \textbf{2.96}
& \textbf{2.47} & \textbf{1.49} & \textbf{9.88} \\

\midrule


\multirow{5}{*}{Gemini-3.1-Flash-Lite}
& Zero-shot direct
& 0.99 & 1.91 & 2.85 & 2.41 & 1.49 & 9.65 \\

& Five-shot direct
& 1.00 & 1.96 & 2.92 & 2.45 & 1.50 & 9.84 \\

& Zero-shot reasoning
& 1.00 & 1.94 & 2.91 & 2.44 & 1.49 & 9.77 \\

& Five-shot reasoning
& 1.00 & 1.91 & 2.82 & 2.38 & 1.49 & 9.55 \\

& \textbf{Overall mean}
& \textbf{1.00} & \textbf{1.93} & \textbf{2.88}
& \textbf{2.42} & \textbf{1.49} & \textbf{9.70} \\

\midrule


\multirow{5}{*}{DeepSeek-V4-Flash}
& Zero-shot direct
& 1.00 & 1.88 & 2.82 & 2.38 & 1.49 & 9.55 \\

& Five-shot direct
& 0.99 & 1.84 & 2.76 & 2.34 & 1.49 & 9.41 \\

& Zero-shot reasoning
& 0.99 & 1.88 & 2.81 & 2.37 & 1.49 & 9.53 \\

& Five-shot reasoning
& 1.00 & 1.77 & 2.62 & 2.26 & 1.49 & 9.14 \\

& \textbf{Overall mean}
& \textbf{1.00} & \textbf{1.84} & \textbf{2.75}
& \textbf{2.34} & \textbf{1.49} & \textbf{9.41} \\

\midrule


\multirow{5}{*}{Kimi-K2.5}
& Zero-shot direct
& 0.98 & 1.79 & 2.69 & 2.29 & 1.47 & 9.21 \\

& Five-shot direct
& 0.99 & 1.78 & 2.65 & 2.27 & 1.49 & 9.18 \\

& Zero-shot reasoning
& 0.99 & 1.87 & 2.77 & 2.35 & 1.50 & 9.48 \\

& Five-shot reasoning
& 0.99 & 1.79 & 2.65 & 2.29 & 1.46 & 9.17 \\

& \textbf{Overall mean}
& \textbf{0.99} & \textbf{1.81} & \textbf{2.69}
& \textbf{2.30} & \textbf{1.48} & \textbf{9.26} \\

\midrule


\multirow{5}{*}{GLM-5.3-Flash}
& Zero-shot direct
& 0.99 & 1.82 & 2.70 & 2.29 & 1.49 & 9.29 \\

& Five-shot direct
& 0.91 & 1.73 & 2.56 & 2.17 & 1.32 & 8.70 \\

& Zero-shot reasoning
& 0.99 & 1.86 & 2.79 & 2.36 & 1.50 & 9.47 \\

& Five-shot reasoning
& 0.95 & 1.80 & 2.60 & 2.23 & 1.41 & 8.98 \\

& \textbf{Overall mean}
& \textbf{0.96} & \textbf{1.80} & \textbf{2.66}
& \textbf{2.26} & \textbf{1.43} & \textbf{9.11} \\

\midrule


\multirow{5}{*}{GPT-OSS-120B}
& Zero-shot direct
& 0.98 & 1.63 & 2.43 & 2.11 & 1.46 & 8.60 \\

& Five-shot direct
& 0.99 & 1.81 & 2.73 & 2.32 & 1.50 & 9.35 \\

& Zero-shot reasoning
& 0.98 & 1.68 & 2.50 & 2.16 & 1.47 & 8.80 \\

& Five-shot reasoning
& 0.99 & 1.83 & 2.71 & 2.31 & 1.49 & 9.34 \\

& \textbf{Overall mean}
& \textbf{0.99} & \textbf{1.74} & \textbf{2.60}
& \textbf{2.23} & \textbf{1.48} & \textbf{9.02} \\

\midrule


\multirow{5}{*}{Qwen3.8-27B}
& Zero-shot direct
& 0.97 & 1.56 & 2.28 & 2.00 & 1.40 & 8.21 \\

& Five-shot direct
& 0.98 & 1.58 & 2.29 & 2.04 & 1.46 & 8.35 \\

& Zero-shot reasoning
& 0.99 & 1.50 & 2.21 & 1.97 & 1.46 & 8.07 \\

& Five-shot reasoning
& 0.97 & 1.61 & 2.42 & 2.10 & 1.43 & 8.51 \\

& \textbf{Overall mean}
& \textbf{0.98} & \textbf{1.56} & \textbf{2.30}
& \textbf{2.03} & \textbf{1.43} & \textbf{8.29} \\

\midrule


\multirow{5}{*}{TigerLLM-9B-IT}
& Zero-shot direct
& 0.83 & 0.64 & 1.20 & 1.18 & 1.17 & 5.02 \\

& Five-shot direct
& 0.83 & 0.78 & 1.36 & 1.35 & 1.25 & 5.58 \\

& Zero-shot reasoning
& 0.81 & 0.60 & 1.14 & 1.11 & 1.19 & 4.84 \\

& Five-shot reasoning
& 0.85 & 0.75 & 1.27 & 1.24 & 1.23 & 5.34 \\

& \textbf{Overall mean}
& \textbf{0.83} & \textbf{0.69} & \textbf{1.25}
& \textbf{1.22} & \textbf{1.21} & \textbf{5.20} \\

\midrule


\multirow{5}{*}{BD-Legal-Gemma-2-2B}
& Zero-shot direct
& 0.49 & 0.48 & 0.57 & 0.57 & 0.57 & 2.65 \\

& Five-shot direct
& 0.40 & 0.35 & 0.34 & 0.33 & 0.42 & 1.84 \\

& Zero-shot reasoning
& 0.57 & 0.63 & 0.77 & 0.73 & 0.68 & 3.38 \\

& Five-shot reasoning
& 0.51 & 0.66 & 0.60 & 0.57 & 0.53 & 2.85 \\

& \textbf{Overall mean}
& \textbf{0.49} & \textbf{0.53} & \textbf{0.57}
& \textbf{0.55} & \textbf{0.55} & \textbf{2.68} \\

\midrule


\multirow{5}{*}{BD-Law-Qwen-7B}
& Zero-shot direct
& 0.38 & 0.39 & 0.21 & 0.19 & 0.17 & 1.32 \\

& Five-shot direct
& 0.45 & 0.45 & 0.27 & 0.20 & 0.27 & 1.64 \\

& Zero-shot reasoning
& 0.41 & 0.32 & 0.33 & 0.32 & 0.28 & 1.66 \\

& Five-shot reasoning
& 0.43 & 0.38 & 0.14 & 0.14 & 0.26 & 1.34 \\

& \textbf{Overall mean}
& \textbf{0.41} & \textbf{0.39} & \textbf{0.24}
& \textbf{0.21} & \textbf{0.24} & \textbf{1.49} \\

\midrule


\multirow{5}{*}{Saul-7B-Instruct}
& Zero-shot direct
& 0.10 & 0.06 & 0.03 & 0.03 & 0.07 & 0.29 \\

& Five-shot direct
& 0.06 & 0.02 & 0.00 & 0.00 & 0.01 & 0.09 \\

& Zero-shot reasoning
& 0.17 & 0.12 & 0.09 & 0.07 & 0.14 & 0.59 \\

& Five-shot reasoning
& 0.09 & 0.08 & 0.00 & 0.00 & 0.01 & 0.18 \\

& \textbf{Overall mean}
& \textbf{0.10} & \textbf{0.07} & \textbf{0.03}
& \textbf{0.03} & \textbf{0.06} & \textbf{0.29} \\

\bottomrule
\end{tabular}%
}

\caption{
Written-answer criterion profiles overall and by prompting condition.
G1-G5 denote responsiveness and issue identification, applicable
legal authority, substantive legal correctness, reasoning and
application and conclusion/legal consequence, respectively.
Criterion maxima are 1, 2, 3, 2.5 and 1.5.
}
\label{tab:written-criterion-profiles}
\end{table}
\FloatBarrier

\section{Representative Written-Answer Generations}
\label{app:written-generation-examples}

To illustrate how prompting affects written legal responses, we report
the complete outputs of GPT-6-Luna  for a
representative benchmark question under all four written-answer
conditions. The outputs are reproduced without substantive
post-editing.

\begin{genanswer}{Written benchmark question}
A {\sbng tar ba\*rh*i} B {\sbng \*k*e ba\*{r/Sh}*ik 1,200/- Taka bharha \*d*ey}.
{\sbng 2005, 2006 {O} 2007 sa\*l*er smuday bharha ba\*k*i EbNG
Ap\*r*i\*sh*ea\*dh*it tha\*k*e}.
{\sbng 2008 sa\*l*e} A, B {\sbng Er \*b*iru\*{d/dh}*e
shudhumatR 2006 sa\*l*er bharhar jnY mamla k\*r*e}.
A {\sbng \*k*i prbr/tii\*t*e} B {\sbng Er \*b*iru\*{d/dh}*e
2005 ba 2007 sa\*l*er bharhar jnY mamla kr\*t*e par\*b*e?
Ju\*{k/t}*isH Ut/tr da{O}}.
\end{genanswer}



\begin{genanswer}{Zero-Shot Direct Answer}

{\sbng HNNYa---2006 sa\*l*er bharhar jnY 2008 sa\*l*e mamla kray
2005 {O} 2007 sa\*l*er bharhar da\*b*i
sWyNNG\*kR*iybha\*b*e \*n*i\*Sh*id/dh Hy na}.
{\sbng pR\*t*i\*T*i bch\*r*er bharha
prRthkbha\*b*e p\*r*i\*sh*eadh\*J*eagY H{O}yay,
sadharNt pR\*t*i\*T*i \*k*i\*{s/t}*ir jnY prRthk}
\textit{cause of action}
{\sbng srR\*{Sh/T}*i Hy}.
{\sbng ta{I} \*d*e{O}ya\*n*i kar/J\*b*i\*dh*ir}
Order II, Rule 2
{\sbng AnuJayii Ek{I}}
\textit{cause of action}-{\sbng Er da\*b*i bhag k\*r*e
mamla krar \*n*i\*Sh*edhag/Ya Ekha\*n*e
sWyNNG\*kR*iybha\*b*e pR\*J*eajY H\*b*e na}.

\medskip

{\sbng t\*b*e tama\*d*i Aa{I}\*n*er}
Article 110
{\sbng AnuJayii b\*k*eya bharha Aada\*y*er mamla
bharha \*J*e\*d*in p\*r*i\*sh*eadh\*J*eagY Hy,
\*s*e\*d*in \*th*e\*k*e \*t*in bch\*r*er
m\*dhY*e kr\*t*e Hy}.
{\sbng ph\*l*e}---

\begin{itemize}
    \setlength{\itemsep}{2pt}

    \item \textbf{{\sbng \sh{2005 sa\*l*er bharha}}:}
    {\sbng \*J*e ta\*r*i\*kh*e ta
    p\*r*i\*sh*eadh\*J*eagY H\*y*e\*ch*il,
    \*s*e{I} ta\*r*ikh \*th*e\*k*e \*t*in bchr par
    H\*y*e \*g*e\*l*e da\*b*i tama\*d*i\*t*e
    badhagRs/t H\*b*e}.
    {\sbng p\*r*e mamla kra Ja\*b*e \*k*ebl
    {O}{I} smysiimar m\*dhY*e thak\*l*e}.

    \item \textbf{{\sbng \sh{2007 sa\*l*er bharha}}:}
    {\sbng Ek{I}bha\*b*e, p\*r*i\*sh*eadh\*J*eagY
    H{O}yar ta\*r*ikh \*th*e\*k*e \*t*in
    bch\*r*er m\*dhY*e mamla kr\*l*e da\*b*i
    kra Ja\*b*e}.
\end{itemize}

{\sbng AtEb, 2005 {O} 2007 sa\*l*er bharha
prbr/tii\*t*e Aada\*y*er mamla kra sm/bhb,
\*k*in/tu pR\*t*i\*T*i da\*b*ir
\*kK*e\*tR*e prRthkbha\*b*e \*t*in
bch\*r*er tama\*d*ir smysiima man\*t*e H\*b*e}.

\end{genanswer}


\begin{genanswer}{Five-Shot Direct Answer}

A {\sbng prbr/tii\*t*e 2005 {O} 2007 sa\*l*er
b\*k*eya bharhar jnY mamla kr\*t*e par\*b*en---
shudhu 2006 sa\*l*er bharha \*n*i\*y*e 2008 sa\*l*e
mamla k\*r*e\*ch*i\*l*en b\*l*e AnY bch\*r*er
bharhar da\*b*i \*d*e{O}ya\*n*i kar/J\*b*i\*dh*ir
Aa\*d*esh 2, \*b*i\*dh*i 2-E sWyNNG\*kR*iybha\*b*e
badhagRs/t Hy na}.

\medskip

{\sbng karN, pR\*t*i bch\*r*er bharha prRthkbha\*b*e
p\*r*i\*sh*eadh\*J*eagY \*k*i\*{s/t}*i;
pR\*t*i\*T*i \*k*i\*{s/t}*i b\*k*eya H{O}yar
s\*{NG/g}*e \*s*e{I} \*k*i\*{s/t}*ir jnY
prRthk da\*b*ir karN srR\*{Sh/T}*i Hy}.
{\sbng Aa\*d*esh 2, \*b*i\*dh*i 2 Ek{I} da\*b*ir
karN \*th*e\*k*e Ud/bhuut sm/puur/N da\*b*i
Ek mamlay Aan\*t*e b\*l*e}.
{\sbng Ekha\*n*e 2005, 2006 {O} 2007 sa\*l*er bharha
prRthk \*k*i\*{s/t}*ir da\*b*i;
ta{I} 2006 sa\*l*er bharha \*n*i\*y*e kra mamla
AnY \*k*i\*{s/t}*ir da\*b*i\*k*e Ekiibhuut k\*r*e na}.

\medskip

{\sbng t\*b*e tama\*d*ir pRsh/n Aalada}.
{\sbng tama\*d*i Aa{I}n, 1908-Er pR\*J*eajY
\*b*idhan AnuJayii bharhar pR\*t*i\*T*i
\*k*i\*{s/t}*ir jnY prRthkbha\*b*e tama\*d*ir
\*m*eyad gNna H\*b*e---sadharNt \*k*i\*{s/t}*i
b\*k*eya H{O}yar ta\*r*ikh \*th*e\*k*e \*t*in bchr}.
{\sbng ph\*l*e 2005 sa\*l*er bharhar da\*b*i
tama\*d*i\*t*e ba\*r*it H\*y*e thak\*t*e pa\*r*e;
ta \*n*ir/bhr kr\*b*e {O}{I} bharha \*Th*ik k\*b*e
p\*r*i\*sh*eadh\*J*eagY H\*y*e\*ch*il EbNNG
prbr/tii mamla k\*b*e da\*y*er kra H\*{c/ch}*e tar {O}pr}.
{\sbng 2007 sa\*l*er bharhar da\*b*i tama\*d*ir
\*m*eya\*d*er m\*dhY*e thak\*l*e ta Aada\*y*er
mamla kra Ja\*b*e}.

\medskip

{\sbng AtEb, Aa\*d*esh 2, \*b*i\*dh*i 2-Er kar\*N*e
\*k*ea\*n*ea da\*b*i{I} \*n*i\*Sh*id/dh ny;
t\*b*e 2005 sa\*l*er bharhar \*kK*e\*tR*e
tama\*d*ir badha Aa\*ch*e \*k*i na,
ta tar \*n*ir/dha\*r*it p\*r*i\*sh*eadh-ta\*r*ikh
{O} mamlar ta\*r*ikh \*d*e\*kh*e
\*{s/th}*ir kr\*t*e H\*b*e}.

\end{genanswer}


\begin{genanswer}{Zero-Shot Brief Reasoning}

\textbf{{\sbng \sh{pR\*J*eajY Aa{I}n}}}

\medskip

{\sbng \*d*e{O}ya\*n*i kar/J\*b*i\*dh*i, 1908-Er}
\textbf{Order II, Rule 2}
{\sbng AnuJayii Ek{I} karN-Ud/bhuut sm/puur/N da\*b*i
Ek mamlay Aan\*t*e Hy}.
{\sbng t\*b*e pR\*t*i bch\*r*er bharha prRthk sm\*y*e
b\*k*eya Hy EbNNG pR\*t*i\*T*i \*k*i\*{s/t}*ir
jnY prRthkbha\*b*e mamla krar karN srR\*{Sh/T}*i Hy}.
{\sbng ta{I} 2006 sa\*l*er bharhar mamla kray
2005 ba 2007 sa\*l*er bharhar da\*b*i
sWyNNG\*kR*iybha\*b*e {O}{I} \*b*i\*dh*i\*t*e
\*n*i\*Sh*id/dh Hy na}.

\medskip

{\sbng t\*b*e}
\textbf{{\sbng \sh{tama\*d*i Aa{I}n, 1908-Er
pRthm tph\*s*i\*l*er Anu\*{c/ch}*ed 110}}}
{\sbng Anusa\*r*e b\*k*eya bharha Aada\*y*er mamla
bharha b\*k*eya H{O}yar ta\*r*ikh \*th*e\*k*e}
\textbf{{\sbng \sh{\*t*in bch\*r*er m\*dhY*e}}}
{\sbng kr\*t*e Hy}.
{\sbng tama\*d*i Aa{I}\*n*er 3 dhara Anusa\*r*e
tama\*d*i \*p*e\*r*i\*y*e \*g*e\*l*e
Aadalt mamla kha\*r*ij kr\*b*e}.

\medskip

\textbf{{\sbng \sh{pR\*y*eag {O} \*s*id/dhan/t}}}

\begin{itemize}
    \setlength{\itemsep}{2pt}

    \item \textbf{{\sbng \sh{2005 sa\*l*er bharha}}:}
    {\sbng 2008 sa\*l*er mamla da\*y*e\*r*er pr
    Aar{O} p\*r*e mamla kr\*l*e, bharha b\*k*eya
    H{O}yar ta\*r*ikh \*th*e\*k*e \*t*in bchr
    \*p*e\*r*i\*y*e Ja{O}yar kar\*N*e da\*b*i
    sadharNt tama\*d*i H\*b*e}.
    {\sbng su\*n*i\*{r/d}*iSh/T \*s*id/dhan/t
    bharha p\*r*i\*sh*ea\*dh*er \*n*ir/dha\*r*it
    ta\*r*i\*kh*er {O}pr \*n*ir/bhr kr\*b*e}.

    \item \textbf{{\sbng \sh{2007 sa\*l*er bharha}}:}
    {\sbng 2007 sa\*l*er bharha b\*k*eya H{O}yar
    ta\*r*ikh \*th*e\*k*e \*t*in bch\*r*er m\*dhY*e
    mamla kr\*l*e}
    A
    {\sbng ta Aada\*y*er mamla kr\*t*e par\*b*en}.
\end{itemize}

{\sbng AtEb, Aa\*g*er mamlay shudhu 2006 sa\*l*er
bharha da\*b*i krar kar\*N*e prbr/tii mamla}
Order II, Rule 2-{\sbng E badhagRs/t H\*b*e na;
\*k*in/tu}
\textbf{{\sbng \sh{2005 sa\*l*er da\*b*i\*t*e
tama\*d*ir badha}}},
{\sbng Aar}
\textbf{{\sbng \sh{2007 sa\*l*er da\*b*i
smym\*t*ea kr\*l*e Aaday\*J*eagY}}}.

\end{genanswer}


\begin{genanswer}{Five-Shot Brief Reasoning}

\textbf{{\sbng \sh{pR\*J*eajY \*b*idhan}}}

\medskip

{\sbng \*d*e{O}ya\*n*i kar/J\*b*i\*dh*ir
Aa\*d*esh 2, \*b*i\*dh*i 2 AnuJayii,
Ek{I} karN-Ud/bhuut sm/puur/N da\*b*i Ek mamlay
An/tr/bhuk/t kr\*t*e Hy;
\*k*ea\*n*ea ANNGsh bad \*d*i\*l*e
prbr/tii\*t*e \*s*e{I} bad-prha ANNG\*sh*er
da\*b*i badhagRs/t H\*t*e pa\*r*e}.
{\sbng t\*b*e bharhar pR\*t*i\*T*i
\*k*i\*{s/t}*i \*n*ir/dha\*r*it sm\*y*e
prRthkbha\*b*e b\*k*eya Hy EbNNG
pR\*t*i\*T*i \*k*i\*{s/t}*ir jnY
prRthk karN-Ud/bhb gh\*T*e}.
{\sbng ta{I} Ek bch\*r*er bharhar mamla kr\*l*e{I}
AnY bch\*r*er bharhar da\*b*i{O}
Ek{I} kar\*N*e An/tr/bhuk/t H\*y*e\*ch*e---Emn ny}.

\medskip

{\sbng AnY\*d*i\*k*e, tama\*d*i Aa{I}n, 1908-Er
tph\*s*i\*l*er 110 Anu\*{c/ch}*ed AnuJayii,
b\*k*eya bharha Aada\*y*er mamla bharha b\*k*eya
H{O}yar ta\*r*ikh \*th*e\*k*e
\*t*in bch\*r*er m\*dhY*e kr\*t*e Hy}.

\medskip

\textbf{{\sbng \sh{pR\*y*eag {O} \*s*id/dhan/t}}}

\medskip

{\sbng 2008 sa\*l*e}
A
{\sbng \*k*ebl 2006 sa\*l*er bharhar jnY mamla
k\*r*e\*ch*en}.
{\sbng ph\*l*e Aa\*d*esh 2, \*b*i\*dh*i 2-Er
kar\*N*e 2005 ba 2007 sa\*l*er bharhar
prRthk da\*b*i sWyNNG\*kR*iybha\*b*e
ba\*r*it H\*b*e na;
pR\*t*i\*T*i bch\*r*er bharhar da\*b*i prRthk}.

\medskip

{\sbng t\*b*e 2005 sa\*l*er bharhar \*kK*e\*tR*e
tama\*d*ir badha Aa\*ch*e \*k*i na,
ta bharha b\*k*eya H{O}yar su\*n*i\*{r/d}*iSh/T
ta\*r*ikh EbNNG prbr/tii mamla da\*y*e\*r*er
ta\*r*i\*kh*er {O}pr \*n*ir/bhr kr\*b*e}.
{\sbng b\*k*eya H{O}yar ta\*r*ikh \*th*e\*k*e
\*t*in bchr \*p*e\*r*i\*y*e \*g*e\*l*e
da\*b*i tama\*d*i\*t*e ba\*r*it H\*b*e}.
{\sbng 2007 sa\*l*er bharhar \*kK*e\*tR*e,
\*t*in bch\*r*er m\*dhY*e mamla kr\*l*e
ta sadharNt tama\*d*i\*t*e ba\*r*it H\*b*e na}.

\medskip

\textbf{{\sbng \sh{AtEb}},}

A {\sbng 2005 {O} 2007 sa\*l*er bharhar jnY
prRthk mamla kr\*t*e pa\*r*en---
\*k*in/tu 2005 sa\*l*er da\*b*i
\*k*ebl tama\*d*ir \*t*in bch\*r*er
m\*dhY*e thak\*l*e{I} Aaday\*J*eagY H\*b*e;
2007 sa\*l*er da\*b*i{O}
\*t*in bch\*r*er smysiimar m\*dhY*e
kr\*t*e H\*b*e}.

\end{genanswer}

\end{document}

%% file: bangla_commands.tex

\def\sbng{\bngviii}
\def\tbng{\bngvi}
\def\bng{\bngx}
\def\lbng{\bngxiv}
\def\Lbng{\bngxviii}
\def\LBng{\bngxxii}
\def\hbng{\bngxxv}
\def\Hbng{\bngxxx}
\def\sbns{\bnsviii}
\def\tbns{\bnsvi}
\def\bns{\bnsx}
\def\lbns{\bnsxiv}
\def\Lbns{\bnsxviii}
\def\LBns{\bnsxxii}
\def\hbns{\bnsxxv}
\def\Hbns{\bnsxxx}
\def\sbnw{\bnwviii}
\def\tbnw{\bnwvi}
\def\bnw{\bnwx}
\def\lbnw{\bnwxiv}
\def\Lbnw{\bnwxviii}
\def\LBnw{\bnwxxii}
\def\hbnw{\bnwxxv}
\def\Hbnw{\bnwxxx}



\font\bngv=bang10 scaled 500
\font\bngvi=bang10 scaled 600
\font\bngvii=bang10 scaled 700
\font\bngviii=bang10 scaled 800
\font\bngix=bang10 scaled 900
\font\bngx=bang10
\font\bngxi=bang10 scaled 1100
\font\bngxii=bang10 scaled 1200
\font\bngxiv=bang10 scaled 1400
\font\bngxviii=bang10 scaled 1800
\font\bngxxii=bang10 scaled 2200
\font\bngxxv=bang10 scaled 2500
\font\bngxxx=bang10 scaled 3000

\font\bnsv=bangsl10 scaled 500
\font\bnsvi=bangsl10 scaled 600
\font\bnsvii=bangsl10 scaled 700
\font\bnsviii=bangsl10 scaled 800
\font\bnsix=bangsl10 scaled 900
\font\bnsx=bangsl10
\font\bnsxi=bangsl10 scaled 1100
\font\bnsxii=bangsl10 scaled 1200
\font\bnsxiv=bangsl10 scaled 1400
\font\bnsxviii=bangsl10 scaled 1800
\font\bnsxxii=bangsl10 scaled 2200
\font\bnsxxv=bangsl10 scaled 2500
\font\bnsxxx=bangsl10 scaled 3000

\font\bnwv=bangwd10 scaled 500
\font\bnwvi=bangwd10 scaled 600
\font\bnwvii=bangwd10 scaled 700
\font\bnwviii=bangwd10 scaled 800
\font\bnwix=bangwd10 scaled 900
\font\bnwx=bangwd10
\font\bnwxi=bangwd10 scaled 1100
\font\bnwxii=bangwd10 scaled 1200
\font\bnwxiv=bangwd10 scaled 1400
\font\bnwxviii=bangwd10 scaled 1800
\font\bnwxxii=bangwd10 scaled 2200
\font\bnwxxv=bangwd10 scaled 2500
\font\bnwxxx=bangwd10 scaled 3000


\def\*#1*#2{o\null{#2}{#1}}

\def\d#1{\oalign{\smash{#1}\crcr\hidewidth{$\!$\rm.}\hidewidth}}

\def\sh#1{\setbox0=\hbox{#1}%
     \kern-.02em\copy0\kern-\wd0
     \kern.04em\copy0\kern-\wd0
     \kern-.02em\raise.0433em\box0 }

%% file: custom.bib
@article{aftahee2025bengali,
  title   = {Assessing the Reliability of Large Language Models in the Bengali Legal Context: A Comparative Evaluation Using LLM-as-Judge and Legal Experts},
  author  = {Aftahee, Sabik and Farhad, A. F. M. and Mallik, Arpita and Dhara, Ratnajit and Karim, Jawadul and Noor, Nahiyan Bin and Solaiman, Ishmam Ahmed},
  journal = {arXiv preprint arXiv:2511.05627},
  year    = {2025},
  url     = {https://arxiv.org/abs/2511.05627}
}

@inproceedings{wasi2026mina,
  title     = {{MINA}: A Multilingual {LLM}-Powered Legal Assistant Agent for Empowering Access to Justice in Bangladesh},
  author    = {Wasi, Azmine Toushik and Faisal, Wahid and Islam, Mst Rafia and Parvez, Md Rizwan},
  booktitle = {Findings of the Association for Computational Linguistics: ACL 2026},
  pages     = {25980--26028},
  year      = {2026},
  publisher = {Association for Computational Linguistics},
  url       = {https://aclanthology.org/2026.findings-acl.1295/}
}

@article{mahadi2026smallmodels,
  title   = {Do Small Models Use the Law You Give Them? Measuring Context Use on a Bilingual Bangladesh Legal Benchmark},
  author  = {Mahadi, Moniruzzaman and Alam, Abrar Mohammed Tanzim and Monalisa, Sayma Siddika and Abdullah, Mir Mohammad Asif and Shatabda, Swakkhar and Arefeen, Md Adnan},
  journal = {arXiv preprint arXiv:2608.30327},
  year    = {2026},
  url     = {https://arxiv.org/abs/2608.30327}
}

@article{sakhawat2026blad,
  title   = {{BLAD}: A Historically Contextualized, Multilingual Dataset of Bangladeshi Legal Acts (1799--2025)},
  author  = {Sakhawat, Adib},
  journal = {arXiv preprint arXiv:2607.17111},
  year    = {2026},
  url     = {https://arxiv.org/abs/2607.17111}
}

@article{hasan2026khatiandoc,
  title   = {{KhatianDoc}: A Human-Verified Benchmark Diagnosing Multimodal {LLM} Failure on Bengali Legal Land Records},
  author  = {Hasan, Tasmiad and Ratul, Arafat Zaman and Saalim, Sarker Sadman and Khan, S. M. Shah Nawaz Hossain and Reza, Raiyan Ibne and Nimi, Sumaiya Tabassum},
  journal = {arXiv preprint arXiv:2609.03597},
  year    = {2026},
  url     = {https://arxiv.org/abs/2609.03597}
}

@inproceedings{chalkidis-etal-2022-lexglue,
    title = "{L}ex{GLUE}: A Benchmark Dataset for Legal Language Understanding in {E}nglish",
    author = "Chalkidis, Ilias  and
      Jana, Abhik  and
      Hartung, Dirk  and
      Bommarito, Michael  and
      Androutsopoulos, Ion  and
      Katz, Daniel  and
      Aletras, Nikolaos",
    editor = "Muresan, Smaranda  and
      Nakov, Preslav  and
      Villavicencio, Aline",
    booktitle = "Proceedings of the 60th Annual Meeting of the Association for Computational Linguistics (Volume 1: Long Papers)",
    month = may,
    year = "2022",
    address = "Dublin, Ireland",
    publisher = "Association for Computational Linguistics",
    url = "https://aclanthology.org/2022.acl-long.297/",
    doi = "10.18653/v1/2022.acl-long.297",
    pages = "4310--4330"
}

@inproceedings{3666122.3668037,
author = {Guha, Neel and Nyarko, Julian and Ho, Daniel E. and R{\'e}, Christopher and Chilton, Adam and Narayana, Aditya and Chohlas-Wood, Alex and Peters, Austin and Waldon, Brandon and Rockmore, Daniel N. and Zambrano, Diego and Talisman, Dmitry and Hoque, Enam and Surani, Faiz and Fagan, Frank and Sarfaty, Galit and Dickinson, Gregory M. and Porat, Haggai and Hegland, Jason and Wu, Jessica and Nudell, Joe and Niklaus, Joel and Nay, John and Choi, Jonathan H. and Tobia, Kevin and Hagan, Margaret and Ma, Megan and Livermore, Michael and Rasumov-Rahe, Nikon and Holzenberger, Nils and Kolt, Noam and Henderson, Peter and Rehaag, Sean and Goel, Sharad and Gao, Shang and Williams, Spencer and Gandhi, Sunny and Zur, Tom and Iyer, Varun and Li, Zehua},
title = {LEGALBENCH: a collaboratively built benchmark for measuring legal reasoning in large language models},
year = {2023},
publisher = {Curran Associates Inc.},
address = {Red Hook, NY, USA},
booktitle = {Proceedings of the 37th International Conference on Neural Information Processing Systems},
articleno = {1915},
numpages = {157},
location = {New Orleans, LA, USA},
series = {NIPS '23}
}

@inproceedings{zhong2019jec,
  title={JEC-QA: A Legal-Domain Question Answering Dataset},
  author={Zhong, Haoxi and Xiao, Chaojun and Tu, Cunchao and Zhang, Tianyang and Liu, Zhiyuan and Sun, Maosong},
  booktitle={Proceedings of AAAI},
  year={2020}
}

@inproceedings{fei-etal-2024-lawbench,
    title = "{L}aw{B}ench: Benchmarking Legal Knowledge of Large Language Models",
    author = "Fei, Zhiwei  and
      Shen, Xiaoyu  and
      Zhu, Dawei  and
      Zhou, Fengzhe  and
      Han, Zhuo  and
      Huang, Alan  and
      Zhang, Songyang  and
      Chen, Kai  and
      Yin, Zhixin  and
      Shen, Zongwen  and
      Ge, Jidong  and
      Ng, Vincent",
    editor = "Al-Onaizan, Yaser  and
      Bansal, Mohit  and
      Chen, Yun-Nung",
    booktitle = "Proceedings of the 2024 Conference on Empirical Methods in Natural Language Processing",
    month = nov,
    year = "2024",
    address = "Miami, Florida, USA",
    publisher = "Association for Computational Linguistics",
    url = "https://aclanthology.org/2024.emnlp-main.452/",
    doi = "10.18653/v1/2024.emnlp-main.452",
    pages = "7933--7962"
}

@inproceedings{niklaus-etal-2023-lextreme,
    title = "{LEXTREME}: A Multi-Lingual and Multi-Task Benchmark for the Legal Domain",
    author = {Niklaus, Joel  and
      Matoshi, Veton  and
      Rani, Pooja  and
      Galassi, Andrea  and
      St{\"u}rmer, Matthias  and
      Chalkidis, Ilias},
    editor = "Bouamor, Houda  and
      Pino, Juan  and
      Bali, Kalika",
    booktitle = "Findings of the Association for Computational Linguistics: EMNLP 2023",
    month = dec,
    year = "2023",
    address = "Singapore",
    publisher = "Association for Computational Linguistics",
    url = "https://aclanthology.org/2023.findings-emnlp.200/",
    doi = "10.18653/v1/2023.findings-emnlp.200",
    pages = "3016--3054"
}

@inproceedings{niklaus-etal-2024-multilegalpile,
    title = "{M}ulti{L}egal{P}ile: A 689{GB} Multilingual Legal Corpus",
    author = {Niklaus, Joel  and
      Matoshi, Veton  and
      St{\"u}rmer, Matthias  and
      Chalkidis, Ilias  and
      Ho, Daniel},
    editor = "Ku, Lun-Wei  and
      Martins, Andre  and
      Srikumar, Vivek",
    booktitle = "Proceedings of the 62nd Annual Meeting of the Association for Computational Linguistics (Volume 1: Long Papers)",
    month = aug,
    year = "2024",
    address = "Bangkok, Thailand",
    publisher = "Association for Computational Linguistics",
    url = "https://aclanthology.org/2024.acl-long.805/",
    doi = "10.18653/v1/2024.acl-long.805",
    pages = "15077--15094"
}

@article{chen2026lexrubric,
  title={LexRubric: A Rubric-Guided Diagnostic Benchmark for Open-Ended Legal Tasks},
  author={Chen, Yifan and Li, Haitao and Hu, Yiran and Song, Kaisong and Lin, Jun and Wu, Yueyue and Ai, Qingyao and Zhang, Min and Liu, Yiqun},
  journal={arXiv preprint arXiv:2606.09389},
  year={2026}
}

@article{Dahl_2024,
   title={Large Legal Fictions: Profiling Legal Hallucinations in Large Language Models},
   volume={16},
   ISSN={1946-5319},
   url={http://dx.doi.org/10.1093/jla/laae003},
   DOI={10.1093/jla/laae003},
   number={1},
   journal={Journal of Legal Analysis},
   publisher={Oxford University Press (OUP)},
   author={Dahl, Matthew and Magesh, Varun and Suzgun, Mirac and Ho, Daniel E},
   year={2024},
   month=Jan, pages={64–93} }

@article{martinez2025,
  title   = {Re-evaluating {GPT-4}'s Bar Exam Performance},
  author  = {Mart{\'i}nez, Eric},
  journal = {Artificial Intelligence and Law},
  volume  = {33},
  number  = {3},
  pages   = {581--604},
  year    = {2025},
  doi     = {10.1007/s10506-024-09396-9},
  url     = {https://doi.org/10.1007/s10506-024-09396-9}
}

@article{katz2024gpt4,
  title   = {{GPT-4} Passes the Bar Exam},
  author  = {Katz, Daniel Martin and Bommarito, Michael James and Gao, Shang and Arredondo, Pablo},
  journal = {Philosophical Transactions of the Royal Society A: Mathematical, Physical and Engineering Sciences},
  volume  = {382},
  number  = {2270},
  pages   = {20230254},
  year    = {2024},
  doi     = {10.1098/rsta.2023.0254},
  pmid    = {38403056},
  pmcid   = {PMC10894685}
}

@inproceedings{pezeshkpour-hruschka-2024-large,
    title = "Large Language Models Sensitivity to The Order of Options in Multiple-Choice Questions",
    author = "Pezeshkpour, Pouya  and
      Hruschka, Estevam",
    editor = "Duh, Kevin  and
      Gomez, Helena  and
      Bethard, Steven",
    booktitle = "Findings of the Association for Computational Linguistics: NAACL 2024",
    month = jun,
    year = "2024",
    address = "Mexico City, Mexico",
    publisher = "Association for Computational Linguistics",
    url = "https://aclanthology.org/2024.findings-naacl.130/",
    doi = "10.18653/v1/2024.findings-naacl.130",
    pages = "2006--2017"
}

@inproceedings{han-etal-2025-courtreasoner,
    title = "{C}ourt{R}easoner: Can {LLM} Agents Reason Like Judges?",
    author = "Han, Sophia Simeng  and
      Takashima, Yoshiki  and
      Shen, Shannon Zejiang  and
      Liu, Chen  and
      Liu, Yixin  and
      Thuo, Roque K.  and
      Knowlton, Sonia  and
      Piskac, Ruzica  and
      Shapiro, Scott J  and
      Cohan, Arman",
    editor = "Christodoulopoulos, Christos  and
      Chakraborty, Tanmoy  and
      Rose, Carolyn  and
      Peng, Violet",
    booktitle = "Proceedings of the 2025 Conference on Empirical Methods in Natural Language Processing",
    month = nov,
    year = "2025",
    address = "Suzhou, China",
    publisher = "Association for Computational Linguistics",
    url = "https://aclanthology.org/2025.emnlp-main.1787/",
    doi = "10.18653/v1/2025.emnlp-main.1787",
    pages = "35291--35306",
    ISBN = "979-8-89176-332-6"
}

@inproceedings{shi-etal-2026-plawbench,
    title = "{PLAWBENCH}: A Rubric-Based Benchmark for Evaluating {LLM}s in Real-World Legal Practice",
    author = "Shi, Yuzhen  and
      Liu, Huanghai  and
      HU, Yiran  and
      Gaojie, Song  and
      Xinran, Xu  and
      Ma, Yubo  and
      Tang, Tianyi  and
      Zhang, Li  and
      Chen, Qingjing  and
      Di, Feng  and
      Lv, Wenbo  and
      Wu, Weiheng  and
      Yang, Kexin  and
      Yang, Sen  and
      Wang, Wei  and
      Shi, Rongyao  and
      Yuanyang, Qiu  and
      Qi, Yuemeng  and
      Jingwen, Zhang  and
      Xiaoyu, Sui  and
      Chen, Yifan  and
      Yi, Zhang  and
      Yang, An  and
      Yu, Bowen  and
      Liu, Dayiheng  and
      Lin, Junyang  and
      Shen, Weixing  and
      Zhao, Bing  and
      Clarke, Charles L. A.  and
      Wei, HU",
    editor = "Liakata, Maria  and
      Moreira, Viviane P.  and
      Zhang, Jiajun  and
      Jurgens, David",
    booktitle = "Proceedings of the 64th Annual Meeting of the {A}ssociation for {C}omputational {L}inguistics (Volume 1: Long Papers)",
    month = jul,
    year = "2026",
    address = "San Diego, California, United States",
    publisher = "Association for Computational Linguistics",
    url = "https://aclanthology.org/2026.acl-long.458/",
    doi = "10.18653/v1/2026.acl-long.458",
    pages = "10067--10116",
    ISBN = "979-8-89176-390-6"
}

@inproceedings{juvekar-etal-2025-llms,
    title = "Are {LLM}s Court-Ready? Evaluating Frontier Models on {I}ndian Legal Reasoning",
    author = "Juvekar, Kush  and
      Bhattacharya, Arghya  and
      Khadloya, Sai  and
      Saxena, Utkarsh",
    editor = "Aletras, Nikolaos  and
      Chalkidis, Ilias  and
      Barrett, Leslie  and
      Goanț{\u{a}}, C{\u{a}}t{\u{a}}lina  and
      Preoțiuc-Pietro, Daniel  and
      Spanakis, Gerasimos",
    booktitle = "Proceedings of the Natural Legal Language Processing Workshop 2025",
    month = nov,
    year = "2025",
    address = "Suzhou, China",
    publisher = "Association for Computational Linguistics",
    url = "https://aclanthology.org/2025.nllp-1.26/",
    doi = "10.18653/v1/2025.nllp-1.26",
    pages = "359--369",
    ISBN = "979-8-89176-338-8" }

@article{ovcharov2026multi,
  title={Multi-Legal-Bench: Evaluating LLMs on Legal Reasoning Across Jurisdictions, Languages, and Legal Traditions},
  author={Ovcharov, Volodymyr},
  journal={arXiv preprint arXiv:2605.29738},
  year={2026}
}

@book{efron1994bootstrap,
  author    = {Efron, Bradley and Tibshirani, Robert J.},
  title     = {An Introduction to the Bootstrap},
  year      = {1994},
  edition   = {1},
  publisher = {Chapman and Hall/CRC},
  doi       = {10.1201/9780429246593}
}

@inproceedings{joshi-etal-2020-state,
    title = "The State and Fate of Linguistic Diversity and Inclusion in the {NLP} World",
    author = "Joshi, Pratik  and
      Santy, Sebastin  and
      Budhiraja, Amar  and
      Bali, Kalika  and
      Choudhury, Monojit",
    editor = "Jurafsky, Dan  and
      Chai, Joyce  and
      Schluter, Natalie  and
      Tetreault, Joel",
    booktitle = "Proceedings of the 58th Annual Meeting of the Association for Computational Linguistics",
    month = jul,
    year = "2020",
    address = "Online",
    publisher = "Association for Computational Linguistics",
    url = "https://aclanthology.org/2020.acl-main.560/",
    doi = "10.18653/v1/2020.acl-main.560",
    pages = "6282--6293"
}

@inproceedings{oh-etal-2026-korean,
    title = "{K}orean Canonical Legal Benchmark: Toward Knowledge-Independent Evaluation of {LLM}s' Legal Reasoning Capabilities",
    author = "Oh, Hongseok  and
      Hwang, Wonseok  and
      On, Kyoung-Woon",
    editor = "Demberg, Vera  and
      Inui, Kentaro  and
      Marquez, Llu{\'i}s",
    booktitle = "Proceedings of the 19th Conference of the {E}uropean Chapter of the {A}ssociation for {C}omputational {L}inguistics (Volume 2: Short Papers)",
    month = mar,
    year = "2026",
    address = "Rabat, Morocco",
    publisher = "Association for Computational Linguistics",
    url = "https://aclanthology.org/2026.eacl-short.17/",
    doi = "10.18653/v1/2026.eacl-short.17",
    pages = "232--243",
    ISBN = "979-8-89176-381-4"
}

@inproceedings{kimyeeun-etal-2024-developing,
    title = "Developing a Pragmatic Benchmark for Assessing {K}orean Legal Language Understanding in Large Language Models",
    author = "Kim, Yeeun  and
      Choi, Youngrok  and
      Choi, Eunkyung  and
      Choi, JinHwan  and
      Park, Hai Jin  and
      Hwang, Wonseok",
    editor = "Al-Onaizan, Yaser  and
      Bansal, Mohit  and
      Chen, Yun-Nung",
    booktitle = "Findings of the Association for Computational Linguistics: EMNLP 2024",
    month = nov,
    year = "2024",
    address = "Miami, Florida, USA",
    publisher = "Association for Computational Linguistics",
    url = "https://aclanthology.org/2024.findings-emnlp.319/",
    doi = "10.18653/v1/2024.findings-emnlp.319",
    pages = "5573--5595"
}

@inproceedings{zehady-etal-2026-banglallama,
    title = "{B}angla{L}lama: {LL}a{MA} for {B}angla Language",
    author = "Zehady, Abdullah Khan  and
      Roy Dipta, Shubhashis  and
      Islam, Naymul  and
      Al Mamun, Safi  and
      Karmaker, Santu",
    editor = "Hettiarachchi, Hansi  and
      Ranasinghe, Tharindu  and
      Plum, Alistair  and
      Rayson, Paul  and
      Mitkov, Ruslan  and
      Gaber, Mohamed  and
      Premasiri, Damith  and
      Tan, Fiona Anting  and
      Uyangodage, Lasitha",
    booktitle = "Proceedings of the Second Workshop on Language Models for Low-Resource Languages ({L}o{R}es{LM} 2026)",
    month = mar,
    year = "2026",
    address = "Rabat, Morocco",
    publisher = "Association for Computational Linguistics",
    url = "https://aclanthology.org/2026.loreslm-1.7/",
    doi = "10.18653/v1/2026.loreslm-1.7",
    pages = "73--89",
    ISBN = "979-8-89176-377-7"
}

@inproceedings{raihan-zampieri-2025-tigerllm,
    title = "{T}iger{LLM} - A Family of {B}angla Large Language Models",
    author = "Raihan, Nishat  and
      Zampieri, Marcos",
    editor = "Che, Wanxiang  and
      Nabende, Joyce  and
      Shutova, Ekaterina  and
      Pilehvar, Mohammad Taher",
    booktitle = "Proceedings of the 63rd Annual Meeting of the Association for Computational Linguistics (Volume 2: Short Papers)",
    month = jul,
    year = "2025",
    address = "Vienna, Austria",
    publisher = "Association for Computational Linguistics",
    url = "https://aclanthology.org/2025.acl-short.69/",
    doi = "10.18653/v1/2025.acl-short.69",
    pages = "887--896",
    ISBN = "979-8-89176-252-7"
}

@inproceedings{nahin-etal-2025-titullms,
    title = "{T}itu{LLM}s: A Family of {B}angla {LLM}s with Comprehensive Benchmarking",
    author = "Nahin, Shahriar Kabir  and
      Nandi, Rabindra Nath  and
      Sarker, Sagor  and
      Muhtaseem, Quazi Sarwar  and
      Kowsher, Md  and
      Shill, Apu Chandraw  and
      Ibrahim, Md  and
      Menon, Mehadi Hasan  and
      Muntasir, Tareq Al  and
      Alam, Firoj",
    editor = "Che, Wanxiang  and
      Nabende, Joyce  and
      Shutova, Ekaterina  and
      Pilehvar, Mohammad Taher",
    booktitle = "Findings of the Association for Computational Linguistics: ACL 2025",
    month = jul,
    year = "2025",
    address = "Vienna, Austria",
    publisher = "Association for Computational Linguistics",
    url = "https://aclanthology.org/2025.findings-acl.1279/",
    doi = "10.18653/v1/2025.findings-acl.1279",
    pages = "24922--24940",
    ISBN = "979-8-89176-256-5"
}

@article{colombo2024saullm,
  title={Saullm-7b: A pioneering large language model for law},
  author={Colombo, Pierre and Pires, Telmo Pessoa and Boudiaf, Malik and Culver, Dominic and Melo, Rui and Corro, Caio and Martins, Andre FT and Esposito, Fabrizio and Raposo, Vera L{\'u}cia and Morgado, Sofia and others},
  journal={arXiv preprint arXiv:2403.03883},
  year={2024}
}

@inproceedings{dominguez2025lawma,
  title={Lawma: The power of specialization for legal annotation},
  author={Dominguez-Olmedo, Ricardo and Nanda, Vedant and Abebe, Rediet and Bechtold, Stefan and Engel, Christoph and Frankenreiter, Jens and Gummadi, Krishna and Hardt, Moritz and Livermore, Michael},
  booktitle={International Conference on Learning Representations},
  volume={2025},
  pages={35059--35103},
  year={2025}
}

@misc{glm5team2026glm5vibecodingagentic,
      title={GLM-5: from Vibe Coding to Agentic Engineering}, 
      author={GLM-5-Team and : and Aohan Zeng and Xin Lv and Zhenyu Hou and Zhengxiao Du and Qinkai Zheng and Bin Chen and Da Yin and Chendi Ge and Chenghua Huang and Chengxing Xie and Chenzheng Zhu and Congfeng Yin and Cunxiang Wang and Gengzheng Pan and Hao Zeng and Haoke Zhang and Haoran Wang and Huilong Chen and Jiajie Zhang and Jian Jiao and Jiaqi Guo and Jingsen Wang and Jingzhao Du and Jinzhu Wu and Kedong Wang and Lei Li and Lin Fan and Lucen Zhong and Mingdao Liu and Mingming Zhao and Pengfan Du and Qian Dong and Rui Lu and Shuang-Li and Shulin Cao and Song Liu and Ting Jiang and Xiaodong Chen and Xiaohan Zhang and Xuancheng Huang and Xuezhen Dong and Yabo Xu and Yao Wei and Yifan An and Yilin Niu and Yitong Zhu and Yuanhao Wen and Yukuo Cen and Yushi Bai and Zhongpei Qiao and Zihan Wang and Zikang Wang and Zilin Zhu and Ziqiang Liu and Zixuan Li and Bojie Wang and Bosi Wen and Can Huang and Changpeng Cai and Chao Yu and Chen Li and Chengwei Hu and Chenhui Zhang and Dan Zhang and Daoyan Lin and Dayong Yang and Di Wang and Ding Ai and Erle Zhu and Fangzhou Yi and Feiyu Chen and Guohong Wen and Hailong Sun and Haisha Zhao and Haiyi Hu and Hanchen Zhang and Hanrui Liu and Hanyu Zhang and Hao Peng and Hao Tai and Haobo Zhang and He Liu and Hongwei Wang and Hongxi Yan and Hongyu Ge and Huan Liu and Huanpeng Chu and Jia'ni Zhao and Jiachen Wang and Jiajing Zhao and Jiamin Ren and Jiapeng Wang and Jiaxin Zhang and Jiayi Gui and Jiayue Zhao and Jijie Li and Jing An and Jing Li and Jingwei Yuan and Jinhua Du and Jinxin Liu and Junkai Zhi and Junwen Duan and Kaiyue Zhou and Kangjian Wei and Ke Wang and Keyun Luo and Laiqiang Zhang and Leigang Sha and Liang Xu and Lindong Wu and Lintao Ding and Lu Chen and Minghao Li and Nianyi Lin and Pan Ta and Qiang Zou and Rongjun Song and Ruiqi Yang and Shangqing Tu and Shangtong Yang and Shaoxiang Wu and Shengyan Zhang and Shijie Li and Shuang Li and Shuyi Fan and Wei Qin and Wei Tian and Weining Zhang and Wenbo Yu and Wenjie Liang and Xiang Kuang and Xiangmeng Cheng and Xiangyang Li and Xiaoquan Yan and Xiaowei Hu and Xiaoying Ling and Xing Fan and Xingye Xia and Xinyuan Zhang and Xinze Zhang and Xirui Pan and Xu Zou and Xunkai Zhang and Yadi Liu and Yandong Wu and Yanfu Li and Yidong Wang and Yifan Zhu and Yijun Tan and Yilin Zhou and Yiming Pan and Ying Zhang and Yinpei Su and Yipeng Geng and Yong Yan and Yonglin Tan and Yuean Bi and Yuhan Shen and Yuhao Yang and Yujiang Li and Yunan Liu and Yunqing Wang and Yuntao Li and Yurong Wu and Yutao Zhang and Yuxi Duan and Yuxuan Zhang and Zezhen Liu and Zhengtao Jiang and Zhenhe Yan and Zheyu Zhang and Zhixiang Wei and Zhuo Chen and Zhuoer Feng and Zijun Yao and Ziwei Chai and Ziyuan Wang and Zuzhou Zhang and Bin Xu and Minlie Huang and Hongning Wang and Juanzi Li and Yuxiao Dong and Jie Tang},
      year={2026},
      eprint={2602.15763},
      archivePrefix={arXiv},
      primaryClass={cs.LG},
      url={https://arxiv.org/abs/2602.15763}, 
}

@misc{deepseekai2026deepseekv4highlyefficientmilliontoken,
      title={DeepSeek-V4: Towards Highly Efficient Million-Token Context Intelligence}, 
      author={DeepSeek-AI and Anyi Xu and Bangcai Lin and Bing Xue and Bingxuan Wang and Bingzheng Xu and Bochao Wu and Bowei Zhang and Chaofan Lin and Chen Dong and Chenchen Ling and Chengda Lu and Chenggang Zhao and Chengqi Deng and Chengyu Hou and Chenhao Xu and Chenze Shao and Chong Ruan and Conner Sun and Damai Dai and Daya Guo and Dejian Yang and Deli Chen and Donghao Li and Dongjie Ji and Erhang Li and Fang Wei and Fangyun Lin and Fangzhou Yuan and Feiyu Xia and Fucong Dai and Guangbo Hao and Guanting Chen and Guoai Cao and Guolai Meng and Guowei Li and Han Yu and Han Zhang and Hanwei Xu and Hao Li and Haofen Liang and Haoling Zhang and Haoming Luo and Haoran Wei and Haotian Yuan and Haowei Zhang and Haowen Luo and Haoyu Chen and Haozhe Ji and Hengqing Zhang and Honghui Ding and Hongxuan Tang and Huanqi Cao and Huazuo Gao and Hui Qu and Hui Zeng and J Yang and JQ Zhu and Jia Luo and Jia Song and Jia Yu and Jialiang Huang and Jialu Cai and Jian Liang and Jiangting Zhou and Jiasheng Ye and Jiashi Li and Jiaxin Xu and Jiewen Hu and Jieyu Yang and Jin Chen and Jin Yan and Jingchang Chen and Jingli Zhou and Jingting Xiang and Jingyang Yuan and Jingyuan Cheng and Jingzi Zhou and Jinhua Zhu and Jiping Yu and Joseph Sun and Jun Ran and Junguang Jiang and Junjie Qiu and Junlong Li and Junmin Zheng and Junxiao Song and Kai Dong and Kaige Gao and Kang Guan and Kexing Zhou and Kezhao Huang and Kuai Yu and Lean Wang and Lecong Zhang and Lei Wang and Leyi Xia and Li Zhang and Liang Zhao and Lihua Guo and Lingxiao Luo and Linwang Ma and Linyan Zhu and Litong Wang and Liyu Cai and Liyue Zhang and Longhao Chen and MS Di and MY Xu and Max Mei and Miaojun Wang and Mingchuan Zhang and Minghua Zhang and Minghui Tang and Mingming Li and Mingxu Zhou and Minmin Han and Ning Wang and Panpan Huang and Panpan Wang and Peixin Cong and Peiyi Wang and Peng Zhang and Qiancheng Wang and Qihao Zhu and Qingyang Li and Qinyu Chen and Qiushi Du and Qiwei Jiang and Rui Tian and Ruifan Xu and Ruijie Lu and Ruiling Xu and Ruiqi Ge and Ruisong Zhang and Ruizhe Pan and Runji Wang and Runqian Chen and Runqiu Yin and Runxin Xu and Ruomeng Shen and Ruoyu Zhang and Ruyi Chen and SH Liu and Shanghao Lu and Shangmian Sun and Shangyan Zhou and Shanhuang Chen and Shaofei Cai and Shaoheng Nie and Shaoqing Wu and Shaoyuan Chen and Shengding Hu and Shengyu Liu and Shiqiang Hu and Shirong Ma and Shiyu Wang and Shuiping Yu and Shunfeng Zhou and Shuting Pan and Shuying Yu and Songyang Zhou and Tao Ni and Tao Yun and Tian Jin and Tian Pei and Tian Ye and Tianle Lin and Tianran Ji and Tianyi Cui and Tianyuan Yue and Tingting Yu and Tun Wang and W Zhang and WL Xiao and Wangding Zeng and Wei An and Weilin Zhao and Wen Liu and Wenfeng Liang and Wenjie Pang and Wenjing Luo and Wenjing Yao and Wenjun Gao and Wenkai Yang and Wenlve Huang and Wenqing Hou and Wentao Zhang and Wenting Ma and Xi Gao and Xiang He and Xiangwen Wang and Xianzu Wang and Xiao Bi and Xiaodong Liu and Xiaohan Wang and Xiaokang Chen and Xiaokang Zhang and Xiaotao Nie and Xiaowen Sun and Xiaoxiang Wang and Xin Cheng and Xin Liu and Xin Xie and Xingchao Liu and Xingchen Liu and Xingkai Yu and Xingyou Li and Xinyu Yang and Xinyu Zhang and Xu Chen and Xuanyu Wang and Xuecheng Su and Xueyin Chen and Xuheng Lin and Xuwei Fu and YC Yan and YQ Wang and YW Ma and Yanfeng Luo and Yang Zhang and Yanhong Xu and Yanru Ma and Yanwen Huang and Yao Li and Yao Li and Yao Xu and Yao Zhao and Yaofeng Sun and Yaohui Wang and Yi Qian and Yi Shao and Yi Yu and Yichao Zhang and Yifan Ding and Yifan Shi and Yijia Wu and Yiliang Xiong and Yiling Ma and Ying He and Ying Tang and Ying Zhou and Yingjia Luo and Yinmin Zhong and Yishi Piao and Yisong Wang and Yixiang Zhang and Yixiao Chen and Yixuan Tan and Yixuan Wei and Yiyang Ma and Yiyuan Liu and Yonglun Yang and Yongqiang Guo and Yongtong Wu and Yu Wu and YuKun Li and Yuan Cheng and Yuan Ou and Yuanfan Xu and Yuanhao Li and Yuduan Wang and Yuehan Yang and Yuer Xu and Yuhan Wu and Yuhao Meng and Yuheng Zou and Yukun Zha and Yunfan Xiong and Yupeng Chen and Yuping Lin and Yuqian Cao and Yuqian Wang and Yushun Zhang and Yuting Yan and Yutong Lin and Yuxian Gu and Yuxiang Luo and Yuxiang You and Yuxuan Liu and Yuxuan Zhou and Yuyang Zhou and Yuzhen Huang and ZF Wu and Zehao Wang and Zehua Zhao and Zehui Ren and Zekai Zhang and Zhangli Sha and Zhe Fu and Zhe Ju and Zhean Xu and Zhenda Xie and Zhengyan Zhang and Zheren Gao and Zhewen Hao and Zhibin Gou and Zhicheng Ma and Zhigang Yan and Zhihong Shao and Zhixian Huang and Zhixuan Chen and Zhiyu Wu and Zhizhou Ren and Zhongyu Wu and Zhuoshu Li and Zhuping Zhang and Zian Xu and Zihao Wang and Zihua Qu and Zihui Gu and Zijia Zhu and Zilin Li and Zipeng Zhang and Ziwei Xie and Ziyi Gao and Ziyi Wan and Zizheng Pan and Zongqing Yao},
      year={2026},
      eprint={2606.19348},
      archivePrefix={arXiv},
      primaryClass={cs.CL},
      url={https://arxiv.org/abs/2606.19348}, 
}

@misc{kimiteam2026kimik25visualagentic,
      title={Kimi K2.5: Visual Agentic Intelligence}, 
      author={Kimi Team and Tongtong Bai and Yifan Bai and Yiping Bao and S. H. Cai and Yuan Cao and Ziwei Chai and Y. Charles and H. S. Che and Cheng Chen and Guanduo Chen and Huarong Chen and Jia Chen and Jianlong Chen and Jun Chen and Kefan Chen and Liang Chen and Ruijue Chen and Xinhao Chen and Yanru Chen and Yanxu Chen and Yicun Chen and Yimin Chen and Yingjiang Chen and Yuankun Chen and Yujie Chen and Yutian Chen and Zhirong Chen and Ziwei Chen and Dazhi Cheng and Yean Cheng and Minghan Chu and Jialei Cui and Jiaqi Deng and Muxi Diao and Hao Ding and Mengfan Dong and Mengnan Dong and Yuxin Dong and Yuhao Dong and Angang Du and Chenzhuang Du and Dikang Du and Lingxiao Du and Yulun Du and Yu Fan and Shengjun Fang and Qiulin Feng and Yichen Feng and Garimugai Fu and Kelin Fu and Hongcheng Gao and Tong Gao and Yuyao Ge and Shangyi Geng and Chengyang Gong and Xiaochen Gong and Zhuoma Gongque and Qizheng Gu and Xinran Gu and Yicheng Gu and Longyu Guan and Shuhao Guan and Yuanying Guo and Xiaoru Hao and Dailan He and Tianhong He and Weiran He and Wenyang He and Yibo He and Yunjia He and Chao Hong and Hao Hu and Jiaxi Hu and Yangyang Hu and Zhenxing Hu and Ke Huang and Ruiyuan Huang and Weixiao Huang and Zhiqi Huang and Chaobo Jia and Tao Jiang and Zhejun Jiang and Xinyi Jin and Yu Jing and Guokun Lai and Aidi Li and C. Li and Cheng Li and Fang Li and Guanghe Li and Guanyu Li and Haitao Li and Haoyang Li and Jia Li and Jingwei Li and Junxiong Li and Lincan Li and Mo Li and Weihong Li and Wentao Li and Xinhang Li and Xinhao Li and Yang Li and Yanhao Li and Yiwei Li and Yuxiao Li and Zhaowei Li and Zhaoxi Li and Zheming Li and Weilong Liao and Jiawei Lin and Xiaohan Lin and Yibo Lin and Zhishan Lin and Zichao Lin and Cheng Liu and Chenyu Liu and Hongzhang Liu and Liang Liu and Shaowei Liu and Shudong Liu and Shuran Liu and Tianwei Liu and Tianyu Liu and Weizhou Liu and Xiangyan Liu and Yangyang Liu and Yanming Liu and Yibo Liu and Yuanxin Liu and Zhengying Liu and Zhongnuo Liu and Enzhe Lu and Haoyu Lu and Zhiyuan Lu and G. Luo and Junyu Luo and Tongxu Luo and Yashuo Luo and Long Ma and Shaoguang Mao and Yuan Mei and Xin Men and Fanqing Meng and Zhiyong Meng and Yibo Miao and Minqing Ni and Kun Ouyang and Siyuan Pan and Bo Pang and Yuchao Qian and Ruoyu Qin and Zeyu Qin and Jiezhong Qiu and Bowen Qu and Zeyu Shang and Youbo Shao and Tianxiao Shen and Zhennan Shen and Juanfeng Shi and Lidong Shi and Shengyuan Shi and Feifan Song and Pengwei Song and Tianhui Song and Xiaoxi Song and Hongjin Su and Jianlin Su and Zhaochen Su and Lin Sui and Jinsong Sun and Junyao Sun and Tongyu Sun and Flood Sung and Yunpeng Tai and Chuning Tang and Heyi Tang and Xiaojuan Tang and Zhengyang Tang and Jiawen Tao and Shiyuan Teng and Chaoran Tian and Pengfei Tian and Bowen Wang and Chensi Wang and Chuang Wang and Congcong Wang and Dingkun Wang and Dinglu Wang and Dongliang Wang and Feng Wang and Hailong Wang and Haiming Wang and Hao Wang and Hengzhi Wang and Huaqing Wang and Hui Wang and Jiahao Wang and Jinhong Wang and Jiuzheng Wang and Kaixin Wang and Linian Wang and Qibin Wang and Shengjie Wang and Shuyi Wang and Si Wang and Wei Wang and Xiaochen Wang and Xinyuan Wang and Yao Wang and Yejie Wang and Yipu Wang and Yiqin Wang and Yucheng Wang and Yuzhi Wang and Zhaoji Wang and Zhaowei Wang and Zhengtao Wang and Zhexu Wang and Zifan Wang and Zihan Wang and Zizhe Wang and Chu Wei and Ming Wei and Chuan Wen and Zichen Wen and Chengjie Wu and Haoning Wu and Junyan Wu and Rucong Wu and Wenhao Wu and Yuefeng Wu and Yuhao Wu and Yuxin Wu and Zijian Wu and Chenjun Xiao and Jin Xie and Xiaotong Xie and Yuchong Xie and Bowei Xing and Boyu Xu and Jianfan Xu and Jing Xu and Jinjing Xu and L. H. Xu and Lin Xu and Suting Xu and Weixin Xu and Xinbo Xu and Xinran Xu and Yangchuan Xu and Yichang Xu and Yuemeng Xu and Zelai Xu and Ziyao Xu and Junjie Yan and Yuzi Yan and Guangyao Yang and Hao Yang and Junwei Yang and Kai Yang and Ningyuan Yang and Xiaofei Yang and Xinlong Yang and Xinyu Yang and Ying Yang and Yi Yang and Yi Yang and Zhen Yang and Zhilin Yang and Zonghan Yang and Haotian Yao and Dan Ye and Haoran Ye and Wenjie Ye and Zhuorui Ye and Peng Yebo and Bohong Yin and Chengzhen Yu and Longhui Yu and Tao Yu and Tianxiang Yu and Enming Yuan and Mengjie Yuan and Xiaokun Yuan and Yang Yue and Weihao Zeng and Dunyuan Zha and Haobing Zhan and Dehao Zhang and Hao Zhang and Jin Zhang and Puqi Zhang and Qiao Zhang and Rui Zhang and Xiaobin Zhang and Xiaoyun Zhang and Y. Zhang and Yadong Zhang and Yangkun Zhang and Yichi Zhang and Yizhi Zhang and Yongting Zhang and Yu Zhang and Yushun Zhang and Yutao Zhang and Yutong Zhang and Zheng Zhang and Chenguang Zhao and Feifan Zhao and Jinxiang Zhao and Shuai Zhao and Xiangyu Zhao and Xuanle Zhao and Yikai Zhao and Zijia Zhao and Huabin Zheng and Ruihan Zheng and Shaojie Zheng and Tengyang Zheng and Junfeng Zhong and Longguang Zhong and Weiming Zhong and M. Zhou and Runjie Zhou and Xinyu Zhou and Zaida Zhou and Jinguo Zhu and Liya Zhu and Xinhao Zhu and Yuxuan Zhu and Zhen Zhu and Jingze Zhuang and Weiyu Zhuang and Ying Zou and Xinxing Zu},
      year={2026},
      eprint={2602.02276},
      archivePrefix={arXiv},
      primaryClass={cs.CL},
      url={https://arxiv.org/abs/2602.02276}, 
}

@misc{openai2025gptoss120bgptoss20bmodel,
      title={gpt-oss-120b \& gpt-oss-20b Model Card}, 
      author={OpenAI and : and Sandhini Agarwal and Lama Ahmad and Jason Ai and Sam Altman and Andy Applebaum and Edwin Arbus and Rahul K. Arora and Yu Bai and Bowen Baker and Haiming Bao and Boaz Barak and Ally Bennett and Tyler Bertao and Nivedita Brett and Eugene Brevdo and Greg Brockman and Sebastien Bubeck and Che Chang and Kai Chen and Mark Chen and Enoch Cheung and Aidan Clark and Dan Cook and Marat Dukhan and Casey Dvorak and Kevin Fives and Vlad Fomenko and Timur Garipov and Kristian Georgiev and Mia Glaese and Tarun Gogineni and Adam Goucher and Lukas Gross and Katia Gil Guzman and John Hallman and Jackie Hehir and Johannes Heidecke and Alec Helyar and Haitang Hu and Romain Huet and Jacob Huh and Saachi Jain and Zach Johnson and Chris Koch and Irina Kofman and Dominik Kundel and Jason Kwon and Volodymyr Kyrylov and Elaine Ya Le and Guillaume Leclerc and James Park Lennon and Scott Lessans and Mario Lezcano-Casado and Yuanzhi Li and Zhuohan Li and Ji Lin and Jordan Liss and Lily and Liu and Jiancheng Liu and Kevin Lu and Chris Lu and Zoran Martinovic and Lindsay McCallum and Josh McGrath and Scott McKinney and Aidan McLaughlin and Song Mei and Steve Mostovoy and Tong Mu and Gideon Myles and Alexander Neitz and Alex Nichol and Jakub Pachocki and Alex Paino and Dana Palmie and Ashley Pantuliano and Giambattista Parascandolo and Jongsoo Park and Leher Pathak and Carolina Paz and Ludovic Peran and Dmitry Pimenov and Michelle Pokrass and Elizabeth Proehl and Huida Qiu and Gaby Raila and Filippo Raso and Hongyu Ren and Kimmy Richardson and David Robinson and Bob Rotsted and Hadi Salman and Suvansh Sanjeev and Max Schwarzer and D. Sculley and Harshit Sikchi and Kendal Simon and Karan Singhal and Yang Song and Dane Stuckey and Zhiqing Sun and Philippe Tillet and Sam Toizer and Foivos Tsimpourlas and Nikhil Vyas and Eric Wallace and Xin Wang and Miles Wang and Olivia Watkins and Kevin Weil and Amy Wendling and Kevin Whinnery and Cedric Whitney and Hannah Wong and Lin Yang and Yu Yang and Michihiro Yasunaga and Kristen Ying and Wojciech Zaremba and Wenting Zhan and Cyril Zhang and Brian Zhang and Eddie Zhang and Shengjia Zhao},
      year={2025},
      eprint={2508.10925},
      archivePrefix={arXiv},
      primaryClass={cs.CL},
      url={https://arxiv.org/abs/2508.10925}, 
}

@misc{legal_llm_distillation_2026,
  title={Efficient Legal AI for Bangladesh Law via Progressive Knowledge Distillation and Hybrid RAG},
  author={Nafis, Md.},
  year={2026},
  publisher={Hugging Face},
  howpublished={\url{https://huggingface.co/nafis8766/Efficient_legal_model_distillation}}
}

@misc{qwen_bdlaw_lora_2025,
  title={Qwen 2.5 7B Instruct - Bangladesh Legal LoRA Adapter},
  author={MD Millat Hosen},
  organization={BDLaw Corpus Project},
  year={2025},
  howpublished={\url{https://huggingface.co/millat/qwen-2.5-7b-instruct-bdlaw-lora}},
}

@misc{gemmateam2025gemma3technicalreport,
      title={Gemma 3 Technical Report}, 
      author={Gemma Team and Aishwarya Kamath and Johan Ferret and Shreya Pathak and Nino Vieillard and Ramona Merhej and Sarah Perrin and Tatiana Matejovicova and Alexandre Ramé and Morgane Rivière and Louis Rouillard and Thomas Mesnard and Geoffrey Cideron and Jean-bastien Grill and Sabela Ramos and Edouard Yvinec and Michelle Casbon and Etienne Pot and Ivo Penchev and Gaël Liu and Francesco Visin and Kathleen Kenealy and Lucas Beyer and Xiaohai Zhai and Anton Tsitsulin and Robert Busa-Fekete and Alex Feng and Noveen Sachdeva and Benjamin Coleman and Yi Gao and Basil Mustafa and Iain Barr and Emilio Parisotto and David Tian and Matan Eyal and Colin Cherry and Jan-Thorsten Peter and Danila Sinopalnikov and Surya Bhupatiraju and Rishabh Agarwal and Mehran Kazemi and Dan Malkin and Ravin Kumar and David Vilar and Idan Brusilovsky and Jiaming Luo and Andreas Steiner and Abe Friesen and Abhanshu Sharma and Abheesht Sharma and Adi Mayrav Gilady and Adrian Goedeckemeyer and Alaa Saade and Alex Feng and Alexander Kolesnikov and Alexei Bendebury and Alvin Abdagic and Amit Vadi and András György and André Susano Pinto and Anil Das and Ankur Bapna and Antoine Miech and Antoine Yang and Antonia Paterson and Ashish Shenoy and Ayan Chakrabarti and Bilal Piot and Bo Wu and Bobak Shahriari and Bryce Petrini and Charlie Chen and Charline Le Lan and Christopher A. Choquette-Choo and CJ Carey and Cormac Brick and Daniel Deutsch and Danielle Eisenbud and Dee Cattle and Derek Cheng and Dimitris Paparas and Divyashree Shivakumar Sreepathihalli and Doug Reid and Dustin Tran and Dustin Zelle and Eric Noland and Erwin Huizenga and Eugene Kharitonov and Frederick Liu and Gagik Amirkhanyan and Glenn Cameron and Hadi Hashemi and Hanna Klimczak-Plucińska and Harman Singh and Harsh Mehta and Harshal Tushar Lehri and Hussein Hazimeh and Ian Ballantyne and Idan Szpektor and Ivan Nardini and Jean Pouget-Abadie and Jetha Chan and Joe Stanton and John Wieting and Jonathan Lai and Jordi Orbay and Joseph Fernandez and Josh Newlan and Ju-yeong Ji and Jyotinder Singh and Kat Black and Kathy Yu and Kevin Hui and Kiran Vodrahalli and Klaus Greff and Linhai Qiu and Marcella Valentine and Marina Coelho and Marvin Ritter and Matt Hoffman and Matthew Watson and Mayank Chaturvedi and Michael Moynihan and Min Ma and Nabila Babar and Natasha Noy and Nathan Byrd and Nick Roy and Nikola Momchev and Nilay Chauhan and Noveen Sachdeva and Oskar Bunyan and Pankil Botarda and Paul Caron and Paul Kishan Rubenstein and Phil Culliton and Philipp Schmid and Pier Giuseppe Sessa and Pingmei Xu and Piotr Stanczyk and Pouya Tafti and Rakesh Shivanna and Renjie Wu and Renke Pan and Reza Rokni and Rob Willoughby and Rohith Vallu and Ryan Mullins and Sammy Jerome and Sara Smoot and Sertan Girgin and Shariq Iqbal and Shashir Reddy and Shruti Sheth and Siim Põder and Sijal Bhatnagar and Sindhu Raghuram Panyam and Sivan Eiger and Susan Zhang and Tianqi Liu and Trevor Yacovone and Tyler Liechty and Uday Kalra and Utku Evci and Vedant Misra and Vincent Roseberry and Vlad Feinberg and Vlad Kolesnikov and Woohyun Han and Woosuk Kwon and Xi Chen and Yinlam Chow and Yuvein Zhu and Zichuan Wei and Zoltan Egyed and Victor Cotruta and Minh Giang and Phoebe Kirk and Anand Rao and Kat Black and Nabila Babar and Jessica Lo and Erica Moreira and Luiz Gustavo Martins and Omar Sanseviero and Lucas Gonzalez and Zach Gleicher and Tris Warkentin and Vahab Mirrokni and Evan Senter and Eli Collins and Joelle Barral and Zoubin Ghahramani and Raia Hadsell and Yossi Matias and D. Sculley and Slav Petrov and Noah Fiedel and Noam Shazeer and Oriol Vinyals and Jeff Dean and Demis Hassabis and Koray Kavukcuoglu and Clement Farabet and Elena Buchatskaya and Jean-Baptiste Alayrac and Rohan Anil and Dmitry and Lepikhin and Sebastian Borgeaud and Olivier Bachem and Armand Joulin and Alek Andreev and Cassidy Hardin and Robert Dadashi and Léonard Hussenot},
      year={2025},
      eprint={2503.19786},
      archivePrefix={arXiv},
      primaryClass={cs.CL},
      url={https://arxiv.org/abs/2503.19786}, 
}

@inproceedings{feng-etal-2022-language,
    title = "Language-agnostic {BERT} Sentence Embedding",
    author = "Feng, Fangxiaoyu  and
      Yang, Yinfei  and
      Cer, Daniel  and
      Arivazhagan, Naveen  and
      Wang, Wei",
    editor = "Muresan, Smaranda  and
      Nakov, Preslav  and
      Villavicencio, Aline",
    booktitle = "Proceedings of the 60th Annual Meeting of the Association for Computational Linguistics (Volume 1: Long Papers)",
    month = may,
    year = "2022",
    address = "Dublin, Ireland",
    publisher = "Association for Computational Linguistics",
    url = "https://aclanthology.org/2022.acl-long.62/",
    doi = "10.18653/v1/2022.acl-long.62",
    pages = "878--891"
}

@article{zhang2019bertscore,
  title={Bertscore: Evaluating text generation with bert},
  author={Zhang, Tianyi and Kishore, Varsha and Wu, Felix and Weinberger, Kilian Q and Artzi, Yoav},
  journal={arXiv preprint arXiv:1904.09675},
  year={2019}
}

@inproceedings{lin-2004-rouge,
    title = "{ROUGE}: A Package for Automatic Evaluation of Summaries",
    author = "Lin, Chin-Yew",
    booktitle = "Text Summarization Branches Out",
    month = jul,
    year = "2004",
    address = "Barcelona, Spain",
    publisher = "Association for Computational Linguistics",
    url = "https://aclanthology.org/W04-1013/",
    pages = "74--81"
}
